\pdfoutput=1
\documentclass{article}

\usepackage{microtype}
\usepackage{graphicx}
\usepackage{subcaption}
\usepackage{booktabs}

\PassOptionsToPackage{hyphens}{url}
\usepackage{hyperref}

\usepackage[preprint]{icml2027}
\hypersetup{pdfsubject={}}

\usepackage{amsmath}
\usepackage{amssymb}
\usepackage{mathtools}
\usepackage{amsthm}

\usepackage[capitalize,noabbrev]{cleveref}
\usepackage{xcolor}
\usepackage{colortbl}
\usepackage{xspace}

\newcommand{\method}{LEND\xspace}
\newcommand{\codesentence}{Our code is available at \href{https://github.com/TUDa-HWAI/LEND}{\mbox{github.com/TUDa-HWAI/LEND}}.}
\definecolor{oursrow}{HTML}{F3EAF8}
\usepackage[T1,OT1]{fontenc}
\usepackage{listings}
\definecolor{codecomment}{HTML}{6B6B6B}
\definecolor{codetarget}{HTML}{3A5A8C}
\lstdefinestyle{lendcode}{
  language=Python,
  basicstyle=\fontencoding{T1}\fontfamily{zi4}\fontsize{8.5pt}{11pt}\selectfont,
  commentstyle=\color{codecomment},
  keywordstyle=\bfseries,
  emph={k_target,v_target},
  emphstyle=\bfseries\color{codetarget},
  literate={*}{{\char42}}1,
  escapeinside={(*@}{@*)},
  columns=fullflexible,
  keepspaces=true,
  showstringspaces=false,
  aboveskip=3pt,
  belowskip=1pt,
  xleftmargin=0.5em,
}

\theoremstyle{plain}

\theoremstyle{definition}

\theoremstyle{remark}

\icmltitlerunning{LEND: Ultra-Long-Context Speculative Decoding Needs Only One Reader}

\begin{document}

\twocolumn[
  \icmltitle{LEND: Ultra-Long-Context Speculative Decoding \\
    Needs Only One Reader}

  \icmlsetsymbol{equal}{*}

  \begin{icmlauthorlist}
    \icmlauthor{Xiaolin Lin}{tuda}
    \icmlauthor{Jingcun Wang}{tuda}
    \icmlauthor{Kai-Chiang Wu}{nycu}
    \icmlauthor{Bing Li}{ilmenau}
    \icmlauthor{Grace Li Zhang}{tuda}
  \end{icmlauthorlist}

  \icmlaffiliation{tuda}{TU Darmstadt}
  \icmlaffiliation{nycu}{NYCU}
  \icmlaffiliation{ilmenau}{TU Ilmenau}

  \icmlcorrespondingauthor{Xiaolin Lin}{xiaolin.lin@tu-darmstadt.de}

  \icmlkeywords{Speculative Decoding, Long Context, Efficient Inference}

  \vskip 0.3in
]

\printAffiliationsAndNotice{}

\begin{abstract}
In speculative decoding, a small drafter predicts several tokens ahead, and the target model checks them in one pass.
On long inputs, attending to the whole input needs long-context training and a growing KV cache, while a sliding window drops the text before it.
We find that the target, which has already read the whole input, can read for the drafter with one group of its attention heads: from 4K to 1M tokens, this group attends mostly to the sentence that holds the answer while the target writes it.
From this finding, we build \method (learn near, borrow far), in which draft layers attend to the latest tokens and borrow the far context through frozen copies of these heads, which read the target's KV cache.
\method leaves the training of parallel drafters such as DFlash and DSpark unchanged: trained only with inputs of up to 4K tokens, they handle up to 1M tokens, over 200 times longer, with this one group as their only reader and a KV cache of fixed size.
With Qwen3.5-4B, LendSpark (DSpark on \method) averages 4.91 tokens accepted per step over 20 long-input sets from 32K to 1M tokens, against 1.87 for DSpark and 3.73 with long-context training; at about 1M, it still gets 3.97--4.31, against 1.18--1.62 for DSpark.
In SGLang, it decodes 3.1--3.4$\times$ as fast as the target alone from 32K to 1M.
\codesentence
\end{abstract}

\section{Introduction}
\label{sec:intro}

\begin{figure}[t]
  \centering
  \includegraphics[width=\columnwidth]{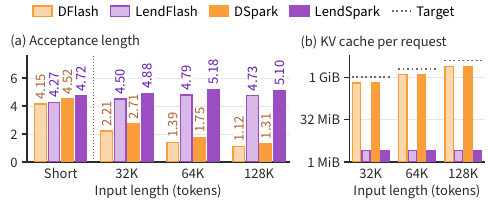}
  \caption{\textbf{Acceptance length and KV cache up to 128K tokens} (Qwen3.5-4B; drafters trained on at most 4K tokens). (a) Tokens accepted per step (acceptance length), the mean over the general-purpose sets (Short, \cref{tab:general}) and the long-input sets of each length (\cref{tab:long}). (b) The drafter's own KV cache per request: DFlash and DSpark keep every input token, as the target does, and the \method drafters the last 128, while on long inputs they read 1,024 selected positions of the target's cache (\cref{app:modes}).}
  \label{fig:teaser}
\end{figure}

Large language models~\citep{openai2025gpt5,anthropic2025claudeopus45,comanici2025gemini25pushingfrontier,qwen2026qwen35} are now built to act as agents.
An agent's input collects the code, tool results and earlier turns of a task and can reach a million tokens~\citep{rando2025longcodebench,fang2026agentlongbench}, and reasoning makes its outputs long as well~\citep{chen2026dflash}.
Decoding is slow in this setting: each step produces one token but reads the key--value (KV) cache of the whole input~\citep{TriForce}, and a long output takes many steps.
Speculative decoding~\citep{leviathan2023fast,chen2023accelerating} cuts the number of steps by letting a small \emph{drafter} propose several \emph{draft tokens}, which the \emph{target} model verifies in one step without changing the distribution of its output.
Parallel drafters~\citep{chen2026dflash,cheng2026dspark,shen2026dmtp} cheaply propose a whole block of draft tokens at once.

On long inputs, the drafter faces a trade-off between accuracy and cost.
By default, a parallel drafter such as DFlash or DSpark attends over every input position with its own keys and values, computed from the target's hidden states.
Drafters trained on a few thousand tokens get far fewer draft tokens accepted on longer inputs (\cref{fig:teaser}; \citealp{OWL,SpecExtend,eldenk2026attention}).
Training them on longer inputs raises acceptance~\citep{LongSpec,chen2026dflash}, but such training is costly~\citep{SpecExtend}, long training data is limited~\citep{LongSpec}, and every layer still reads a KV cache that keeps every input token.
Hybrid models such as Qwen3.5 substantially reduce the KV cache by replacing full attention with linear attention in three of every four layers~\citep{qwen2026qwen35}, but the drafter increases it again by 62.5\% (\cref{fig:teaser}).

Drafters that read only a sliding window~\citep{inco2026dflash2,valliappan2026windowed} or only the target's latest hidden states~\citep{xu2026dlite} stay cheap, but drop the context farther back in the input (\emph{far context}).
LongSpark~\citep{he2026longspark} reads the target's KV cache, but only a recent window of it and a summary of the whole input formed by learned queries.
DFly2~\citep{liu2026dfly2} shares the target's sparsity: each draft layer reads the cache of a target layer at the positions that this layer's indexer selects, which needs a natively sparse target.
Each of these drafters reads far context with its own attention, or does not read it at all.
The target they draft for has been trained for long inputs and has already attended to the whole input.
Motivated by this, we ask the following question:

\begin{center}
\emph{Does the drafter need its own attention to read far context?}
\end{center}

We find that it does not: the drafter only needs to borrow a strong reader from the target.
While the target writes an answer, one group of its attention heads attends mostly to the sentence that holds the answer (\cref{fig:mechanism}), and this sentence is already in the target's KV cache.
This group, chosen at 128K, still finds that sentence at 1M tokens.

Based on our finding, we propose \method (learn near, borrow far).
For the far information, the drafter borrows this head group, the \emph{reader}: frozen copies of its heads turn the drafter's hidden states into queries and read the target's KV cache.
Each draft layer attends, with its own weights, to a small fixed window of recent tokens and learns to use what the reader returns through a gate computed at each token.
Trained on 4K-token sequences, the drafter stays accurate up to 1M tokens, because its own attention always sees the same small window and the target already uses the reader on inputs of this length.
The drafter also stays cheap, since its KV cache is the size of this window and it reads everything older through this one head group.
Borrowing a second group as well raises acceptance by less than 1\% (\cref{tab:ablation}).

\method changes only how a draft layer reads, so parallel drafters can be built on it without changing their training.
LendFlash and LendSpark are DFlash and DSpark built on \method, and LendFly2 adds DFly2's Gated Fusion, Hidden Correction and objective to LendFlash.
With all drafters trained by one recipe on sequences no longer than 4K tokens, LendFlash and LendSpark exceed DFlash and DSpark in acceptance on all nine short-input sets with both Qwen3.5 targets (\cref{tab:general}).
DSpark's sequential head and the parts of DFly2 still help on \method: LendSpark leads LendFlash on every set, and LendFly2 has the highest average.

On 20 long-input sets from 32K to 1M tokens, LendFlash and LendSpark get 2.6--3.0$\times$ as many tokens accepted as DFlash and DSpark on average (\cref{tab:long}), and LendSpark leads LongSpark on every set.
On MiniCPM5-15B-A2.5B~\citep{minicpm2025minicpm4,openbmb2026minicpm5}, a full-attention target, LendSpark gets 2.9$\times$ as many as DSpark.
With Qwen3.5-4B, a \method drafter keeps 2.5\,MiB of KV cache at every input length, against 20\,GiB for DSpark at 1M (\cref{app:details}).
In SGLang, LendSpark speeds up decoding on both Qwen3.5 targets by 3.1--3.6$\times$ from 32K to 1M, while DSpark slows it to 0.8--0.9$\times$ at 128K.

In summary, we make the following contributions:
\begin{itemize}
  \item We find that a drafter can query the target's heads with its own states. One head group, chosen at 128K, is enough for all draft layers up to 1M (\cref{sec:reading}).
  \item We propose \method: each draft layer learns to attend to a small window of recent tokens and, through a gate, to use the far context that frozen copies of the reader return from the target's cache. Its own attention sees the same window at every input length, and its KV cache keeps the size of the window (\cref{sec:method}).
  \item We build DFlash, DSpark, and DFlash with parts of DFly2 on \method without changing their training. Trained on 4K-token sequences, they keep their speedup on ultra-long inputs of 1M tokens (\cref{sec:experiments}).
\end{itemize}

\section{Related Work}
\label{sec:related}

\paragraph{Drafting for long inputs.}
Prior work traces the low acceptance of drafters on long inputs to their training on short sequences~\citep{OWL,SpecExtend,eldenk2026attention}, and DFlash~\citep{chen2026dflash} and LongSpec~\citep{LongSpec} therefore add training on long inputs.
Without training, SpecExtend~\citep{SpecExtend} and FreeLong~\citep{lin2026freelong} raise acceptance on long inputs by letting the target's attention select the text that the drafter reads.
In both, the drafter still builds a KV cache of the whole input.
Other work argues that a drafter needs only part of the input.
Windowed-MTP~\citep{valliappan2026windowed} and \citet{jafari2026long} limit its attention to a sliding window over the latest tokens, so it cannot attend to the text before the window.
DLite~\citep{xu2026dlite} keeps no history and drafts from the target's latest hidden states.
LongSpark~\citep{he2026longspark} reads a recent window of the target's cache and a summary computed by learned queries.
These drafters see far context only through a summary or the target's recent hidden states.

\paragraph{Reading the target's cache.}
Reading the target's cache in place of building one goes back to autoregressive drafters.
Where to look in the cache is learned by the drafter, fixed by a rule, or tied to a sparse target.
In GliDe~\citep{du2024glide} and LongSpec~\citep{LongSpec}, the drafter's attention over the cache uses queries that it learns, and LongSpec limits the drafter's own self-attention to a sliding window.
KVShot~\citep{liu2026kvshot} compares such drafters with EAGLE-3~\citep{li2025eagle3scalinginferenceacceleration}, which uses the target's hidden states, and finds that shallow drafters have difficulty estimating the target's queries.
Among parallel drafters, H-Spec~\citep{jiang2026hspec} reuses the target's keys and values in place within a window of 2,048 tokens.
DFly2~\citep{liu2026dfly2} reads the cache of a natively sparse target at the positions that the target's indexer selects, and trains the attention weights it copies from the target.
Unlike these drafters, \method learns no queries for this read: in every draft layer, frozen copies of one group of the target's attention heads form them from the drafter's own states.
We find that this group reaches far context up to 1M tokens and that frozen copies get more tokens accepted than trained ones (\cref{sec:reading}).
The same heads select the positions to read, so the target need not be sparse.
\Cref{app:related} discusses further related work.

\section{One Reader Is Enough}
\label{sec:reading}
For far information, a drafter can borrow one group of the target's attention heads, the reader.
We show that the target has such a group, that a drafter can borrow it, and that it is enough for all draft layers.

\subsection{Background}
\label{sec:background}

\paragraph{Speculative decoding.}
In each round, a drafter proposes several draft tokens at once, and the target checks them together in one step.
The target keeps them in order until it rejects one, and then adds a token of its own.
We report the \emph{tokens accepted per step}: how many tokens one round adds to the output on average, the target's token included.

\paragraph{Parallel drafters on long inputs.}
\label{sec:limits}
Trained for Qwen3.5-4B on sequences no longer than 4K tokens, DSpark~\citep{cheng2026dspark} attends to every input position with its own keys and values and gets 5.37 tokens per step with 4K-token inputs of RULER~\citep{hsieh2024ruler} and 1.16 with 128K-token inputs (\cref{tab:onem}).
Held to its last 4,096 positions, as windowed drafters~\citep{inco2026dflash2,valliappan2026windowed,jafari2026long} are, it averages 2.83 tokens per step over the 20 long-input sets of \cref{tab:window_tab2}, against 1.87 when it attends to every position.
Three more epochs with sequences of up to 64K tokens raise it above the windowed version, but by less on longer inputs (\cref{sec:windows}): its own attention reads far context well only up to about its training length.
The target, by contrast, has attended to every position and keeps their keys and values in its KV cache.

\subsection{The Target Has a Reader}
\label{sec:finding}

\begin{figure}[t]
  \centering
  \includegraphics[width=\columnwidth]{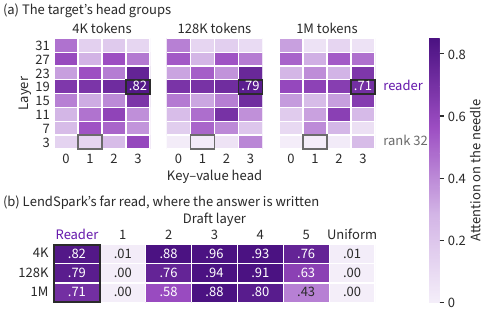}
  \caption{\textbf{The reader attends to the needle from 4K to 1M tokens, and so does the far read of draft layers 2 to 5} (Qwen3.5-4B). Colour: the share of attention on the needle, the sentence that holds the answer, while the answer is written. (a) Each cell is one of the target's head groups (single-needle tasks of RULER). Black frame: the reader, with its share; grey frame: the group ranked last. (b) The reader and the far read of each draft layer of LendSpark, on the questions of (a); \cref{tab:landing} gives all eight needle tasks of RULER. Uniform: the needle's share of the positions read.}
  \label{fig:mechanism}
\end{figure}

\citet{wu2024retrieval} find that a few attention heads, which they call retrieval heads, copy the needed tokens from a long input, and that the same heads do so after further training extends the model to longer inputs.
We look for one group that a drafter can borrow at every input length.

In our targets, several query heads share one key--value head.
We score them as one \emph{head group}, since the target caches keys and values once per group.
On the needle tasks of RULER, one sentence of the input, the needle, holds the answer.
While the target writes this answer, we measure what share of each group's attention goes to the needle.

We rank the groups at 128K tokens, with sentences of the same form for other keys in the input.
We find that the group ranked first also leads on the single-needle tasks at every length, on all three targets (\cref{app:srh}).
On Qwen3.5-4B, it puts 0.82, 0.79 and 0.71 of its attention on the needle at 4K, 128K and 1M tokens, although the input grows 256 times (\cref{fig:mechanism}a).
We call it the \emph{reader}: chosen once at 128K, it finds far context up to 1M tokens.

\subsection{A Drafter Can Borrow the Reader}
\label{sec:borrow}
For each input position, the target caches the reader's keys and values, and a drafter can borrow the reader by running frozen copies of its heads over this cache.
We call this read through the copies the \emph{far read}.
The copies turn the drafter's own states into queries, although these heads were trained on the states of the target, so the far read could miss the needle.
We find that it reaches the needle from draft layer 2 on, and that layers 3 and 4 put even more attention there than the reader does in the target.

We measure this with LendSpark (\cref{sec:method}), whose layers attend to the last 128 tokens and read the rest through the copies.
On the single-needle tasks of RULER, we take the positions whose next token belongs to the answer (\cref{fig:mechanism}b).
In draft blocks that start at these positions, the far read of draft layers 2 to 5 gives 0.43 to 0.96 of its attention to the needle, and a uniform read gives it at most 0.01.
At 1M tokens, layers 3 and 4 give it 0.88 and 0.80, against 0.71 for the reader in the target.
In draft layer 1, the queries come from the embedding of the mask token, which holds no information about the input, so its far read is as spread as a uniform read.
On all eight needle tasks of \cref{tab:landing}, at most 0.03 of a layer's far read falls on the needle in draft blocks before the question, where no token of the needle is to be predicted.
So from layer 2 on, the drafter's own states are enough to query the reader.

\subsection{One Reader Serves Every Draft Layer}
\label{sec:onereader}

\begin{table}[t]
  \caption{\textbf{One reader in every draft layer is enough} (Qwen3.5-4B, one epoch of training; tokens accepted per step, averaged over \cref{tab:general} (Short) and over \cref{tab:long} at each length). Rank first: every draft layer borrows the reader; five groups: one per layer, the reader in layer 1 (first) or layer 2 (second); ranks 1 and 2: every layer borrows both. Target KV cache: draft layer $i$ starts as a copy of target layer 3, 11, 19, 23 or 31, with its query projection (Q) trained or with Q, K and V frozen.}
  \label{tab:ablation}
  \centering
  \small
  \setlength{\tabcolsep}{5pt}
  \begin{tabular}{lcccc}
  \toprule
  Variant & Short & 32K & 64K & 128K \\
  \midrule
  \multicolumn{5}{@{}l}{\textit{Borrowed heads (1 epoch)}} \\
  \rowcolor{oursrow}\quad rank first & 4.43 & 4.54 & 4.83 & 4.74 \\
  \quad five groups, reader first & 4.37 & 4.22 & 4.42 & 4.30 \\
  \quad five groups, reader second & 4.40 & 4.39 & 4.64 & 4.53 \\
  \quad ranks 1 and 2 & 4.44 & 4.57 & 4.85 & 4.75 \\
  \quad trained without far read & 4.23 & 3.24 & 3.34 & 3.19 \\
  \midrule
  \multicolumn{5}{@{}l}{\textit{Target KV cache (1 epoch)}} \\
  \quad Q trained & 4.23 & 3.94 & 4.10 & 4.00 \\
  \quad Q, K, V frozen & 4.13 & 3.80 & 3.92 & 3.81 \\
  \bottomrule
  \end{tabular}
\end{table}

All five draft layers of LendSpark borrow the same reader, and with this one group it gets more tokens accepted than with five groups or five whole target layers (\cref{tab:ablation}).
From 32K to 128K tokens, LendSpark gets 4.54--4.83 tokens per step with the reader, and 3.19--3.34 when trained without it.

When the five draft layers borrow five different groups, the drafter gets 4.22--4.42 tokens per step.
The reader is then in layer 1, whose far read is close to uniform (\cref{sec:borrow}).
Moved to layer 2, it gives 4.39--4.64, still less than in every layer.
When every layer borrows the two best groups, the drafter gets 4.57--4.85, so a second group adds little.
Whole target layers can also read for a drafter.
As in DFly2~\citep{liu2026dfly2}, each draft layer then starts as a copy of one target layer and reads that layer's cache, with no window of its own.
With five copied layers, the drafter gets 3.94--4.10 when their query projections are trained, and 3.80--3.92 when these are frozen as well.

Which group is borrowed matters.
In \cref{sec:ablation}, borrowing the group ranked last of the 32 in \cref{fig:mechanism} gives 3.19--3.35, as few as with no far read.
GliDe and LongSpec read the target's cache with query projections that the drafter learns (\cref{sec:related}).
When both read every position, trained copies of the reader (Q, K and V) give 4.19--4.44 and frozen ones 4.51--4.81 (\cref{tab:ablation_sets}).
The drafter needs one group, borrowed as it is, and \cref{sec:method} builds \method on this finding.

\section{\method: Learn Near, Borrow Far}
\label{sec:method}

\begin{figure*}[t]
  \centering
  \includegraphics[width=\textwidth]{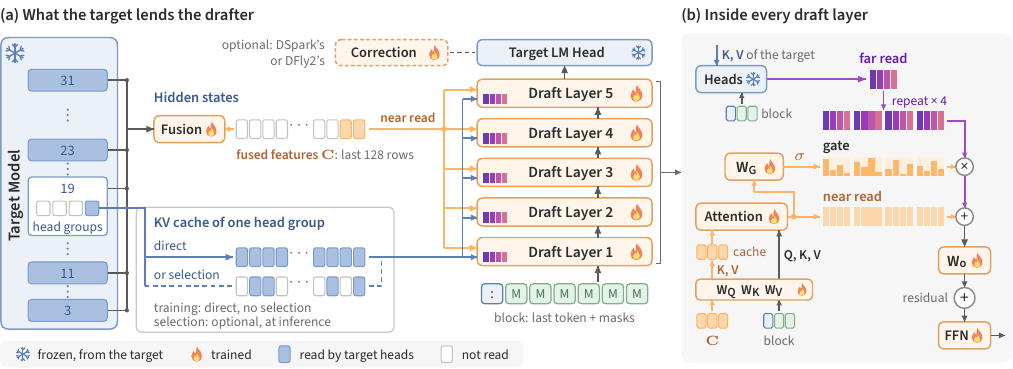}
  \caption{\textbf{\method at inference} (target Qwen3.5-4B). (a)~Near read (orange): every draft layer reads the last 128 tokens with its own trained heads. Far read (purple): it reads the whole input with frozen copies of one head group of target layer~19, using the keys and values that the target has cached. (b)~Inside a draft layer, the far read is repeated to 16 heads, scaled by a gate computed from the near read, and added to the near read. Snowflakes: frozen; flames: trainable; dashed: optional. Gate values and picked cells are schematic.}
  \label{fig:arch}
\end{figure*}

With \method, the drafter learns only the near read and borrows the far read from the target (\cref{fig:arch}).
Each layer of the drafter attends, with its own weights, to a small fixed window of recent tokens: continuing from these tokens is the same task at every input length, and the drafter learns it from short sequences.
For the far context, each layer runs frozen copies of the reader of \cref{sec:finding} on the target's KV cache, and at each token, a gate computed from the recent tokens scales the result.
The drafter then keeps a small KV cache of fixed size and reads everything older than the window through this one head group.

\label{sec:heads}

\paragraph{Near read: learned.}
Like DFlash and DSpark, a \method drafter proposes a whole block of draft tokens at once.
Its input is a block of $B$ tokens: the last accepted token, then $B-1$ mask tokens.
For the context before the block, it uses hidden states of the target.
As in DFlash, a trained projection $W_c$ with RMSNorm turns the hidden states of $r$ target layers into one vector per token.
For the $t$ tokens that the target has processed, these vectors form the \emph{fused features} $\mathbf{C}\in\mathbb{R}^{t\times d}$ (\cref{fig:arch}\,(a)).
In DFlash, the block attends to all rows of $\mathbf{C}$.
In \method, it attends only to the last $W$ rows, the near window.
In draft layer $\ell$, the block $\mathbf{Z}_\ell\in\mathbb{R}^{B\times d}$ gives the queries.
The window and the block together, $\mathbf{X}_\ell=[\mathbf{C}_{t-W+1:t};\,\mathbf{Z}_\ell]$, give the keys and values:
\begin{gather}
  \mathbf{Q}_\ell=\mathbf{Z}_\ell W^{Q}_\ell,\quad
  \mathbf{K}_\ell=\mathbf{X}_\ell W^{K}_\ell,\quad
  \mathbf{V}_\ell=\mathbf{X}_\ell W^{V}_\ell,
  \label{eq:qkv}\\
  \mathbf{h}^{\mathrm{near}}_\ell
  = \operatorname{softmax}\!\left(\frac{\mathbf{Q}_\ell\mathbf{K}_\ell^{\top}}{\sqrt{d_h}}\right)\mathbf{V}_\ell.
  \label{eq:near}
\end{gather}
The projections $W^{Q}_\ell$, $W^{K}_\ell$ and $W^{V}_\ell$ are trained.
The layer has $H$ heads of dimension $d_h$, and $\mathbf{h}^{\mathrm{near}}_\ell\in\mathbb{R}^{B\times Hd_h}$ joins their outputs.
The window has a fixed size, so the near read has the same cost at every input length, and the drafter caches nothing older than the window.

\paragraph{Far read: borrowed.}
The far read covers the whole input.
It uses the reader of \cref{sec:finding}, head group $g$ of target layer $s$.
The block $\mathbf{Z}_\ell$ again gives the queries, now through $W^{Q}_{s,g}$, a frozen copy of the reader's query projection.
The reader's keys $\mathbf{K}^{(s,g)}_t$ and values $\mathbf{V}^{(s,g)}_t$ for all $t$ tokens are already in the target's KV cache, and the block attends to them:
\begin{equation}
  \mathbf{h}^{\mathrm{far}}_\ell
  = \operatorname{softmax}\!\left(
      \frac{\mathbf{Z}_\ell W^{Q}_{s,g}\,\mathbf{K}^{(s,g)\top}_t}{\sqrt{d_h}}
    \right)\mathbf{V}^{(s,g)}_t.
  \label{eq:far}
\end{equation}
All draft layers use the same $W^{Q}_{s,g}$, and the far read has no trainable weight of its own.
We choose the reader once per target, on inputs of 128K tokens.
It is the head group that attends most to the needle, measured on its four best query heads (\cref{app:choose}).
These $G=4$ heads are all the heads of a group in Qwen3.5 and four of the 16 in MiniCPM5-15B-A2.5B.

\paragraph{The near read gates the far read.}
Each draft layer adds the far read to its near read, and a gate decides how much of the far read to take (\cref{fig:arch}\,(b)).
The far read has only $G$ heads, so it is first repeated $H/G$ times to match the $H$ heads of the layer.
The gate is computed from the near read, which holds what the recent tokens tell the layer:
\begin{equation}
  \mathbf{o}_\ell
  = \operatorname{rep}\!\left(\mathbf{h}^{\mathrm{far}}_\ell\right)\odot
    \sigma\!\left(\mathbf{h}^{\mathrm{near}}_\ell W^{G}_\ell\right)
    + \mathbf{h}^{\mathrm{near}}_\ell.
  \label{eq:gate}
\end{equation}
Here $\operatorname{rep}$ is the repetition, $\sigma$ is the sigmoid, and $W^{G}_\ell\in\mathbb{R}^{Hd_h\times Hd_h}$ is a trained matrix.
This matrix is the only trainable weight that \method adds to a draft layer.
The output projection $W^{O}_\ell$, the residual connection and the feed-forward network then follow as in a standard layer (\cref{alg:reads}).

\paragraph{Dense training, sparse inference.}
Training with \method needs neither a target with sparse attention nor sequences longer than 4K tokens.
The target runs once over each training sequence, which gives the hidden states for $\mathbf{C}$ and the reader's keys and values, and the drafter keeps its own loss, data and optimizer.
The far read takes every position (\emph{direct}), so no position has to be selected, and \method trains on full-attention and hybrid targets alike.

At inference, the drafter's own KV cache holds only the window, so only the far read costs more as the input grows.
On long inputs, the far read can instead take only the blocks of 64 positions that the reader's heads pick once per round for all draft layers (\emph{selection}).
These heads score the positions in the target's verification pass, and we fuse the sum over each block into its FlashAttention-3 kernel~\citep{shah2024flashattention3}, so selection adds about 1\% to a round (\cref{app:modes}).
The cost of the far read then hardly changes with the input length, and selection needs no training.

\section{Experiments}
\label{sec:experiments}

\begin{table*}[t]
  \caption{Tokens accepted per step on general-purpose benchmarks. Each cell gives $T=0$\,/\,$T=1$: greedy decoding / sampling at temperature 1. Bold: best drafter of the target at each temperature. MiniCPM5-15B-A2.5B and LendFly2 are in \cref{tab:lendfly2_minicpm5}, and \cref{tab:general_full,tab:long_full} give every drafter on every set.}
  \label{tab:general}
  \centering
  \small
  \setlength{\tabcolsep}{3pt}
  \begin{tabular}{lcccccccccc}
  \toprule
   & \multicolumn{3}{c}{Math} & \multicolumn{3}{c}{Code} & \multicolumn{3}{c}{Chat} & \multicolumn{1}{c}{Overall} \\
  \cmidrule(lr){2-4} \cmidrule(lr){5-7} \cmidrule(lr){8-10} \cmidrule(lr){11-11}
  Drafter & GSM8K & MATH & AIME25 & MBPP & HumanEval & LCB & MT-Bench & Alpaca & Arena-Hard & Avg. \\
  \midrule
  \multicolumn{11}{@{}l}{\textit{Qwen3.5-4B}} \\
  \quad DFlash & 5.52/4.61 & 5.30/4.42 & 4.68/3.71 & 4.27/3.45 & 4.94/4.01 & 3.76/3.01 & 3.10/2.70 & 2.82/2.45 & 2.92/2.46 & 4.15/3.42 \\
  \rowcolor{oursrow}\quad LendFlash & 5.62/4.74 & 5.42/4.58 & 4.77/3.87 & 4.46/3.64 & 5.08/4.21 & 3.85/3.13 & 3.22/2.86 & 2.95/2.61 & 3.03/2.60 & 4.27/3.58 \\
  \quad DSpark & 5.97/5.38 & 5.76/5.25 & 5.08/4.51 & 4.77/4.19 & 5.36/4.74 & 4.19/3.68 & 3.39/3.21 & 3.09/2.92 & 3.08/2.80 & 4.52/4.08 \\
  \quad LongSpark & 5.98/5.36 & 5.74/5.25 & 5.10/4.51 & 4.89/4.28 & 5.31/4.68 & 4.09/3.62 & 3.43/3.24 & 3.18/2.99 & 3.04/2.79 & 4.53/4.08 \\
  \rowcolor{oursrow}\quad LendSpark & \textbf{6.14}/\textbf{5.56} & \textbf{5.93}/\textbf{5.44} & \textbf{5.30}/\textbf{4.70} & \textbf{5.03}/\textbf{4.41} & \textbf{5.60}/\textbf{4.99} & \textbf{4.34}/\textbf{3.82} & \textbf{3.58}/\textbf{3.39} & \textbf{3.29}/\textbf{3.11} & \textbf{3.27}/\textbf{2.98} & \textbf{4.72}/\textbf{4.27} \\
  \midrule
  \multicolumn{11}{@{}l}{\textit{Qwen3.5-9B}} \\
  \quad DFlash & 5.74/5.07 & 5.44/4.66 & 4.77/3.97 & 4.46/3.70 & 5.31/4.48 & 3.70/3.15 & 3.17/2.79 & 2.91/2.54 & 2.92/2.45 & 4.27/3.65 \\
  \rowcolor{oursrow}\quad LendFlash & 5.85/5.21 & 5.57/4.83 & 4.92/4.19 & 4.62/3.89 & 5.49/4.69 & 3.80/3.28 & 3.31/2.97 & 3.05/2.72 & 3.04/2.60 & 4.41/3.82 \\
  \quad DSpark & 6.23/5.87 & 5.93/5.54 & 5.28/4.90 & 5.03/4.54 & 5.80/5.21 & 4.14/3.86 & 3.52/3.38 & 3.26/3.09 & 3.17/2.86 & 4.71/4.36 \\
  \quad LongSpark & 6.19/5.78 & 5.87/5.45 & 5.18/4.78 & 5.05/4.51 & 5.74/5.15 & 4.04/3.77 & 3.50/3.32 & 3.26/3.08 & 3.04/2.77 & 4.65/4.29 \\
  \rowcolor{oursrow}\quad LendSpark & \textbf{6.32}/\textbf{5.96} & \textbf{6.03}/\textbf{5.62} & \textbf{5.37}/\textbf{4.99} & \textbf{5.15}/\textbf{4.65} & \textbf{5.92}/\textbf{5.36} & \textbf{4.23}/\textbf{3.95} & \textbf{3.64}/\textbf{3.48} & \textbf{3.37}/\textbf{3.20} & \textbf{3.26}/\textbf{2.95} & \textbf{4.81}/\textbf{4.46} \\
  \bottomrule
  \end{tabular}
\end{table*}

\begin{table*}[t]
  \caption{Tokens accepted per step on long inputs with greedy decoding; \method drafters read 1,024 selected positions on every set (\cref{app:modes}). Bold: best drafter of the target. LSpec: LongSpec; CSpan: CodeSpan; LSWE: LongSWE; ALB: AgentLongBench; SWE: SWE-bench (oracle); MemAgent: HotpotQA questions among Wikipedia paragraphs~\citep{yu2026memagent}. Avg.: mean of all columns.}
  \label{tab:long}
  \centering
  \small
  \newcommand{\nd}{\setbox0\hbox{0.00}\hbox to\wd0{\hss--\hss}}
  \setlength{\tabcolsep}{1.5pt}
  \begin{tabular}{lccccccccccccccccccccc}
  \toprule
   & \multicolumn{1}{c}{LSpec} & \multicolumn{1}{c}{CSpan} & \multicolumn{4}{c}{LSWE} & \multicolumn{3}{c}{ALB} & \multicolumn{3}{c}{SWE} & \multicolumn{4}{c}{RULER} & \multicolumn{4}{c}{MemAgent} & \multicolumn{1}{c}{Avg.} \\
  \cmidrule(lr){4-7} \cmidrule(lr){8-10} \cmidrule(lr){11-13} \cmidrule(lr){14-17} \cmidrule(lr){18-21}
  Drafter & 32K & 64K & 32K & 64K & 128K & 1M & 32K & 64K & 128K & 32K & 64K & 128K & 32K & 64K & 128K & 1M & 28K & 57K & 113K & 910K &  \\
  \midrule
  \multicolumn{22}{@{}l}{\textit{Qwen3.5-4B}} \\
  \hspace{0.5em}DFlash & 2.14 & 1.39 & 2.17 & 1.33 & 1.09 & 1.16 & 2.38 & 1.54 & 1.18 & 2.27 & 1.37 & 1.13 & 2.03 & 1.15 & 1.05 & 1.06 & 2.28 & 1.56 & 1.15 & 1.22 & 1.53 \\
  \rowcolor{oursrow}\hspace{0.5em}LendFlash & 3.47 & 4.76 & 3.96 & 3.97 & 3.83 & 3.57 & 5.41 & 5.57 & 5.58 & 4.79 & 5.16 & 5.06 & 5.40 & 5.25 & 5.13 & 3.93 & 3.95 & 4.01 & 4.08 & 3.64 & 4.53 \\
  \hspace{0.5em}DSpark & 2.59 & 1.73 & 2.58 & 1.54 & 1.26 & 1.35 & 3.09 & 1.96 & 1.46 & 2.70 & 1.75 & 1.24 & 2.38 & 1.43 & 1.16 & 1.18 & 2.89 & 2.08 & 1.45 & 1.62 & 1.87 \\
  \hspace{0.5em}LongSpark & 3.27 & 3.86 & 3.35 & 3.22 & 3.13 & 3.04 & 3.32 & 3.18 & 3.02 & 3.73 & 3.97 & 3.56 & 3.22 & 3.23 & 3.14 & 2.88 & 3.52 & 3.63 & 3.53 & 3.39 & 3.36 \\
  \rowcolor{oursrow}\hspace{0.5em}LendSpark & \textbf{3.76} & \textbf{5.20} & \textbf{4.30} & \textbf{4.36} & \textbf{4.09} & \textbf{3.97} & \textbf{5.90} & \textbf{5.98} & \textbf{5.99} & \textbf{5.14} & \textbf{5.43} & \textbf{5.47} & \textbf{5.77} & \textbf{5.59} & \textbf{5.43} & \textbf{4.31} & \textbf{4.44} & \textbf{4.52} & \textbf{4.52} & \textbf{4.10} & \textbf{4.91} \\
  \midrule
  \multicolumn{22}{@{}l}{\textit{Qwen3.5-9B}} \\
  \hspace{0.5em}DFlash & 2.23 & 1.64 & 2.30 & 1.47 & 1.18 & 1.29 & 2.47 & 1.54 & 1.26 & 2.68 & 1.60 & 1.20 & 2.48 & 1.56 & 1.11 & 1.19 & 2.67 & 1.85 & 1.33 & 1.56 & 1.73 \\
  \rowcolor{oursrow}\hspace{0.5em}LendFlash & 3.20 & 4.83 & 3.66 & 3.75 & 3.60 & 3.71 & 5.22 & 5.70 & 5.76 & 5.23 & 4.82 & 4.76 & 5.66 & 5.56 & 5.55 & 4.47 & 4.03 & 4.09 & 4.23 & 3.76 & 4.58 \\
  \hspace{0.5em}DSpark & 2.49 & 1.87 & 2.41 & 1.57 & 1.28 & 1.48 & 2.79 & 1.92 & 1.46 & 2.41 & 1.53 & 1.25 & 2.74 & 1.60 & 1.20 & 1.28 & 3.01 & 2.18 & 1.54 & 1.73 & 1.89 \\
  \hspace{0.5em}LongSpark & 3.06 & 4.00 & 3.12 & 3.15 & 3.24 & 3.23 & 3.37 & 3.24 & 3.16 & 3.92 & 3.71 & 3.78 & 3.40 & 3.36 & 3.37 & 3.14 & 3.62 & 3.73 & 3.67 & 3.63 & 3.44 \\
  \rowcolor{oursrow}\hspace{0.5em}LendSpark & \textbf{3.44} & \textbf{5.22} & \textbf{3.96} & \textbf{4.09} & \textbf{3.91} & \textbf{4.06} & \textbf{5.65} & \textbf{6.15} & \textbf{6.21} & \textbf{5.55} & \textbf{5.09} & \textbf{5.08} & \textbf{5.88} & \textbf{5.76} & \textbf{5.72} & \textbf{4.69} & \textbf{4.44} & \textbf{4.50} & \textbf{4.53} & \textbf{4.14} & \textbf{4.90} \\
  \bottomrule
  \end{tabular}
\end{table*}

\subsection{Experimental Setup}
\label{sec:setup}

\paragraph{Models and drafters.}
The targets are Qwen3.5-4B and Qwen3.5-9B~\citep{qwen2026qwen35} and MiniCPM5-15B-A2.5B~\citep{minicpm2025minicpm4,openbmb2026minicpm5}.
On Qwen3.5, we test \method on three variants of parallel drafters (\cref{sec:heads}): LendFlash, LendSpark and LendFly2 keep the losses of DFlash~\citep{chen2026dflash}, DSpark~\citep{cheng2026dspark} and DFly2~\citep{liu2026dfly2}.
We compare them with DFlash, DSpark and LongSpark~\citep{he2026longspark}.
DFly2 itself needs a sparse-attention target and does not run on Qwen3.5.
To test \method on a full-attention target, we also compare LendSpark with DSpark on MiniCPM5-15B-A2.5B.
All drafters on all three targets have the same layout.
Each has five draft layers, proposes seven tokens per step, combines the hidden states of five layers of the target and reuses the target's embedding and LM head.
A \method drafter attends to the $W=128$ most recent tokens, the smallest of three window sizes that give about the same acceptance (\cref{sec:ablation}).
The reader it borrows is key--value head 3 of layer 19 on Qwen3.5, and key--value head 1 of layer 20 with four of its 16 query heads on MiniCPM5-15B-A2.5B, counted from 0 (\cref{app:srh}).
All drafters, the baselines included, are trained with one recipe on sequences no longer than 4K tokens, and \cref{app:setup} gives the details.

\paragraph{Benchmarks.}
We report the tokens accepted per step, the target's own token included (at most eight), pooled over all steps of a set.
The general-purpose sets of \cref{tab:general} are GSM8K~\citep{cobbe2021training}, MATH-500~\citep{lightman2023let}, AIME 2025~\citep{AIME}, MBPP~\citep{austin2021program}, HumanEval~\citep{chen2021evaluating}, LiveCodeBench~\citep[LCB;][]{jain2024livecodebench}, MT-Bench~\citep{zheng2023judging}, Alpaca~\citep{alpaca} and Arena-Hard v2~\citep{li2024crowdsourced}.
The long inputs of \cref{tab:long} come from LongSpec~\citep{LongSpec}, CodeSpan~\citep{he2026longspark}, LongSWE~\citep[LSWE;][]{rando2025longcodebench}, AgentLongBench~\citep[ALB;][]{fang2026agentlongbench}, SWE-bench (oracle)~\citep{jimenez2024swebench}, RULER~\citep{hsieh2024ruler} and MemAgent~\citep{yu2026memagent}, each at one or more of about 32K, 64K, 128K and 1M tokens.
\Cref{tab:sets} gives the number of inputs in each set.
On these inputs, a \method drafter reads 1,024 selected positions (\cref{sec:heads}), and every position on shorter ones.
Decoding is greedy, and the general-purpose sets are also sampled at temperature 1.
All experiments use NVIDIA H100 GPUs, and \cref{app:setup} describes how the inputs are chosen and how the targets run at 1M tokens.

\subsection{Acceptance Benchmark}
\label{sec:acceptance}

\paragraph{Short inputs.}
With both Qwen3.5 targets and at both temperatures, LendFlash and LendSpark get more tokens accepted than DFlash and DSpark on all nine general-purpose sets (\cref{tab:general}).
With greedy decoding, LendSpark averages 4.72 tokens per step with Qwen3.5-4B and 4.81 with Qwen3.5-9B, against 4.52 and 4.71 for DSpark.
On these short inputs, DFlash and DSpark still read the whole input with their own attention, and borrowing the target's reader in its place raises the average by 0.10--0.20 tokens per step.

\paragraph{Long inputs.}
Past the training length, \method drafters get several times as many tokens accepted as their baselines, 2.6--3.0$\times$ for LendFlash and LendSpark against DFlash and DSpark on average over the 20 columns of \cref{tab:long}.
On each benchmark with several lengths, the gain grows from 1.5--2.7$\times$ at about 32K tokens to 2.9--5.0$\times$ at about 128K, because DFlash and DSpark fall from 2.03--3.09 to 1.05--1.54 tokens per step.
At 128K tokens, LendSpark gets the first draft accepted in 90\% of rounds and all seven in 40\%, against 21\% and 0\% for DSpark (\cref{fig:block}).
LongSpark stays at 2.88--4.00 tokens per step, below LendSpark in every column of \cref{tab:long}.
At 1M tokens, LendFlash and LendSpark keep most of their acceptance, 3.57--4.69 tokens per step on LSWE, RULER and MemAgent, 2.4--3.8$\times$ as many as DFlash and DSpark.
On the RULER questions that the target answers correctly at 1M, LendSpark gets 5.02 with Qwen3.5-4B and 5.06 with Qwen3.5-9B (\cref{app:onem}).
The gain goes beyond copied text: in rounds that do not repeat the input, LendSpark gets 3.96 with Qwen3.5-4B, LongSpark 3.21 and DSpark 1.80.
On variable tracking and aggregation in RULER, which draw on many places of the input, it gets 3.20--4.62 at 1M, LongSpark 1.64--4.13 and DSpark 1.00--1.17 (\cref{app:gain}, also by draft position).

\begin{table}[h!]
  \caption{Means over the sets of \cref{tab:general,tab:long}, for LendFly2 (Qwen3.5) and MiniCPM5-15B-A2.5B; long inputs by length and over all 20 (Avg.). \Cref{tab:general_full,tab:long_full} give every set. Bold: the better drafter on MiniCPM5-15B-A2.5B.}
  \label{tab:lendfly2_minicpm5}
  \centering
  \small
  \setlength{\tabcolsep}{3pt}
  \begin{tabular}{lccccccc}
  \toprule
  & \multicolumn{2}{c}{General} & \multicolumn{5}{c}{Long} \\
  \cmidrule(lr){2-3} \cmidrule(lr){4-8}
  Drafter & $T=0$ & $T=1$ & 32K & 64K & 128K & 1M & Avg. \\
  \midrule
  \multicolumn{8}{@{}l}{\textit{Qwen3.5-4B}} \\
  \rowcolor{oursrow}\quad LendFly2 & 4.82 & 4.37 & 4.97 & 5.28 & 5.16 & 4.21 & 5.00 \\
  \midrule
  \multicolumn{8}{@{}l}{\textit{Qwen3.5-9B}} \\
  \rowcolor{oursrow}\quad LendFly2 & 4.91 & 4.56 & 4.84 & 5.15 & 5.08 & 4.40 & 4.92 \\
  \midrule
  \multicolumn{8}{@{}l}{\textit{MiniCPM5-15B-A2.5B}} \\
  \quad DSpark & \textbf{4.15} & \textbf{3.78} & 1.74 & 1.23 & 1.11 & 1.13 & 1.34 \\
  \rowcolor{oursrow}\quad LendSpark & 4.13 & 3.76 & \textbf{4.03} & \textbf{4.17} & \textbf{3.84} & \textbf{3.47} & \textbf{3.94} \\
  \bottomrule
  \end{tabular}
\end{table}

\paragraph{Other drafters and targets.}
\label{sec:existing}
\method changes only how the draft layers read, so it fits other parallel drafters and full-attention targets (\cref{tab:lendfly2_minicpm5}).
LendSpark gets more tokens accepted than LendFlash on every set of \cref{tab:general,tab:long}, and LendFly2 has the highest averages of the three with both targets.
LendFly2 decodes slower than LendSpark, at 2.12$\times$ against 2.88$\times$ with Qwen3.5-4B (\cref{tab:speed_general}), since its Hidden Correction computes the output distribution seven times per step.
On MiniCPM5-15B-A2.5B, LendSpark stays within 0.04 tokens per step of DSpark on the nine general-purpose sets (\cref{tab:general_full}).
Over the 20 long-input sets, it averages 3.94 against 1.34 (\cref{tab:long_full}).

\subsection{Windows and Long Training}
\label{sec:windows}
\begin{table}[t]
  \caption{Tokens accepted per step by input length (Qwen3.5-4B): the mean over the sets of \cref{tab:long} at each length and over all 20 (Avg.), which \cref{tab:window_tab2} lists one by one. 4K: reading only the last 4,096 positions of the input; +\,LongAlign: three more epochs of training on LongAlign-10K with sequences of at most 64K tokens.}
  \label{tab:window_levels}
  \centering
  \small
  \setlength{\tabcolsep}{4pt}
  \begin{tabular}{lccccc}
  \toprule
  Drafter & 32K & 64K & 128K & 1M & Avg. \\
  \midrule
  DFlash & 2.21 & 1.39 & 1.12 & 1.14 & 1.53 \\
  \hspace{0.5em}+\,LongAlign & 3.99 & 3.70 & 2.69 & 2.46 & 3.35 \\
  DFlash\,4K & 2.71 & 2.70 & 2.49 & 2.40 & 2.61 \\
  \rowcolor{oursrow}LendFlash & 4.50 & 4.79 & 4.73 & 3.71 & 4.53 \\
  \midrule
  DSpark & 2.71 & 1.75 & 1.31 & 1.38 & 1.87 \\
  \hspace{0.5em}+\,LongAlign & 4.35 & 4.12 & 3.09 & 2.79 & 3.73 \\
  DSpark\,4K & 2.94 & 2.92 & 2.65 & 2.69 & 2.83 \\
  \rowcolor{oursrow}LendSpark & 4.88 & 5.18 & 5.10 & 4.13 & 4.91 \\
  \bottomrule
  \end{tabular}
\end{table}

\begin{figure}[t]
  \centering
  \includegraphics[width=\columnwidth]{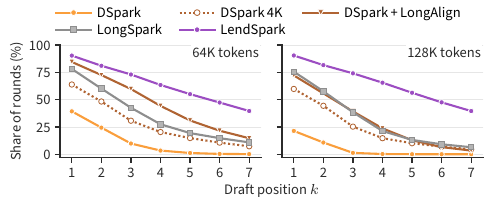}
  \caption{\textbf{Acceptance along the block} (Qwen3.5-4B, sets and labels as in \cref{tab:window_levels}): share of rounds that accept at least $k$ drafts.}
  \label{fig:block}
\end{figure}
Drafters that read the input themselves can also keep more of their acceptance with a window of recent positions or with training on longer sequences.
\Cref{tab:window_levels,fig:block} compare both with \method, and \cref{tab:window_tab2} gives every set.
Held to its last 4,096 positions, its training length, DSpark gets 2.65--2.94 tokens per step from 32K to 1M tokens.
Three more epochs of training on LongAlign-10K~\citep{bai2024longalign}, with sequences of up to 64K tokens, raise DSpark to 4.35 tokens per step at 32K.
Beyond 64K tokens, it falls to 3.09 at 128K and 2.79 at 1M, close to the 2.69 of the 4K window.
LendSpark, trained on at most 4K tokens, gets 4.88--5.18 from 32K to 128K tokens, more than either, and 4.13 at 1M.

\subsection{Speed Benchmark}
\label{sec:speed}

More accepted tokens save time only if drafting itself is cheap, so we measure the decoding speed in SGLang~\citep{zheng2024sglangefficientexecutionstructured} with one request open, averaged over the sets of each length (\cref{tab:speed_general,tab:speed_long}).
Up to 4K tokens, LendSpark and DSpark decode about equally fast on Qwen3.5, at 2.9$\times$ the target's speed with Qwen3.5-4B and 3.2$\times$ with Qwen3.5-9B.
With a longer input DSpark slows down, to 0.8--0.9$\times$ at 128K. From 32K to 1M, LendSpark stays at 3.1--3.4$\times$ with Qwen3.5-4B and 3.3--3.6$\times$ with Qwen3.5-9B.
On MiniCPM5-15B-A2.5B, DSpark is faster up to 4K tokens, with 1.92$\times$ against 1.81$\times$, and on the long inputs LendSpark averages 2.02$\times$ and DSpark 0.75$\times$.
LongSpark gets 2.0--2.6$\times$ on Qwen3.5-4B and 2.2--2.8$\times$ on Qwen3.5-9B from 32K to 1M, below LendSpark at every length.
LendSpark keeps its speedup on long inputs, while DSpark, also trained on at most 4K, ends up slower than the target.

\begin{figure}[t]
  \centering
  \includegraphics[width=\columnwidth]{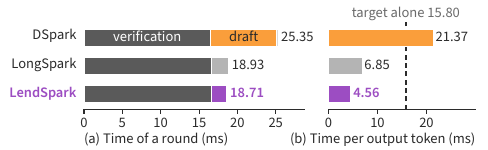}
  \caption{\textbf{Cost of a decoding round on RULER at 1M tokens} (Qwen3.5-4B in SGLang on one H100 GPU, a single request open). (a) Time of a round, split into the target's verification pass and the drafter's pass; (b) time per output token, from runs without the timers of (a), as in \cref{tab:speed_long}.}
  \label{fig:round}
\end{figure}
\paragraph{Cost of a round.}
Each round runs the drafter once and the target once.
\Cref{fig:round} splits a round at 1M tokens, and \cref{tab:round_cost} does so at every length.
The pass of DSpark attends over its own cache of every input position, and its time grows from 1.63\,ms at 4K tokens to 8.66\,ms at 1M.
LendSpark attends over its last 128 tokens and reads 1,024 selected positions, and its pass takes 1.89--1.97\,ms at every length, about as long as that of LongSpark, 2.26--2.33\,ms.
At 1M tokens, LendSpark then takes 4.56\,ms per generated token, against 21.37\,ms for DSpark and 15.80\,ms for the target alone.
LongSpark takes 6.85\,ms, since it gets fewer tokens accepted per step.
Apart from the target's own pass, a round of LendSpark costs as much at 1M tokens as at 4K.

\begin{figure}[t]
  \centering
  \includegraphics[width=\columnwidth]{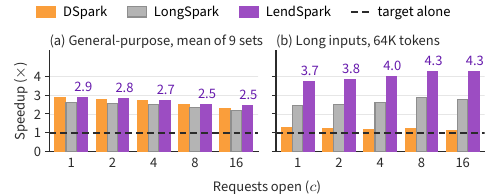}
  \caption{\textbf{Decoding speedup with up to 16 requests open} (Qwen3.5-4B in SGLang on one H100 GPU) over the target alone at the same number $c$ of requests, without the prefill. In (b), every request generates 4,096 tokens (end-of-sequence token ignored).}
  \label{fig:conc}
\end{figure}
\paragraph{Several requests at a time.}
With more requests at once, the decoding speedup of LendSpark falls on short inputs and rises on long ones (\cref{fig:conc}, without the prefill).
On the nine general-purpose sets, it falls from 2.88$\times$ with one request to 2.45$\times$ with 16, 0.01--0.14 above that of DSpark.
On the 64K stream, where every request generates 4,096 tokens, it rises from 3.73$\times$ to 4.25$\times$, while LongSpark stays at 2.46--2.85$\times$ and DSpark at 1.13--1.28$\times$.
The 3.73$\times$ with one request (\cref{tab:speed_4096}) is higher than the 3.3$\times$ average of the 64K sets in \cref{tab:speed_long}, six instead of the stream's four, where each request ends with its answer.
With the prefill counted, a single request with 4,096 output tokens becomes 3.15$\times$ as fast at 64K input tokens, 2.76$\times$ at 128K and 1.42$\times$ at 1M (\cref{tab:speed_4096}).
We analyze the speedup, the throughput and other output lengths in detail in \cref{app:speed_many}.

\subsection{Ablations}
\label{sec:ablation}

\begin{table}[t]
  \caption{\textbf{More ablations of LendSpark} (Qwen3.5-4B; tokens accepted per step; columns and rank first as in \cref{tab:ablation}). Rank 32: the group ranked last; heads trained: the copies of the reader are trained too. Inference only: LendSpark with the far read switched off, or reading all positions in place of 1,024.}
  \label{tab:ablation_more}
  \centering
  \small
  \setlength{\tabcolsep}{5pt}
  \begin{tabular}{lcccc}
  \toprule
  Variant & Short & 32K & 64K & 128K \\
  \midrule
  \rowcolor{oursrow}LendSpark (3 epochs) & 4.72 & 4.88 & 5.18 & 5.10 \\
  \midrule
  \multicolumn{5}{@{}l}{\textit{Borrowed heads (1 epoch)}} \\
  \quad rank 32 & 4.25 & 3.25 & 3.35 & 3.19 \\
  \quad rank first, heads trained & 4.38 & 4.44 & 4.79 & 4.64 \\
  \midrule
  \multicolumn{5}{@{}l}{\textit{Near window (1 epoch)}} \\
  \quad 128 tokens (rank first) & 4.43 & 4.54 & 4.83 & 4.74 \\
  \quad 256 tokens & 4.43 & 4.59 & 4.89 & 4.80 \\
  \quad 512 tokens & 4.44 & 4.59 & 4.89 & 4.78 \\
  \midrule
  \multicolumn{5}{@{}l}{\textit{Inference only (3 epochs)}} \\
  \quad far read switched off & 3.39 & 2.25 & 2.23 & 2.20 \\
  \quad far read, all positions & 4.72 & 4.89 & 5.16 & 5.08 \\
  \bottomrule
  \end{tabular}
\end{table}

\paragraph{A 128-token window is enough.}
The window sets the size of the drafter's own cache, so it should be as small as acceptance allows.
With windows of 128, 256 and 512 tokens, acceptance differs by 0.06 tokens per step or less at each length (\cref{tab:ablation_more,tab:ablation_sets}), and we use 128 tokens.

\paragraph{The drafter relies on the far read, on short inputs too.}
Without the far read at inference, LendSpark has only its 128-token window, and acceptance falls from 4.88--5.18 to 2.20--2.25 tokens per step from 32K to 128K tokens.
It also falls from 4.72 to 3.39 on the short inputs.

\paragraph{Selection costs no acceptance.}
On average at each length from 32K to 128K tokens, reading 1,024 selected positions changes acceptance by 0.02 tokens per step or less against reading every position (\cref{tab:ablation_more}), and \cref{app:positions} compares the two set by set.
On RULER at 1M tokens, selection gets 4.31 tokens per step against 4.01 (\cref{tab:modes}) and shortens the draft pass from 3.69 to 1.97\,ms (\cref{tab:round_cost}).

\section{Conclusion}
\label{sec:conclusion}

We showed that one group of the target's attention heads finds the needed text from 4K to 1M tokens.
With \method, the drafter's own attention covers only the last 128 tokens, and it reads the rest through this group, from the target's cache.
Trained on inputs no longer than 4K tokens, LendSpark averages 4.91 tokens per step over 20 long-input sets from 32K to 1M tokens with Qwen3.5-4B, against 1.87 for DSpark and 3.73 with long-context training. It decodes 3.28$\times$ as fast as the target alone, and DSpark 1.20$\times$.
\method needs neither long-context training nor a drafter cache that grows with the input: the cache stays at 2.5\,MiB.

\section*{Acknowledgement}

This work is funded in part by Federal Ministry of Research, Technology and Space of Germany (BMFTR) - project ID 16IS26046 and by the European Union - European Research Council (ERC) Starting Grant -
Project-ID 101219243. Views and opinions expressed are however those of the author(s) only and do
not necessarily reflect those of the European Union or the European Research Council. Neither the
European Union nor the granting authority can be held responsible for them.

\section*{AI Disclosure Statement}
AI assistants were used to refine the text and to help derive the formulas and proofs.
They also helped write, debug and optimize the code, including the GPU kernels.
All technical content, experimental results, claims, and final text were reviewed and verified by the authors, who made all authorship decisions.

\section*{Impact Statement}
This paper makes large language models decode faster on long inputs.
\method leaves their output unchanged, since the target model verifies every draft token, so it adds no capability or risk beyond those of the target itself.
The drafter's cache keeps a fixed size at any input length, which reduces the memory needed to serve long inputs.
Faster decoding with less memory can cut the latency and the cost of long-context applications, such as agents that read long histories or whole code repositories, and it also makes these models cheaper to run for any purpose.

\setlength{\bibsep}{4.5pt plus 4pt minus 2pt}
\bibliography{references}

\begin{thebibliography}{60}
\providecommand{\natexlab}[1]{#1}
\providecommand{\url}[1]{\texttt{#1}}
\expandafter\ifx\csname urlstyle\endcsname\relax
  \providecommand{\doi}[1]{doi: #1}\else
  \providecommand{\doi}{doi: \begingroup \urlstyle{rm}\Url}\fi

\bibitem[{Anthropic}(2025)]{anthropic2025claudeopus45}
{Anthropic}.
\newblock System card: {Claude Opus 4.5}, 2025.
\newblock URL \url{https://www.anthropic.com/claude-opus-4-5-system-card}.

\bibitem[Austin et~al.(2021)Austin, Odena, Nye, Bosma, Michalewski, Dohan,
  Jiang, Cai, Terry, Le, et~al.]{austin2021program}
Austin, J., Odena, A., Nye, M., Bosma, M., Michalewski, H., Dohan, D., Jiang,
  E., Cai, C., Terry, M., Le, Q., et~al.
\newblock Program synthesis with large language models.
\newblock \emph{arXiv preprint arXiv:2108.07732}, 2021.

\bibitem[Bai et~al.(2024)Bai, Lv, Zhang, He, Qi, Hou, Tang, Dong, and
  Li]{bai2024longalign}
Bai, Y., Lv, X., Zhang, J., He, Y., Qi, J., Hou, L., Tang, J., Dong, Y., and
  Li, J.
\newblock {LongAlign}: A recipe for long context alignment of large language
  models.
\newblock In \emph{Findings of the Association for Computational Linguistics:
  EMNLP 2024}, pp.\  1376--1395, 2024.

\bibitem[Cha et~al.(2026)Cha, Kim, and Cho]{SpecExtend}
Cha, J., Kim, H., and Cho, S.
\newblock {SpecExtend}: A drop-in enhancement for speculative decoding of long
  sequences.
\newblock In \emph{Findings of the Association for Computational Linguistics:
  ACL 2026}, pp.\  43366--43377, 2026.

\bibitem[Chen et~al.(2023)Chen, Borgeaud, Irving, Lespiau, Sifre, and
  Jumper]{chen2023accelerating}
Chen, C., Borgeaud, S., Irving, G., Lespiau, J.-B., Sifre, L., and Jumper, J.
\newblock Accelerating large language model decoding with speculative sampling.
\newblock \emph{arXiv preprint arXiv:2302.01318}, 2023.

\bibitem[Chen et~al.(2026)Chen, Liang, and Liu]{chen2026dflash}
Chen, J., Liang, Y., and Liu, Z.
\newblock {DFlash}: Block diffusion for flash speculative decoding.
\newblock In \emph{Proceedings of the 43rd International Conference on Machine
  Learning}, volume 306 of \emph{Proceedings of Machine Learning Research},
  pp.\  15343--15355. PMLR, 2026.

\bibitem[Chen et~al.(2021)Chen, Tworek, Jun, Yuan, Pinto, Kaplan, Edwards,
  Burda, Joseph, Brockman, et~al.]{chen2021evaluating}
Chen, M., Tworek, J., Jun, H., Yuan, Q., Pinto, H. P. d.~O., Kaplan, J.,
  Edwards, H., Burda, Y., Joseph, N., Brockman, G., et~al.
\newblock Evaluating large language models trained on code.
\newblock \emph{arXiv preprint arXiv:2107.03374}, 2021.

\bibitem[Cheng et~al.(2026)Cheng, Yu, Shao, Li, Xiong, Qian, Zhu, Ma, Zhang,
  Ye, et~al.]{cheng2026dspark}
Cheng, X., Yu, X., Shao, C., Li, J., Xiong, Y., Qian, Y., Zhu, J., Ma, S.,
  Zhang, X., Ye, J., et~al.
\newblock {DSpark}: Confidence-scheduled speculative decoding with
  semi-autoregressive generation.
\newblock \emph{arXiv preprint arXiv:2607.05147}, 2026.

\bibitem[Cobbe et~al.(2021)Cobbe, Kosaraju, Bavarian, Chen, Jun, Kaiser,
  Plappert, Tworek, Hilton, Nakano, et~al.]{cobbe2021training}
Cobbe, K., Kosaraju, V., Bavarian, M., Chen, M., Jun, H., Kaiser, L., Plappert,
  M., Tworek, J., Hilton, J., Nakano, R., et~al.
\newblock Training verifiers to solve math word problems.
\newblock \emph{arXiv preprint arXiv:2110.14168}, 2021.

\bibitem[Comanici et~al.(2025)Comanici, Bieber, Schaekermann, Pasupat,
  Sachdeva, Dhillon, Blistein, Ram, Zhang, Rosen,
  et~al.]{comanici2025gemini25pushingfrontier}
Comanici, G., Bieber, E., Schaekermann, M., Pasupat, I., Sachdeva, N., Dhillon,
  I., Blistein, M., Ram, O., Zhang, D., Rosen, E., et~al.
\newblock Gemini 2.5: Pushing the frontier with advanced reasoning,
  multimodality, long context, and next generation agentic capabilities.
\newblock \emph{arXiv preprint arXiv:2507.06261}, 2025.

\bibitem[{DeepSeek-AI}(2026)]{deepseek2026v41flash}
{DeepSeek-AI}.
\newblock {DeepSeek-V4.1-Flash}: Pushing the limits of {KV} cache compression.
\newblock \emph{arXiv preprint arXiv:2609.19969}, 2026.

\bibitem[Du et~al.(2024)Du, Jiang, Yuanchen, Wu, Yu, Li, Li, Xu, Nie, Tu,
  et~al.]{du2024glide}
Du, C., Jiang, J., Yuanchen, X., Wu, J., Yu, S., Li, Y., Li, S., Xu, K., Nie,
  L., Tu, Z., et~al.
\newblock {GliDe} with a {CaPE}: A low-hassle method to accelerate speculative
  decoding.
\newblock In \emph{Proceedings of the 41st International Conference on Machine
  Learning}, volume 235 of \emph{Proceedings of Machine Learning Research},
  pp.\  11704--11720. PMLR, 2024.

\bibitem[Eldenk et~al.(2026)Eldenk, Mohapatra, Comlek, Oktay, Zhang, and
  Xia]{eldenk2026attention}
Eldenk, D., Mohapatra, P., Comlek, Y., Oktay, K., Zhang, H., and Xia, S.
\newblock Attention drift: What auto-regressive speculative decoding models
  learn.
\newblock In \emph{Advances in Neural Information Processing Systems}, 2026.

\bibitem[Fang et~al.(2026)Fang, Wang, Liu, Lu, Tan, Chen, Zheng, Huang, and
  Qiu]{fang2026agentlongbench}
Fang, S., Wang, Y., Liu, X., Lu, J., Tan, C., Chen, X., Zheng, Y., Huang, X.,
  and Qiu, X.
\newblock {AgentLongBench}: A controllable long benchmark for long-contexts
  agents via environment rollouts.
\newblock \emph{arXiv preprint arXiv:2601.20730}, 2026.

\bibitem[He et~al.(2026{\natexlab{a}})He, Liu, Chen, Shen, He, Liu, Li, Dong,
  and Li]{he2026longspark}
He, H.-Y., Liu, P.-F., Chen, C., Shen, S., He, Q., Liu, R., Li, X., Dong, Z.,
  and Li, M.
\newblock {LongSpark}: Efficient speculative decoding with a fixed-cost
  parallel drafter.
\newblock \emph{arXiv preprint arXiv:2609.37029}, 2026{\natexlab{a}}.

\bibitem[He et~al.(2026{\natexlab{b}})He, Wen, Zhan, Chen, Cui, Lan, and
  Wang]{he2026budgetdraft}
He, L., Wen, J., Zhan, Q., Chen, Y., Cui, K., Lan, Q., and Wang, X.
\newblock {BudgetDraft}: Acceptance-aware multi-view training for sparse-{KV}
  speculative decoding.
\newblock \emph{arXiv preprint arXiv:2606.00144}, 2026{\natexlab{b}}.

\bibitem[Hsieh et~al.(2024)Hsieh, Sun, Kriman, Acharya, Rekesh, Jia, Zhang, and
  Ginsburg]{hsieh2024ruler}
Hsieh, C.-P., Sun, S., Kriman, S., Acharya, S., Rekesh, D., Jia, F., Zhang, Y.,
  and Ginsburg, B.
\newblock {RULER}: What's the real context size of your long-context language
  models?
\newblock In \emph{First Conference on Language Modeling}, 2024.

\bibitem[{Inco AI}(2026)]{inco2026dflash2}
{Inco AI}.
\newblock {DFlash} 2: Keep drafting parallel, 2026.
\newblock URL \url{https://inco.ai/blog/dflash2/}.

\bibitem[Jafari et~al.(2026)Jafari, Bhatia, Qin, Chowdhury, Lee, Appia, Ghodsi,
  and Rezagholizadeh]{jafari2026long}
Jafari, A., Bhatia, V., Qin, M., Chowdhury, S.~D., Lee, B., Appia, V., Ghodsi,
  A., and Rezagholizadeh, M.
\newblock Long-context drafting does not require long-context drafters.
\newblock \emph{arXiv preprint arXiv:2610.20865}, 2026.

\bibitem[Jain et~al.(2025)Jain, Han, Gu, Li, Yan, Zhang, Wang, Solar-Lezama,
  Sen, and Stoica]{jain2024livecodebench}
Jain, N., Han, K., Gu, A., Li, W.-D., Yan, F., Zhang, T., Wang, S.,
  Solar-Lezama, A., Sen, K., and Stoica, I.
\newblock {LiveCodeBench}: Holistic and contamination free evaluation of large
  language models for code.
\newblock In \emph{International Conference on Learning Representations}, pp.\
  58791--58831, 2025.

\bibitem[Jiang et~al.(2026)Jiang, Chitty-Venkata, Flynn, Meyerson, Qi, Wu,
  Kurtic, Yu, and Marques]{jiang2026hspec}
Jiang, W., Chitty-Venkata, K.~T., Flynn, M., Meyerson, R., Qi, Z., Wu, T.,
  Kurtic, E., Yu, M., and Marques, A.
\newblock {H-Spec}: Parallel speculative decoding without a drafter-side {KV}
  cache.
\newblock \emph{arXiv preprint arXiv:2609.24197}, 2026.

\bibitem[Jimenez et~al.(2024)Jimenez, Yang, Wettig, Yao, Pei, Press, and
  Narasimhan]{jimenez2024swebench}
Jimenez, C.~E., Yang, J., Wettig, A., Yao, S., Pei, K., Press, O., and
  Narasimhan, K.
\newblock {SWE-bench}: Can language models resolve real-world {GitHub} issues?
\newblock In \emph{International Conference on Learning Representations}, pp.\
  54107--54157, 2024.

\bibitem[Labonne(2024)]{labonne2024openperfectblend}
Labonne, M.
\newblock {Open-PerfectBlend}.
\newblock Hugging Face dataset, 2024.
\newblock URL \url{https://huggingface.co/datasets/mlabonne/open-perfectblend}.

\bibitem[Lee et~al.(2025)Lee, Hwang, Qiao, Oliaro, Wang, and Rajbhandari]{OWL}
Lee, J., Hwang, S.-w., Qiao, A., Oliaro, G., Wang, Y., and Rajbhandari, S.
\newblock {OWL}: Overcoming window length-dependence in speculative decoding
  for long-context inputs.
\newblock \emph{arXiv preprint arXiv:2510.07535}, 2025.

\bibitem[Leviathan et~al.(2023)Leviathan, Kalman, and
  Matias]{leviathan2023fast}
Leviathan, Y., Kalman, M., and Matias, Y.
\newblock Fast inference from transformers via speculative decoding.
\newblock In \emph{Proceedings of the 40th International Conference on Machine
  Learning}, volume 202 of \emph{Proceedings of Machine Learning Research},
  pp.\  19274--19286. PMLR, 2023.

\bibitem[Li et~al.(2026)Li, Kang, Zhou, Zhu, Zhao, and Yang]{li2026fold}
Li, S., Kang, J., Zhou, Y., Zhu, Z., Zhao, Z., and Yang, X.
\newblock {FOLD}: Position-free far memory with local order for long-context
  speculative decoding.
\newblock \emph{arXiv preprint arXiv:2610.20392}, 2026.

\bibitem[Li et~al.(2025{\natexlab{a}})Li, Chiang, Frick, Dunlap, Wu, Zhu,
  Gonzalez, and Stoica]{li2024crowdsourced}
Li, T., Chiang, W.-L., Frick, E., Dunlap, L., Wu, T., Zhu, B., Gonzalez, J.~E.,
  and Stoica, I.
\newblock From crowdsourced data to high-quality benchmarks: {Arena-Hard} and
  {BenchBuilder} pipeline.
\newblock In \emph{Proceedings of the 42nd International Conference on Machine
  Learning}, volume 267 of \emph{Proceedings of Machine Learning Research},
  pp.\  34209--34231. PMLR, 2025{\natexlab{a}}.

\bibitem[Li et~al.(2025{\natexlab{b}})Li, Wei, Zhang, and
  Zhang]{li2025eagle3scalinginferenceacceleration}
Li, Y., Wei, F., Zhang, C., and Zhang, H.
\newblock {EAGLE-3}: Scaling up inference acceleration of large language models
  via training-time test.
\newblock In \emph{Advances in Neural Information Processing Systems},
  volume~38, pp.\  136737--136756, 2025{\natexlab{b}}.

\bibitem[Lightman et~al.(2024)Lightman, Kosaraju, Burda, Edwards, Baker, Lee,
  Leike, Schulman, Sutskever, and Cobbe]{lightman2023let}
Lightman, H., Kosaraju, V., Burda, Y., Edwards, H., Baker, B., Lee, T., Leike,
  J., Schulman, J., Sutskever, I., and Cobbe, K.
\newblock Let's verify step by step.
\newblock In \emph{International Conference on Learning Representations}, pp.\
  39578--39601, 2024.

\bibitem[Lin et~al.(2026{\natexlab{a}})Lin, Wang, Kondrateva, Shi, Li, and
  Zhang]{CompressKV}
Lin, X., Wang, J., Kondrateva, O., Shi, Y., Li, B., and Zhang, G.~L.
\newblock {CompressKV}: Semantic-retrieval-guided {KV}-cache compression for
  resource-efficient long-context {LLM} inference.
\newblock In \emph{Proceedings of the 1st Workshop on Sustainability and
  Resource-Efficiency of Artificial Intelligence (SuRE 2026)}, volume 4275 of
  \emph{CEUR Workshop Proceedings}. CEUR-WS.org, 2026{\natexlab{a}}.

\bibitem[Lin et~al.(2026{\natexlab{b}})Lin, Wu, Gabbay, Huang, Li, and
  Zhang]{lin2026freelong}
Lin, X., Wu, K.-C., Gabbay, F., Huang, S., Li, B., and Zhang, G.~L.
\newblock Far, not just long: What limits long-context speculative decoding.
\newblock \emph{arXiv preprint arXiv:2612.03576}, 2026{\natexlab{b}}.

\bibitem[Liu et~al.(2026{\natexlab{a}})Liu, Cen, Shi, Niu, Fan, Zhou, Lei,
  Zhang, Yang, Zheng, et~al.]{liu2026dfly2}
Liu, H., Cen, R., Shi, J., Niu, L., Fan, R., Zhou, Z., Lei, H., Zhang, J.,
  Yang, S., Zheng, J., et~al.
\newblock {DFly2}: Turbocharging long-context speculative decoding by sharing
  the target's sparsity.
\newblock \emph{arXiv preprint arXiv:2611.34776}, 2026{\natexlab{a}}.

\bibitem[Liu et~al.(2026{\natexlab{b}})Liu, Shen, Hu, Zhang, Zhang, Dai, Zhang,
  Ge, Chen, Li, et~al.]{liu2026kvshot}
Liu, T., Shen, Y., Hu, X., Zhang, B., Zhang, H., Dai, J., Zhang, J., Ge, S.,
  Chen, L., Li, Y., et~al.
\newblock When hidden states drift: Can {KV} caches rescue long-range
  speculative decoding?
\newblock \emph{arXiv preprint arXiv:2604.26412}, 2026{\natexlab{b}}.

\bibitem[Liu et~al.(2026{\natexlab{c}})Liu, Zeng, Lyu, Liu, Guo, and
  Xu]{liu2026sparsespecl}
Liu, Y., Zeng, Y., Lyu, M., Liu, R., Guo, Y., and Xu, Y.
\newblock A sparse glimpse of the whole: Train-free self-speculative decoding.
\newblock \emph{arXiv preprint arXiv:2607.27735}, 2026{\natexlab{c}}.

\bibitem[{MAA}(2025)]{AIME}
{MAA}.
\newblock {American Invitational Mathematics Examination (AIME)}.
\newblock Mathematical Association of America, 2025.
\newblock URL \url{https://maa.org/maa-invitational-competitions/}.

\bibitem[{MiniCPM Team} et~al.(2025){MiniCPM Team}, Xiao, Li, Han, Bai, Cai,
  Chen, Chen, Cong, Cui, et~al.]{minicpm2025minicpm4}
{MiniCPM Team}, Xiao, C., Li, Y., Han, X., Bai, Y., Cai, J., Chen, H., Chen,
  W., Cong, X., Cui, G., et~al.
\newblock {MiniCPM4}: Ultra-efficient {LLMs} on end devices.
\newblock \emph{arXiv preprint arXiv:2506.07900}, 2025.

\bibitem[{OpenAI}(2025)]{openai2025gpt5}
{OpenAI}.
\newblock {OpenAI GPT-5} system card.
\newblock \emph{arXiv preprint arXiv:2601.03267}, 2025.

\bibitem[{OpenBMB}(2026)]{openbmb2026minicpm5}
{OpenBMB}.
\newblock {MiniCPM5-15B-A2.5B}.
\newblock Model card, 2026.
\newblock URL \url{https://huggingface.co/openbmb/MiniCPM5-15B-A2.5B}.

\bibitem[Peng et~al.(2024)Peng, Quesnelle, Fan, and Shippole]{peng2024yarn}
Peng, B., Quesnelle, J., Fan, H., and Shippole, E.
\newblock {YaRN}: Efficient context window extension of large language models.
\newblock In \emph{International Conference on Learning Representations}, pp.\
  31932--31951, 2024.

\bibitem[{Qwen Team}(2026)]{qwen2026qwen35}
{Qwen Team}.
\newblock {Qwen3.5}: Towards native multimodal agents, 2026.
\newblock URL \url{https://qwen.ai/blog?id=qwen3.5}.

\bibitem[Rando et~al.(2025)Rando, Romani, Sampieri, Franco, Yang, Kyuragi,
  Galasso, and Hashimoto]{rando2025longcodebench}
Rando, S., Romani, L., Sampieri, A., Franco, L., Yang, J., Kyuragi, Y.,
  Galasso, F., and Hashimoto, T.
\newblock {LongCodeBench}: Evaluating coding {LLMs} at {1M} context windows.
\newblock In \emph{Second Conference on Language Modeling}, 2025.

\bibitem[Rheinboldt et~al.(2026)Rheinboldt, Berdoz, and
  Wattenhofer]{rheinboldt2026treeflash}
Rheinboldt, P., Berdoz, F., and Wattenhofer, R.
\newblock {TreeFlash}: Parallel {AR}-approximation for faster speculative
  decoding.
\newblock In \emph{Findings of the Association for Computational Linguistics:
  EMNLP 2026}, pp.\  45297--45310, 2026.

\bibitem[Sadhukhan et~al.(2025)Sadhukhan, Chen, Chen, Tiwari, Lai, Shi, Yen,
  May, Chen, and Chen]{sadhukhan2025magicdec}
Sadhukhan, R., Chen, J., Chen, Z., Tiwari, V., Lai, R., Shi, J., Yen, I., May,
  A., Chen, T., and Chen, B.
\newblock {MagicDec}: Breaking the latency-throughput tradeoff for long context
  generation with speculative decoding.
\newblock In \emph{International Conference on Learning Representations}, pp.\
  6835--6850, 2025.

\bibitem[Shah et~al.(2024)Shah, Bikshandi, Zhang, Thakkar, Ramani, and
  Dao]{shah2024flashattention3}
Shah, J., Bikshandi, G., Zhang, Y., Thakkar, V., Ramani, P., and Dao, T.
\newblock {FlashAttention-3}: Fast and accurate attention with asynchrony and
  low-precision.
\newblock In \emph{Advances in Neural Information Processing Systems},
  volume~37, pp.\  68658--68685, 2024.

\bibitem[Shen et~al.(2026)Shen, Huang, Zhang, Xu, Yu, Wang, Li, Jiang, Lin,
  Liu, et~al.]{shen2026dmtp}
Shen, Y., Huang, J., Zhang, Y., Xu, Y., Yu, H., Wang, X., Li, Y., Jiang, H.,
  Lin, X., Liu, D., et~al.
\newblock {DMTP}: A better first token for block drafting via {MTP}.
\newblock \emph{arXiv preprint arXiv:2611.37561}, 2026.

\bibitem[Sun et~al.(2026)Sun, Su, Zhuang, Li, Wong, and Kuo]{sun2026ready}
Sun, B., Su, Z., Zhuang, X., Li, J., Wong, N., and Kuo, C.-W.
\newblock {ReaDy}: Recurrent states as dynamic context for speculative drafting
  in hybrid linear attention large language models.
\newblock \emph{arXiv preprint arXiv:2610.20503}, 2026.

\bibitem[Sun et~al.(2024)Sun, Chen, Yang, Tian, and Chen]{TriForce}
Sun, H., Chen, Z., Yang, X., Tian, Y., and Chen, B.
\newblock {TriForce}: Lossless acceleration of long sequence generation with
  hierarchical speculative decoding.
\newblock In \emph{First Conference on Language Modeling}, 2024.

\bibitem[Tang et~al.(2025)Tang, Lin, Lin, Han, Ke, Hong, Yao, and
  Wang]{tang2025razorattention}
Tang, H., Lin, Y., Lin, J., Han, Q., Ke, D., Hong, S., Yao, Y., and Wang, G.
\newblock {RazorAttention}: Efficient {KV} cache compression through retrieval
  heads.
\newblock In \emph{International Conference on Learning Representations}, pp.\
  16632--16646, 2025.

\bibitem[Tang et~al.(2024)Tang, Zhao, Zhu, Xiao, Kasikci, and
  Han]{tang2024quest}
Tang, J., Zhao, Y., Zhu, K., Xiao, G., Kasikci, B., and Han, S.
\newblock {Quest}: Query-aware sparsity for efficient long-context {LLM}
  inference.
\newblock In \emph{Proceedings of the 41st International Conference on Machine
  Learning}, volume 235 of \emph{Proceedings of Machine Learning Research},
  pp.\  47901--47911. PMLR, 2024.

\bibitem[Taori et~al.(2023)Taori, Gulrajani, Zhang, Dubois, Li, Guestrin,
  Liang, and Hashimoto]{alpaca}
Taori, R., Gulrajani, I., Zhang, T., Dubois, Y., Li, X., Guestrin, C., Liang,
  P., and Hashimoto, T.~B.
\newblock {Stanford Alpaca}: An instruction-following {LLaMA} model.
\newblock GitHub repository, 2023.
\newblock URL \url{https://github.com/tatsu-lab/stanford_alpaca}.

\bibitem[Tsur et~al.(2026)Tsur, Ashkenazi, Golub, Hicks, Galron, Abramovich,
  Miron, Mitra, Rouhani, and Zilberstein]{tsur2026rift}
Tsur, D., Ashkenazi, M., Golub, M., Hicks, P., Galron, Y., Abramovich, T.,
  Miron, Y., Mitra, T., Rouhani, B.~D., and Zilberstein, R.
\newblock {RIFT}: {KV} cache compression for draft models with complementary
  compressibility training.
\newblock \emph{arXiv preprint arXiv:2610.31098}, 2026.

\bibitem[Valliappan(2026)]{valliappan2026windowed}
Valliappan, A.
\newblock {Windowed-MTP}: Removing the full-context draft-{KV} tax at
  million-token context.
\newblock \emph{arXiv preprint arXiv:2607.21535}, 2026.

\bibitem[Wu et~al.(2025)Wu, Wang, Xiao, Peng, and Fu]{wu2024retrieval}
Wu, W., Wang, Y., Xiao, G., Peng, H., and Fu, Y.
\newblock Retrieval head mechanistically explains long-context factuality.
\newblock In \emph{International Conference on Learning Representations}, pp.\
  62143--62156, 2025.

\bibitem[Xiao et~al.(2025)Xiao, Tang, Zuo, Guo, Yang, Tang, Fu, and
  Han]{xiao2024duoattention}
Xiao, G., Tang, J., Zuo, J., Guo, J., Yang, S., Tang, H., Fu, Y., and Han, S.
\newblock {DuoAttention}: Efficient long-context {LLM} inference with retrieval
  and streaming heads.
\newblock In \emph{International Conference on Learning Representations}, pp.\
  37228--37253, 2025.

\bibitem[Xu et~al.(2026)Xu, Wang, Zhao, Xiao, Yuan, Pan, Zhou, Ye, Wang, and
  Dai]{xu2026dlite}
Xu, J., Wang, H., Zhao, T., Xiao, J., Yuan, C., Pan, J., Zhou, Y., Ye, J.,
  Wang, Y., and Dai, G.
\newblock {DLite}: History-free speculative decoding for agentic {AI}.
\newblock \emph{arXiv preprint arXiv:2610.23787}, 2026.

\bibitem[Yang et~al.(2026)Yang, Du, Zhang, Wang, Pang, Du, and An]{LongSpec}
Yang, P., Du, C., Zhang, F., Wang, H., Pang, T., Du, C., and An, B.
\newblock {LongSpec}: Long-context lossless speculative decoding with efficient
  drafting and verification.
\newblock In \emph{Proceedings of the 64th Annual Meeting of the Association
  for Computational Linguistics (Volume 1: Long Papers)}, pp.\  1826--1844,
  2026.

\bibitem[Yu et~al.(2026)Yu, Chen, Feng, Chen, Dai, Yu, Zhang, Ma, Liu, Wang,
  and Zhou]{yu2026memagent}
Yu, H., Chen, T., Feng, J., Chen, J., Dai, W., Yu, Q., Zhang, Y.-Q., Ma, W.-Y.,
  Liu, J., Wang, M., and Zhou, H.
\newblock {MemAgent}: Reshaping long-context {LLM} with multi-conv {RL}-based
  memory agent.
\newblock In \emph{International Conference on Learning Representations}, pp.\
  39458--39486, 2026.

\bibitem[Yuan et~al.(2026)Yuan, Liao, and Wen]{yuan2026compact}
Yuan, T., Liao, C., and Wen, Z.
\newblock Strong drafts need compact memories: Long-context speculative
  decoding with compressed {KV} cache.
\newblock In \emph{Findings of the Association for Computational Linguistics:
  EMNLP 2026}, pp.\  6481--6494, 2026.

\bibitem[Zheng et~al.(2023)Zheng, Chiang, Sheng, Zhuang, Wu, Zhuang, Lin, Li,
  Li, Xing, et~al.]{zheng2023judging}
Zheng, L., Chiang, W.-L., Sheng, Y., Zhuang, S., Wu, Z., Zhuang, Y., Lin, Z.,
  Li, Z., Li, D., Xing, E., et~al.
\newblock Judging {LLM}-as-a-judge with {MT-Bench} and {Chatbot Arena}.
\newblock In \emph{Advances in Neural Information Processing Systems},
  volume~36, pp.\  46595--46623, 2023.

\bibitem[Zheng et~al.(2024)Zheng, Yin, Xie, Sun, Huang, Yu, Cao, Kozyrakis,
  Stoica, Gonzalez, et~al.]{zheng2024sglangefficientexecutionstructured}
Zheng, L., Yin, L., Xie, Z., Sun, C., Huang, J., Yu, C.~H., Cao, S., Kozyrakis,
  C., Stoica, I., Gonzalez, J.~E., et~al.
\newblock {SGLang}: Efficient execution of structured language model programs.
\newblock In \emph{Advances in Neural Information Processing Systems},
  volume~37, pp.\  62557--62583, 2024.

\end{thebibliography}
\bibliographystyle{icml2027}

\newpage
\appendix
\crefalias{section}{appendix}
\crefalias{subsection}{subappendix}
\onecolumn

\section{Further Related Work}
\label{app:related}

\paragraph{Sparse caches for drafting.}
On long inputs, reading the KV cache can take most of the time of a draft step, so one line of work drafts from only part of the cache.
In one group, the target is its own drafter.
SparseSpec-L~\citep{liu2026sparsespecl} drafts from a sparse cache of the target and needs no training, and TriForce~\citep{TriForce} adds a much smaller model to speed up this drafting.
A sparse cache shortens the attention, but each draft pass still runs all layers of the target.
In the other group, the drafter is a separate, smaller model.
BudgetDraft~\citep{he2026budgetdraft} and RIFT~\citep{tsur2026rift} train it for a compressed cache of high-attention chunks or selected past tokens.
\citet{yuan2026compact} freeze it and train an adaptor that compresses older content into memory slots, and MagicDec~\citep{sadhukhan2025magicdec} chooses between the two groups for large batches.
A smaller model is cheaper to run, but it has to process the input itself and compute its own keys and values.

\method combines a small drafter with the target's cache.
Following DFlash~\citep{chen2026dflash} and DSpark~\citep{cheng2026dspark}, the drafter is a model of five layers.
It differs in how it reads the input before its window: every layer runs frozen copies of one head group of the target, which form queries from the drafter's own states and read the keys and values that the target has cached.
On Qwen3.5-4B, LendSpark with selection drafts seven tokens in 1.97\,ms with 1M input tokens, while the target takes 4.24\,ms per token even with 4K (\cref{app:speed_one}).
Selection uses an observation of Quest~\citep{tang2024quest}: the important parts of a cache change with the query.
Quest loads only these parts for a model's own attention.
In \method, the same head group picks them for the drafter at every step. The target verifies with its full cache, so the output is still that of the target.

\paragraph{Drafters with a state of fixed size.}
Since a drafter's KV cache grows with the input, several drafters keep only a state of fixed size.
OWL~\citep{OWL} drafts with an LSTM from the target's state at the last token, which avoids the drop of EAGLE-3~\citep{li2025eagle3scalinginferenceacceleration} from 5.79 tokens per step on short inputs to 1.28 on inputs of 4K to 64K tokens.
DLite~\citep{xu2026dlite} drafts each block from the target's latest hidden states.
The DSpark drafter of DeepSeek-V4.1-Flash~\citep{deepseek2026v41flash} attends to a window of 128 tokens, and H-Spec~\citep{jiang2026hspec} reads the target's keys and values in a window of 2,048 tokens and adds a Mamba state that starts from the target's states at the last token.
Older content reaches these drafters only through the target's states at the latest positions.
\method also attends to a window of 128 tokens, and the borrowed head group reads the older content directly in the target's cache.
From 32K to 128K tokens, LendSpark gets 4.54--4.83 tokens per step with this read, and 3.19--3.34 when trained and run without it (\cref{tab:ablation}).
ReaDy~\citep{sun2026ready} also reads from inside the target: its drafter queries the recurrent states of the target's Gated DeltaNet layers, in addition to its usual attention.

\paragraph{Long inputs without training.}
Training a drafter on long inputs is costly, so several training-free methods take a released drafter as it is and adapt how it reads the input.
With SpecExtend~\citep{SpecExtend}, the drafter reads only the chunks of its cache that receive the most attention in the target, and FreeLong~\citep{lin2026freelong} moves the sentences that the target attends to most next to the latest tokens.
FOLD~\citep{li2026fold} reads the whole input, with exact positions in a recent window and one shared position for everything before it.
Since the drafter is not trained again, it still reads older content from its own keys and values, and the KV cache that it stores grows with the input.
\method removes this growth through the architecture of the drafter.
It is a plug-in for parallel drafters: in every layer of DFlash or DSpark, the near and the far read replace the attention, with the same loss, data and optimizer.
The resulting drafters, LendFlash and LendSpark, are trained on sequences no longer than 4K tokens and read inputs of up to 1M tokens, while their own KV cache keeps a fixed size.

\paragraph{Retrieval heads.}
A language model looks up older content with only a few of its attention heads.
\citet{wu2024retrieval} call them retrieval heads, find them by how often a head copies the next token from the input, and show that they stay the same when the model is trained further for longer inputs.
To shrink the KV cache, DuoAttention~\citep{xiao2024duoattention} and RazorAttention~\citep{tang2025razorattention} keep the full cache for the retrieval heads and little more than recent tokens for the others, and CompressKV~\citep{CompressKV}, which scores heads by their attention on the whole answer span, lets the best ones choose the tokens that all heads of a layer keep.
In these methods, the heads serve their own model.
\method lends them to a second one: every layer of the drafter runs frozen copies of one head group of the target, the one that attends most to the needle in inputs of 128K tokens (\cref{app:choose}).

\section{Limitations}
\label{app:limitations}

\paragraph{Scope.}
We focus on the decoding phase of requests with long text inputs.
The targets have 4B to 15B parameters and answer with thinking off, and inputs beyond a target's native window, such as those of 1M tokens, rely on YaRN (\cref{app:evaluation}).

\paragraph{One reader per target.}
Like DFlash and DSpark, a \method drafter is trained for one target.
It also runs heads of this target, so its layers use the target's head dimension, and every new target first needs its reader.
\citet{wu2024retrieval} find retrieval heads in every long-context model that they test, and choosing the reader takes 21 to 30 needle questions and no training (\cref{app:choose}).

\paragraph{Prefill.}
Like all speculative decoding, \method shortens the decoding and leaves the prefill as it is.
With 1M input tokens on one H100 GPU, the prefill takes about 94\,s, with or without a drafter.
LendSpark then writes 4,096 output tokens in 13\,s instead of 58\,s, 4.43$\times$ as fast, and the whole request becomes 1.42$\times$ as fast.
With 8,192 output tokens, it becomes 1.76$\times$ as fast (\cref{app:speed_one}).

\section{The Reader}
\label{app:srh}

\method reads far context through frozen copies of one head group of the target, the reader.
We first describe how the reader is chosen for each target, and then show that its copies in the drafter still find the text an answer needs.

\subsection{Choosing the Reader}
\label{app:choose}

To choose the reader, we measure how much attention each head group of the target puts on the needle, the sentence that holds the answer.
We use the three multi-key tasks of RULER~\citep{hsieh2024ruler} at 128K tokens, a length within the native window of every target.
In these tasks, the needle stands among sentences of the same form that give the values of other keys, and in two of them such sentences fill the whole input.
The target reads each input together with the correct answer.
For every query head, we take its attention share on the needle at the positions that predict the answer, and average it over the questions that the target answers correctly by itself.
The score of a group is the mean of its four best query heads, and the group with the highest score is the reader (\cref{tab:groups}).

On both Qwen3.5 models, the reader is key--value head~3 of layer~19, with all four of its query heads (seven questions per task).
Its score is 0.67 on Qwen3.5-4B and 0.63 on Qwen3.5-9B, and it is also the highest at 32K (0.68 and 0.66) and at 1M tokens (0.49 and 0.51).
On MiniCPM5-15B-A2.5B, 16 query heads share each key--value head, and only some of them attend to the needle.
The reader is the best four query heads on key--value head~1 of layer~20 (heads 21, 23, 25 and 26; ten questions per task).
Its score is 0.89, and it is also the highest at 4K (0.90) and at 32K tokens (0.93).

We rank on the multi-key tasks because they are the harder test.
A head group has to find the one sentence with the right key, and beyond 128K tokens, its share falls faster than with a single needle.
From 128K to 1M tokens, the reader's share falls from 0.67 to 0.49 on Qwen3.5-4B and from 0.63 to 0.51 on Qwen3.5-9B, against 0.79 to 0.71 and 0.71 to 0.67 on RULER's three single-needle tasks, whose inputs hold no other sentence of this form (\cref{tab:groups}b).

On our three targets, the simpler test gives the same reader: with a single needle, it ranks first from 4K to 1M tokens, 512K on MiniCPM5-15B-A2.5B.
On the multi-key tasks at 4K, key--value head~3 of layer~23 is ahead of it on both Qwen3.5 models (0.71 against 0.64 and 0.66 against 0.65).
On Qwen3.5-4B, borrowing this group together with the reader changes acceptance by at most 0.03 tokens per step (ranks 1 and 2 in \cref{tab:ablation}), so the reader alone is enough.

\begin{table}[h!]
  \caption{\textbf{Attention of each head group on the needle.} (a) RULER's three multi-key tasks at 128K tokens, where the needle stands among sentences of the same form for other keys: each value tells how much of its attention a head puts on the needle where the answer is written, averaged over the four best query heads of a group: all four on Qwen3.5 and four of 16 on MiniCPM5-15B-A2.5B. For each target, the 32 groups with the largest values are listed (Qwen3.5 has 32 in all, MiniCPM5-15B-A2.5B has 56), and the reader is these four heads of the first group. KV: key--value head; layers and heads are counted from 0. (b) The three groups ranked first in (a), on RULER's single-needle and multi-key tasks from 4K to 1M tokens (512K on MiniCPM5-15B-A2.5B, its native window); in parentheses, the group's rank among all groups of the target, in bold where it is first. Questions answered correctly, where not all: 14 of 21 on Qwen3.5-4B (multi-key, 1M), 18 of 21 on Qwen3.5-9B (multi-key, 1M), 13 of 30 on MiniCPM5 (single needle, 512K), 29 of 30 on MiniCPM5 (multi-key, 128K), 1 of 30 on MiniCPM5 (multi-key, 512K); with fewer than 3, no value (--).}
  \label{tab:groups}
  \centering
  \small
  \setlength{\tabcolsep}{3.0pt}
  \begin{tabular}{cccccccccc@{\hspace{1.2em}}cccccccccc}
  \toprule
   & \multicolumn{3}{c}{Qwen3.5-4B} & \multicolumn{3}{c}{Qwen3.5-9B} & \multicolumn{3}{c}{MiniCPM5} &  & \multicolumn{3}{c}{Qwen3.5-4B} & \multicolumn{3}{c}{Qwen3.5-9B} & \multicolumn{3}{c}{MiniCPM5} \\
  \cmidrule(lr){2-4} \cmidrule(lr){5-7} \cmidrule(lr){8-10} \cmidrule(lr){12-14} \cmidrule(lr){15-17} \cmidrule(lr){18-20}
  Rank & Layer & KV & 128K & Layer & KV & 128K & Layer & KV & 128K & Rank & Layer & KV & 128K & Layer & KV & 128K & Layer & KV & 128K \\
  \midrule
  1 & 19 & 3 & 0.67 & 19 & 3 & 0.63 & 20 & 1 & 0.89 & 17 & 31 & 0 & 0.21 & 31 & 0 & 0.17 & 14 & 0 & 0.23 \\
  2 & 23 & 3 & 0.62 & 19 & 0 & 0.58 & 17 & 0 & 0.73 & 18 & 19 & 1 & 0.19 & 19 & 1 & 0.17 & 12 & 0 & 0.17 \\
  3 & 19 & 0 & 0.58 & 23 & 3 & 0.57 & 21 & 1 & 0.65 & 19 & 11 & 1 & 0.14 & 3 & 3 & 0.13 & 12 & 1 & 0.16 \\
  4 & 19 & 2 & 0.55 & 19 & 2 & 0.53 & 16 & 0 & 0.58 & 20 & 11 & 3 & 0.12 & 11 & 1 & 0.13 & 21 & 0 & 0.15 \\
  5 & 27 & 2 & 0.47 & 27 & 2 & 0.45 & 17 & 1 & 0.56 & 21 & 3 & 3 & 0.12 & 11 & 3 & 0.11 & 24 & 0 & 0.11 \\
  6 & 23 & 1 & 0.45 & 23 & 1 & 0.44 & 20 & 0 & 0.45 & 22 & 11 & 0 & 0.08 & 11 & 0 & 0.08 & 26 & 1 & 0.11 \\
  7 & 11 & 2 & 0.39 & 27 & 0 & 0.40 & 23 & 1 & 0.41 & 23 & 15 & 1 & 0.07 & 15 & 1 & 0.08 & 4 & 0 & 0.10 \\
  8 & 27 & 0 & 0.39 & 15 & 3 & 0.37 & 22 & 1 & 0.39 & 24 & 7 & 2 & 0.07 & 7 & 2 & 0.07 & 23 & 0 & 0.10 \\
  9 & 23 & 2 & 0.36 & 11 & 2 & 0.37 & 19 & 0 & 0.39 & 25 & 31 & 2 & 0.05 & 31 & 2 & 0.05 & 14 & 1 & 0.09 \\
  10 & 15 & 3 & 0.34 & 23 & 2 & 0.36 & 15 & 0 & 0.39 & 26 & 31 & 3 & 0.04 & 31 & 3 & 0.03 & 8 & 0 & 0.09 \\
  11 & 27 & 3 & 0.30 & 15 & 0 & 0.32 & 22 & 0 & 0.38 & 27 & 7 & 3 & 0.03 & 7 & 3 & 0.03 & 13 & 1 & 0.08 \\
  12 & 27 & 1 & 0.30 & 27 & 3 & 0.30 & 19 & 1 & 0.34 & 28 & 7 & 0 & 0.03 & 7 & 0 & 0.03 & 15 & 1 & 0.07 \\
  13 & 15 & 0 & 0.29 & 15 & 2 & 0.28 & 11 & 0 & 0.33 & 29 & 31 & 1 & 0.02 & 31 & 1 & 0.01 & 9 & 1 & 0.06 \\
  14 & 15 & 2 & 0.26 & 27 & 1 & 0.28 & 24 & 1 & 0.30 & 30 & 3 & 0 & 0.00 & 3 & 0 & 0.00 & 18 & 1 & 0.05 \\
  15 & 7 & 1 & 0.24 & 7 & 1 & 0.24 & 25 & 0 & 0.30 & 31 & 3 & 2 & 0.00 & 3 & 2 & 0.00 & 18 & 0 & 0.04 \\
  16 & 23 & 0 & 0.22 & 23 & 0 & 0.22 & 6 & 0 & 0.25 & 32 & 3 & 1 & 0.00 & 3 & 1 & 0.00 & 1 & 0 & 0.03 \\
  \bottomrule
  \end{tabular}

  \vspace{0.8em}
  \begin{tabular}{lcccccc@{\hspace{1.2em}}cccc}
  \toprule
   & & & \multicolumn{4}{c}{Single needle} & \multicolumn{4}{c}{Multi-key} \\
  \cmidrule(lr){4-7} \cmidrule(lr){8-11}
  Target & Layer & KV & 4K & 32K & 128K & 1M & 4K & 32K & 128K & 1M \\
  \midrule
  Qwen3.5-4B & 19 & 3 & \textbf{0.82\,(1)} & \textbf{0.80\,(1)} & \textbf{0.79\,(1)} & \textbf{0.71\,(1)} & 0.64\,(2) & \textbf{0.68\,(1)} & \textbf{0.67\,(1)} & \textbf{0.49\,(1)} \\
   & 23 & 3 & 0.76\,(2) & 0.74\,(2) & 0.75\,(2) & 0.67\,(2) & \textbf{0.71\,(1)} & 0.67\,(2) & 0.62\,(2) & 0.42\,(2) \\
   & 19 & 0 & 0.67\,(6) & 0.69\,(5) & 0.69\,(7) & 0.59\,(7) & 0.53\,(3) & 0.57\,(3) & 0.58\,(3) & 0.40\,(3) \\
  \addlinespace
  Qwen3.5-9B & 19 & 3 & \textbf{0.75\,(1)} & \textbf{0.74\,(1)} & \textbf{0.71\,(1)} & \textbf{0.67\,(1)} & 0.65\,(2) & \textbf{0.66\,(1)} & \textbf{0.63\,(1)} & \textbf{0.51\,(1)} \\
   & 19 & 0 & 0.58\,(7) & 0.62\,(6) & 0.61\,(6) & 0.57\,(7) & 0.54\,(3) & 0.59\,(3) & 0.58\,(2) & 0.37\,(3) \\
   & 23 & 3 & 0.67\,(3) & 0.68\,(3) & 0.68\,(3) & 0.63\,(4) & \textbf{0.66\,(1)} & 0.63\,(2) & 0.57\,(3) & 0.44\,(2) \\
  \addlinespace
  MiniCPM5 & 20 & 1 & \textbf{0.87\,(1)} & \textbf{0.92\,(1)} & \textbf{0.93\,(1)} & \textbf{0.85\,(1)} & \textbf{0.90\,(1)} & \textbf{0.93\,(1)} & \textbf{0.89\,(1)} & -- \\
   & 17 & 0 & 0.76\,(4) & 0.78\,(3) & 0.83\,(3) & 0.65\,(2) & 0.62\,(4) & 0.74\,(2) & 0.73\,(2) & -- \\
   & 21 & 1 & 0.61\,(9) & 0.62\,(7) & 0.65\,(6) & 0.32\,(11) & 0.63\,(3) & 0.70\,(3) & 0.65\,(3) & -- \\
  \bottomrule
  \end{tabular}
\end{table}

\subsection{Where the Far Read Lands}
\label{app:landing}

In the drafter, the copied heads compute their queries from the states of the draft layers, which these heads were not trained on.
We test whether they still find the needle on the eight needle tasks of RULER, with the correct answer given as the output.
For each token of the answer, we take the reader's attention at the position that predicts this token.
A draft block starts at the same position, and we take the attention of each far read at the first mask token of this block.
For comparison, we also place blocks in the text between the needle and the question.
\Cref{tab:landing} gives the averages.

Where the answer is written, the far read of draft layers 2 to 5 gives the needle 0.65--0.88 of its attention at 4K tokens, 0.45--0.81 at 128K and 0.28--0.64 at 1M; the reader gives it 0.75, 0.73 and 0.58.
Before the question, the needle gets at most 0.03 in any layer.
So the copies look at the needle when the answer needs it, and hardly at all otherwise.
Layer 1 is the exception: its queries come from the embedding of the mask token, which holds no information about the input, so the needle gets about the same share as in a uniform read.
Its gate is also the smallest, 0.13--0.17 against 0.38--0.65 in layers 2 to 5.

\begin{table*}[t]
  \caption{\textbf{The far read of draft layers 2 to 5 finds the needle} (LendSpark on Qwen3.5-4B, reading every position). The table extends \cref{fig:mechanism}b to all eight needle tasks of RULER, seven questions each, and adds the gate. \emph{On the needle}: how much of the attention falls on the sentences that hold the answer. \emph{Uniform}: the needle's share of the positions read. \emph{Gate}: the gate of \cref{eq:gate}, averaged over its channels. \emph{Before the question}: draft blocks between the needle and the question, where no token of the needle is predicted.}
  \label{tab:landing}
  \centering
  \small
  \setlength{\tabcolsep}{5pt}
  \begin{tabular}{lcccccccccccc}
  \toprule
   & \multicolumn{7}{c}{On the needle} & \multicolumn{5}{c}{Gate} \\
  \cmidrule(lr){2-8} \cmidrule(lr){9-13}
   & & \multicolumn{5}{c}{Draft layer} & & \multicolumn{5}{c}{Draft layer} \\
  \cmidrule(lr){3-7} \cmidrule(lr){9-13}
  Len & Reader & 1 & 2 & 3 & 4 & 5 & Uniform & 1 & 2 & 3 & 4 & 5 \\
  \midrule
  \multicolumn{13}{@{}l}{\textit{Where the answer is written}} \\
  4K & 0.75 & 0.02 & 0.73 & 0.87 & 0.88 & 0.65 & 0.02 & 0.17 & 0.41 & 0.53 & 0.57 & 0.55 \\
  128K & 0.73 & 0.00 & 0.56 & 0.81 & 0.80 & 0.45 & 0.00 & 0.17 & 0.41 & 0.55 & 0.57 & 0.56 \\
  1M & 0.58 & 0.00 & 0.42 & 0.64 & 0.60 & 0.28 & 0.00 & 0.16 & 0.42 & 0.56 & 0.59 & 0.56 \\
  \midrule
  \multicolumn{13}{@{}l}{\textit{Before the question}} \\
  4K & -- & 0.03 & 0.01 & 0.01 & 0.01 & 0.01 & 0.02 & 0.13 & 0.38 & 0.49 & 0.57 & 0.52 \\
  128K & -- & 0.00 & 0.00 & 0.00 & 0.00 & 0.00 & 0.00 & 0.13 & 0.40 & 0.55 & 0.63 & 0.57 \\
  1M & -- & 0.00 & 0.00 & 0.00 & 0.00 & 0.00 & 0.00 & 0.14 & 0.44 & 0.58 & 0.65 & 0.61 \\
  \bottomrule
  \end{tabular}
\end{table*}

\begin{algorithm}[h!]
  \caption{The attention of a draft layer in PyTorch-style code}
  \label{alg:reads}
\begin{lstlisting}[style=lendcode]
def own_attention(block, k_cache, v_cache):                        # a draft layer's heads over its own KV cache
    k = cat([k_cache, W_k(block)])
    v = cat([v_cache, W_v(block)])
    return attn(W_q(block), k, v)

def dflash_attention(block, k_cache, v_cache):                     # its cache holds all t input tokens
    return W_o(own_attention(block, k_cache, v_cache))             # H heads, t + B rows

def lend_attention(block, k_cache, v_cache, k_target, v_target):   # its cache holds the last W tokens
    h_near = own_attention(block, k_cache, v_cache)                # H heads, W + B rows
(*@\farband@*)    h_far = attn(q_reader(block), k_target, v_target)              # G heads, t rows of the target's cache
    return W_o(h_near + h_far.repeat(1, H // G) * sigmoid(W_g(h_near)))
\end{lstlisting}
\end{algorithm}

\section{\method in Detail}
\label{app:details}

\subsection{The Attention of a Draft Layer}
\label{app:layer}

A \method layer has the structure of a DFlash or DSpark layer and changes what the attention reads (\cref{alg:reads}).
In DFlash, a layer keeps keys and values for all input tokens, and every head reads them.
In \method, the layer's own heads read the last $W$ tokens (near read).
A second attention call runs frozen copies of the reader's heads over the reader's keys and values in the target's cache (far read).
Its output passes the gate and is added to that of the near read.
A longer input makes the target's cache longer, and the drafter's cache keeps its size.
The layer's own heads use the target's head dimension.

\subsection{KV Cache}
\label{app:sizes}

We compute the cache sizes from the model configurations, with keys and values in bfloat16.
Qwen3.5-4B has 8 full-attention layers with 4 key--value heads of dimension 256, which take 32\,KiB per input token; its 24 linear-attention layers keep a state of fixed size.
DFlash, DSpark and the \method drafters of this target all take 20\,KiB per token that they keep.
The first two keep the whole input, which comes to 2.5\,GiB at 128K tokens and 20\,GiB at 1M.
A \method drafter keeps the 128 tokens of its window, 2.5\,MiB at every input length, and its far read uses the cache that the target holds anyway.

\subsection{Two Modes of the Far Read}
\label{app:modes}

\begin{figure}[t]
  \centering
  \includegraphics[width=\textwidth]{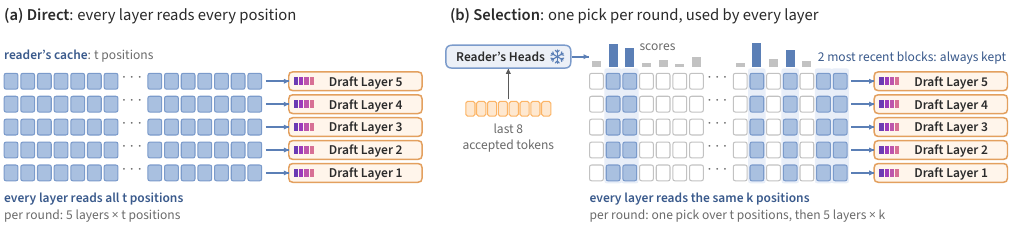}
  \caption{\textbf{The two modes of the far read at inference.} Both use the same trained weights, and training uses only (a). Each row shows what one draft layer reads in the reader's cache. (a)~Direct: all $t$ positions. (b)~Selection: once per round, the reader's heads score blocks of 64 positions by their attention at the last 8 accepted tokens, and all draft layers read the picked blocks: the two most recent and those with the highest scores, at most $k$ positions. In (b), each square is a block; scores and picks are schematic.}
  \label{fig:modes}
\end{figure}

Training a \method drafter needs no selection.
We train directly on sequences cut at 4K tokens, and the far read is dense: every draft layer reads all cached positions of the reader.
At inference, the far read has two modes (\cref{fig:modes}): direct, which keeps the dense read, and selection, which reads only the positions that the reader's heads pick.
Both use the same trained weights.

\paragraph{Direct.}
Every draft layer reads all $t$ cached positions of the reader.
We use this mode for the general-purpose sets, whose inputs are short.
It takes longer as the input grows: at 1M tokens, LendSpark drafts a block in 3.69\,ms, against 1.97\,ms with selection (\cref{tab:round_cost}).

\paragraph{Selection.}
We use this mode for all long inputs.
Once per round, the reader's heads in the target pick at most $k=1{,}024$ positions, and all draft layers read these.
Positions are picked in blocks of 64.
A block's score is the attention that it gets from the reader's heads at the last 8 accepted tokens, summed over heads and tokens.
We keep the two most recent blocks and the 14 others with the highest scores.
The target already computes this attention when it verifies these tokens, so we modify its FlashAttention-3 kernel~\citep{shah2024flashattention3} and fuse the scoring into it: one pass over the cache gives the target's output and the block scores.
Scoring and picking take 0.6\% of a round of LendSpark at 4K tokens and 1.1\% at 1M (\cref{tab:round_cost}).
\Cref{app:positions} compares the two modes and smaller values of $k$.

FreeLong~\citep{lin2026freelong} also scores the input with attention heads of the target at the last eight tokens.
Its drafter is unchanged and has not seen such long distances in training, so the picked sentences are moved next to the latest tokens and get new positions.
\method needs no such move: the weights of the target form both the queries and the keys of the far read, and the target handles these distances.
The picked blocks stay in the target's cache at their original positions, and the draft layers read them there.

\section{Experimental Setup}
\label{app:setup}

\subsection{Drafters}
\label{app:baselines}

\paragraph{Shared layout.}
\Cref{tab:models} lists the three targets and the layers and heads of each that the drafters use.
Every drafter has five draft layers, drafts blocks of seven positions and uses the target's frozen LM head.

\begin{table}[h]
\centering
\caption{\textbf{The target models and what the drafters take from them.} Native window: the context length of the model's configuration, in tokens. YaRN: the factor by which YaRN extends this window for the inputs of the 1M level. Merged layers: the target layers whose hidden states every drafter merges into $\mathbf{C}$. Reader: the head group that \method borrows (\cref{app:choose}). Layers and heads are counted from 0.}
\label{tab:models}
\small
\setlength{\tabcolsep}{5pt}
\begin{tabular}{l r c c c}
\toprule
Hugging Face repository & Native window & YaRN & Merged layers & Reader \\
\midrule
\href{https://huggingface.co/Qwen/Qwen3.5-4B}{\texttt{Qwen/Qwen3.5-4B}} & 262,144 & $\times$4 & 3, 11, 19, 23, 31 & layer 19, KV head 3 \\
\href{https://huggingface.co/Qwen/Qwen3.5-9B}{\texttt{Qwen/Qwen3.5-9B}} & 262,144 & $\times$4 & 3, 11, 19, 23, 31 & layer 19, KV head 3 \\
\href{https://huggingface.co/openbmb/MiniCPM5-15B-A2.5B}{\texttt{openbmb/MiniCPM5-15B-A2.5B}} & 524,288 & $\times$2 & 3, 10, 17, 20, 27 & layer 20, KV head 1 \\
\bottomrule
\end{tabular}
\end{table}

\begin{figure}[h!]
  \centering
  \includegraphics[width=\textwidth]{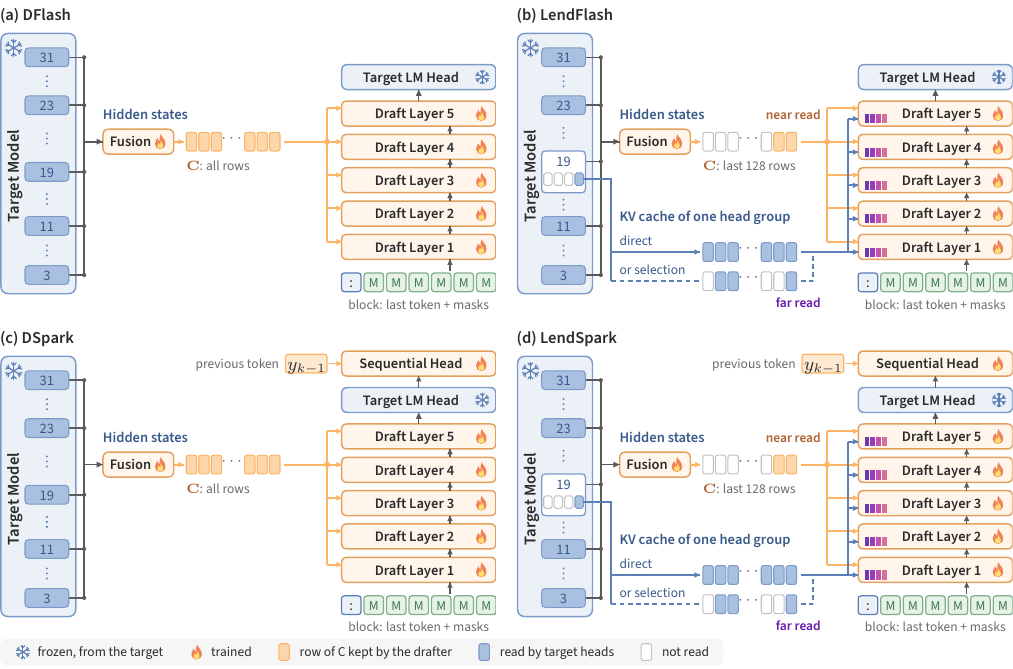}
  \caption{\textbf{DFlash and DSpark, as published and on \method} (target Qwen3.5-4B). (a,\,c)~Every draft layer attends to all rows of the fused features $\mathbf{C}$. (b,\,d)~On \method, every draft layer attends over the last 128 rows of $\mathbf{C}$ (near read) and runs frozen copies of the reader's heads over the target's cache (far read), over every position or, at inference, over the selected ones (\cref{app:modes}). (c,\,d)~The sequential head of DSpark. Snowflakes: frozen; flames: trainable; dashed: optional. Picked cells are schematic.}
  \label{fig:drafters}
\end{figure}

\paragraph{DFlash and DSpark.}
In DFlash~\citep{chen2026dflash}, every draft layer reads the block and all rows of $\mathbf{C}$, the merged hidden states of the input (\cref{fig:drafters}).
DSpark~\citep{cheng2026dspark} adds a sequential head of rank 256, which corrects the logits of each block position with the token proposed just before it.
We switch off its confidence-scheduled verification: in each round, every drafter proposes seven tokens, all of which the target verifies.
LendFlash and LendSpark are the same two drafters with the attention of \method in their layers (\cref{app:layer}).

\begin{figure}[h!]
  \centering
  \includegraphics[width=\textwidth]{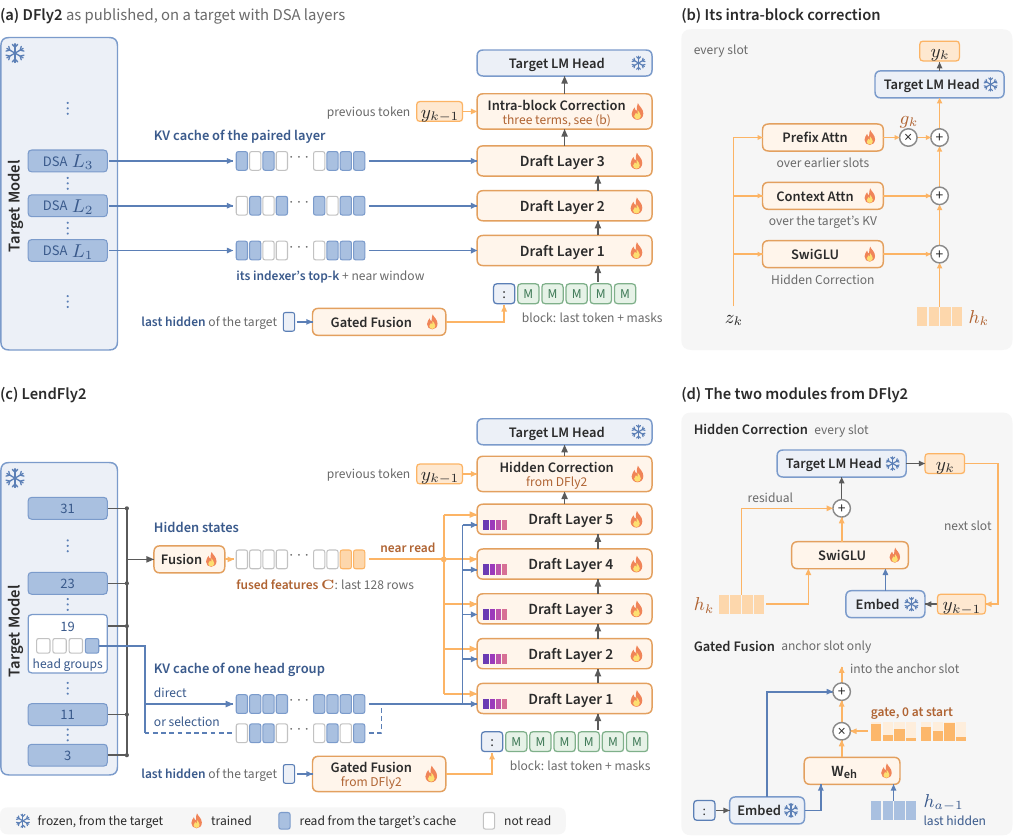}
  \caption{\textbf{DFly2 and LendFly2.} (a)~DFly2 as published: draft layer~$i$ starts from the weights of the target's DSA layer $L_i$ and reads the cache of $L_i$ at the top-$k$ positions of its indexer and in a near window. (b)~Its intra-block correction adds three terms to the hidden state $h_k$ of each block position, each computed from $z_k$, which joins $h_k$ with the embedding of the token proposed before it. (c)~LendFly2: \method (\cref{fig:arch}) with DFly2's Gated Fusion and Hidden Correction, shown in~(d). Snowflakes: frozen; flames: trainable. Picked positions and gate values are schematic.}
  \label{fig:dfly2}
\end{figure}

\paragraph{DFly2 and LendFly2.}
DFly2~\citep{liu2026dfly2} is built for targets with DeepSeek Sparse Attention (DSA), where an indexer picks the positions that a layer reads.
Each draft layer of DFly2 starts from the weights of one DSA layer and reads the cache of this layer at the picked positions (\cref{fig:dfly2}).
Two modules of DFly2 work without DSA: Gated Fusion, which feeds the target's last-layer hidden state into the first block position, and Hidden Correction, which comes from TreeFlash~\citep{rheinboldt2026treeflash} and adds to each block position a term computed from the token proposed just before it.
Our targets have no DSA layers, so LendFly2 joins these two modules and DFly2's training objective with the attention of \method.

\paragraph{LongSpark.}
LongSpark~\citep{he2026longspark} reads the target's cache through 16 learned summaries per head and at the last 256 positions, and we keep its published architecture and loss.

\subsection{Training}
\label{app:training}

\paragraph{Recipe.}
We train every drafter ourselves, the baselines included, with one recipe on all three targets.
As in DSpark, the prompts come from Open-PerfectBlend~\citep{labonne2024openperfectblend}, and each target writes the responses for its own drafters, with thinking off (temperature 0.7, presence penalty 1.5, top-$k$ 20, top-$p$ 0.8).
Training takes three epochs over the resulting 1.35M sequences, cut at 4,096 tokens.
We draw up to 512 random blocks of seven positions from each sequence and use batches of 512 sequences.
Following DFly2, we train the weight matrices with Muon (weight decay 0.1).
The other weights, among them the sequential head of DSpark, are trained with AdamW ($\beta_1=0.9$, $\beta_2=0.95$, weight decay 0.01).
The learning rate rises linearly to $5\times10^{-4}$ over the first 4\% of the steps and then follows a cosine down to $5\times10^{-5}$, and gradients are clipped at norm 1.
Each \method drafter keeps the loss of the drafter it is built from.

\paragraph{Training on longer inputs.}
To serve longer inputs, \citet{chen2026dflash} train DFlash for three more epochs on samples of LongAlign-10K~\citep{bai2024longalign}.
For the comparison in \cref{sec:windows}, we do the same with our DFlash and DSpark on Qwen3.5-4B, using all 9,878 samples whose prompt has at most 61,440 tokens.
The target again writes the responses, and the sequences hold up to 65,536 tokens.
The recipe stays as above, except that a batch has 64 sequences and the learning rate falls from $10^{-4}$ to $10^{-5}$.

\subsection{Evaluation}
\label{app:evaluation}

\paragraph{Inputs.}
\Cref{tab:sets} lists what each long-input set asks of the target and how many inputs every set has.
LongSpec consists of texts cut at 32K tokens and CodeSpan of source files cut at 64K, and the target writes their continuation, as in LongSpark~\citep{he2026longspark}.
For LSWE and SWE-bench (oracle), we take the 50 inputs closest to each length.
An input of SWE-bench (oracle) is a GitHub issue together with the source files to be changed for it~\citep{jimenez2024swebench}.
The inputs of ALB are taken in turn from the tasks of the benchmark's level of that length.
RULER has 13 tasks, and we generate its inputs with the official code at every length, 50 questions per task up to 128K tokens (650 in all) and 15 at 1M (195).
MemAgent places the first 50 of its 128 HotpotQA questions among 200, 400, 800 and 6,400 Wikipedia paragraphs, which gives about 28K, 57K, 113K and 910K tokens.

\begin{table}[!ht]
  \caption{The evaluation sets. Inputs: their number at each length. Output: the most tokens the target may write, 2,048 on the general-purpose sets.}
  \label{tab:sets}
  \centering
  \small
  \setlength{\tabcolsep}{4pt}
  \begin{tabular}{lr@{\hspace{2.2em}}lllrr}
  \toprule
  \multicolumn{2}{c}{General-purpose} & \multicolumn{5}{c}{Long inputs} \\
  \cmidrule(r{1.9em}){1-2} \cmidrule{3-7}
  Benchmark & Inputs & Benchmark & Task & Length & Inputs & Output \\
  \midrule
  GSM8K & 500 & LongSpec & continue a text & 32K & 77 & 1,024 \\
  MATH & 500 & CodeSpan & continue a source file & 64K & 32 & 1,024 \\
  AIME 2025 & 30 & LSWE & fix an issue in a repository & 32K, 64K, 128K, 1M & 50 & 1,024 \\
  MBPP & 256 & ALB & answer from an agent's log & 32K, 64K, 128K & 50 & 4,096 \\
  HumanEval & 164 & SWE-bench (oracle) & fix an issue in given files & 32K, 64K, 128K & 50 & 4,096 \\
  LCB & 500 & RULER & 13 tasks, 50 questions each & 32K, 64K, 128K & 650 & 30--128 \\
  MT-Bench & 80 & RULER & 13 tasks, 15 questions each & 1M & 195 & 30--128 \\
  Alpaca & 500 & MemAgent & answer from Wikipedia text & 28K, 57K, 113K, 910K & 50 & 1,024 \\
  Arena-Hard & 500 & & & & & \\
  \bottomrule
  \end{tabular}
\end{table}

\paragraph{Inputs beyond the native window.}
The inputs of the 1M level, MemAgent at 910K included, are longer than the native windows in \cref{tab:models}.
For them, we interpolate the rotary frequencies of the target with YaRN~\citep{peng2024yarn}, by the factors in this table.
The far read and LongSpark read the target's cache and use the same frequencies.
DFlash and DSpark read the whole input in their own cache, so at inference we apply YaRN with the same factor to their rotary embeddings as well.
The near read spans only 128 tokens, and its rotary embedding stays as trained.
The variants of DFlash and DSpark that read only the last 4,096 positions (\cref{sec:windows}) number these from zero and need no YaRN.

\paragraph{Outputs.}
\Cref{tab:sets} also gives the limit on the output; RULER sets it for each task.
Thinking is off, as in the training data.
The outputs are generated with SGLang, except those of Qwen3.5 at the 1M level, for which we use our own implementation.

\paragraph{Accepted tokens.}
The target first writes its output for each input, and all of its drafters are then measured on this same output.
With greedy decoding, a draft token passes if the target has written the same token at this position.
At temperature 1, the target samples the output, and we accept a token $x$ of it with probability $\min(1, q(x)/p(x))$, where $q(x)$ and $p(x)$ are its probabilities under the drafter and the target.
Drawing and accepting $x$ then has probability $\min(p(x), q(x))$, the same as in standard speculative sampling~\citep{leviathan2023fast,chen2023accelerating}.

\paragraph{Speed.}
We serve each target with SGLang and greedy decoding, alone and with each of its drafters, on a single H100 GPU; the few runs on two GPUs are marked in \cref{tab:speed_long}.
The decoding speed on a set is the number of tokens that its requests generate after their first one, divided by the time this takes, and the speedup is its ratio to the decoding speed of the target alone.
\Cref{app:speed_many} defines the throughput and the decoding speed with several requests open.
In the server, LendSpark gets as many tokens accepted as in the measurement above: on Qwen3.5-4B, 4.72 per step on the general-purpose sets and 4.90 on the long inputs, against 4.72 and 4.91.

\clearpage
\section{More Results on Acceptance}
\label{app:results}

\subsection{All Targets and Drafters}
\label{app:full}

\Cref{tab:general_full,tab:long_full} extend \cref{tab:general,tab:long} to LendFly2 and MiniCPM5-15B-A2.5B.
With Qwen3.5-4B, LendFly2 has the highest value in every column of both tables, one of them shared with LendSpark.
With Qwen3.5-9B, it is first on all nine general-purpose sets and on 13 of the 20 long-input sets, and LendSpark is first on the other seven.
On MiniCPM5-15B-A2.5B, LendSpark and DSpark are about equal on the general-purpose sets, and on the long-input sets LendSpark gets 1.9--4.3$\times$ as many tokens accepted as DSpark.

\begin{table*}[!ht]
  \caption{Tokens accepted per step on general-purpose benchmarks for every target and drafter: \cref{tab:general} with MiniCPM5-15B-A2.5B and LendFly2. Temperature 0: greedy decoding; 1: sampling. Bold: best drafter of the target at each temperature.}
  \label{tab:general_full}
  \centering
  \small
  \setlength{\tabcolsep}{2pt}
  \begin{tabular}{lcccccccccccccccccccc}
  \toprule
   & \multicolumn{6}{c}{Math} & \multicolumn{6}{c}{Code} & \multicolumn{6}{c}{Chat} &  &  \\
  \cmidrule(lr){2-7} \cmidrule(lr){8-13} \cmidrule(lr){14-19}
   & \multicolumn{2}{c}{GSM8K} & \multicolumn{2}{c}{MATH} & \multicolumn{2}{c}{AIME25} & \multicolumn{2}{c}{MBPP} & \multicolumn{2}{c}{HumanEval} & \multicolumn{2}{c}{LCB} & \multicolumn{2}{c}{MT-Bench} & \multicolumn{2}{c}{Alpaca} & \multicolumn{2}{c}{Arena-Hard} & \multicolumn{2}{c}{Avg.} \\
  \cmidrule(lr){2-3} \cmidrule(lr){4-5} \cmidrule(lr){6-7} \cmidrule(lr){8-9} \cmidrule(lr){10-11} \cmidrule(lr){12-13} \cmidrule(lr){14-15} \cmidrule(lr){16-17} \cmidrule(lr){18-19} \cmidrule(lr){20-21}
  Temperature & 0 & 1 & 0 & 1 & 0 & 1 & 0 & 1 & 0 & 1 & 0 & 1 & 0 & 1 & 0 & 1 & 0 & 1 & 0 & 1 \\
  \midrule
  \multicolumn{21}{@{}l}{\textit{Qwen3.5-4B}} \\
  \hspace{0.5em}DFlash & 5.52 & 4.61 & 5.30 & 4.42 & 4.68 & 3.71 & 4.27 & 3.45 & 4.94 & 4.01 & 3.76 & 3.01 & 3.10 & 2.70 & 2.82 & 2.45 & 2.92 & 2.46 & 4.15 & 3.42 \\
  \rowcolor{oursrow}\hspace{0.5em}LendFlash & 5.62 & 4.74 & 5.42 & 4.58 & 4.77 & 3.87 & 4.46 & 3.64 & 5.08 & 4.21 & 3.85 & 3.13 & 3.22 & 2.86 & 2.95 & 2.61 & 3.03 & 2.60 & 4.27 & 3.58 \\
  \hspace{0.5em}DSpark & 5.97 & 5.38 & 5.76 & 5.25 & 5.08 & 4.51 & 4.77 & 4.19 & 5.36 & 4.74 & 4.19 & 3.68 & 3.39 & 3.21 & 3.09 & 2.92 & 3.08 & 2.80 & 4.52 & 4.08 \\
  \hspace{0.5em}LongSpark & 5.98 & 5.36 & 5.74 & 5.25 & 5.10 & 4.51 & 4.89 & 4.28 & 5.31 & 4.68 & 4.09 & 3.62 & 3.43 & 3.24 & 3.18 & 2.99 & 3.04 & 2.79 & 4.53 & 4.08 \\
  \rowcolor{oursrow}\hspace{0.5em}LendSpark & 6.14 & 5.56 & 5.93 & 5.44 & 5.30 & 4.70 & 5.03 & 4.41 & 5.60 & 4.99 & 4.34 & 3.82 & 3.58 & 3.39 & 3.29 & 3.11 & 3.27 & 2.98 & 4.72 & 4.27 \\
  \rowcolor{oursrow}\hspace{0.5em}LendFly2 & \textbf{6.21} & \textbf{5.66} & \textbf{6.02} & \textbf{5.54} & \textbf{5.40} & \textbf{4.79} & \textbf{5.15} & \textbf{4.54} & \textbf{5.71} & \textbf{5.09} & \textbf{4.42} & \textbf{3.89} & \textbf{3.66} & \textbf{3.49} & \textbf{3.40} & \textbf{3.21} & \textbf{3.40} & \textbf{3.09} & \textbf{4.82} & \textbf{4.37} \\
  \midrule
  \multicolumn{21}{@{}l}{\textit{Qwen3.5-9B}} \\
  \hspace{0.5em}DFlash & 5.74 & 5.07 & 5.44 & 4.66 & 4.77 & 3.97 & 4.46 & 3.70 & 5.31 & 4.48 & 3.70 & 3.15 & 3.17 & 2.79 & 2.91 & 2.54 & 2.92 & 2.45 & 4.27 & 3.65 \\
  \rowcolor{oursrow}\hspace{0.5em}LendFlash & 5.85 & 5.21 & 5.57 & 4.83 & 4.92 & 4.19 & 4.62 & 3.89 & 5.49 & 4.69 & 3.80 & 3.28 & 3.31 & 2.97 & 3.05 & 2.72 & 3.04 & 2.60 & 4.41 & 3.82 \\
  \hspace{0.5em}DSpark & 6.23 & 5.87 & 5.93 & 5.54 & 5.28 & 4.90 & 5.03 & 4.54 & 5.80 & 5.21 & 4.14 & 3.86 & 3.52 & 3.38 & 3.26 & 3.09 & 3.17 & 2.86 & 4.71 & 4.36 \\
  \hspace{0.5em}LongSpark & 6.19 & 5.78 & 5.87 & 5.45 & 5.18 & 4.78 & 5.05 & 4.51 & 5.74 & 5.15 & 4.04 & 3.77 & 3.50 & 3.32 & 3.26 & 3.08 & 3.04 & 2.77 & 4.65 & 4.29 \\
  \rowcolor{oursrow}\hspace{0.5em}LendSpark & 6.32 & 5.96 & 6.03 & 5.62 & 5.37 & 4.99 & 5.15 & 4.65 & 5.92 & 5.36 & 4.23 & 3.95 & 3.64 & 3.48 & 3.37 & 3.20 & 3.26 & 2.95 & 4.81 & 4.46 \\
  \rowcolor{oursrow}\hspace{0.5em}LendFly2 & \textbf{6.36} & \textbf{6.03} & \textbf{6.13} & \textbf{5.72} & \textbf{5.47} & \textbf{5.05} & \textbf{5.28} & \textbf{4.78} & \textbf{6.02} & \textbf{5.51} & \textbf{4.31} & \textbf{4.01} & \textbf{3.76} & \textbf{3.57} & \textbf{3.51} & \textbf{3.32} & \textbf{3.38} & \textbf{3.05} & \textbf{4.91} & \textbf{4.56} \\
  \midrule
  \multicolumn{21}{@{}l}{\textit{MiniCPM5-15B-A2.5B}} \\
  \hspace{0.5em}DSpark & \textbf{5.06} & \textbf{4.78} & \textbf{4.92} & \textbf{4.63} & \textbf{4.42} & \textbf{4.14} & \textbf{4.85} & \textbf{4.36} & \textbf{5.27} & \textbf{4.54} & \textbf{3.83} & \textbf{3.22} & \textbf{2.98} & \textbf{2.89} & \textbf{3.12} & \textbf{2.87} & \textbf{2.90} & \textbf{2.56} & \textbf{4.15} & \textbf{3.78} \\
  \rowcolor{oursrow}\hspace{0.5em}LendSpark & \textbf{5.06} & 4.76 & 4.90 & 4.62 & 4.39 & 4.11 & 4.84 & 4.35 & 5.23 & 4.51 & 3.79 & 3.18 & \textbf{2.98} & 2.88 & \textbf{3.12} & \textbf{2.87} & 2.86 & 2.53 & 4.13 & 3.76 \\
  \bottomrule
  \end{tabular}
\end{table*}

\begin{table*}[!ht]
  \caption{Tokens accepted per step on long inputs for every target and drafter: \cref{tab:long} with MiniCPM5-15B-A2.5B and LendFly2, with greedy decoding; \method drafters read 1,024 selected positions on every set (\cref{app:modes}). Bold: best drafter of the target. LSpec: LongSpec; CSpan: CodeSpan; LSWE: LongSWE; ALB: AgentLongBench; SWE: SWE-bench (oracle); MemAgent: HotpotQA questions among Wikipedia paragraphs~\citep{yu2026memagent}. Avg.: mean of all columns.}
  \label{tab:long_full}
  \centering
  \small
  \newcommand{\nd}{\setbox0\hbox{0.00}\hbox to\wd0{\hss--\hss}}
  \setlength{\tabcolsep}{1.5pt}
  \begin{tabular}{lccccccccccccccccccccc}
  \toprule
   & \multicolumn{1}{c}{LSpec} & \multicolumn{1}{c}{CSpan} & \multicolumn{4}{c}{LSWE} & \multicolumn{3}{c}{ALB} & \multicolumn{3}{c}{SWE} & \multicolumn{4}{c}{RULER} & \multicolumn{4}{c}{MemAgent} & \multicolumn{1}{c}{Avg.} \\
  \cmidrule(lr){4-7} \cmidrule(lr){8-10} \cmidrule(lr){11-13} \cmidrule(lr){14-17} \cmidrule(lr){18-21}
  Drafter & 32K & 64K & 32K & 64K & 128K & 1M & 32K & 64K & 128K & 32K & 64K & 128K & 32K & 64K & 128K & 1M & 28K & 57K & 113K & 910K &  \\
  \midrule
  \multicolumn{22}{@{}l}{\textit{Qwen3.5-4B}} \\
  \hspace{0.5em}DFlash & 2.14 & 1.39 & 2.17 & 1.33 & 1.09 & 1.16 & 2.38 & 1.54 & 1.18 & 2.27 & 1.37 & 1.13 & 2.03 & 1.15 & 1.05 & 1.06 & 2.28 & 1.56 & 1.15 & 1.22 & 1.53 \\
  \rowcolor{oursrow}\hspace{0.5em}LendFlash & 3.47 & 4.76 & 3.96 & 3.97 & 3.83 & 3.57 & 5.41 & 5.57 & 5.58 & 4.79 & 5.16 & 5.06 & 5.40 & 5.25 & 5.13 & 3.93 & 3.95 & 4.01 & 4.08 & 3.64 & 4.53 \\
  \hspace{0.5em}DSpark & 2.59 & 1.73 & 2.58 & 1.54 & 1.26 & 1.35 & 3.09 & 1.96 & 1.46 & 2.70 & 1.75 & 1.24 & 2.38 & 1.43 & 1.16 & 1.18 & 2.89 & 2.08 & 1.45 & 1.62 & 1.87 \\
  \hspace{0.5em}LongSpark & 3.27 & 3.86 & 3.35 & 3.22 & 3.13 & 3.04 & 3.32 & 3.18 & 3.02 & 3.73 & 3.97 & 3.56 & 3.22 & 3.23 & 3.14 & 2.88 & 3.52 & 3.63 & 3.53 & 3.39 & 3.36 \\
  \rowcolor{oursrow}\hspace{0.5em}LendSpark & 3.76 & 5.20 & 4.30 & 4.36 & 4.09 & 3.97 & 5.90 & 5.98 & 5.99 & 5.14 & 5.43 & 5.47 & 5.77 & 5.59 & 5.43 & 4.31 & 4.44 & 4.52 & \textbf{4.52} & 4.10 & 4.91 \\
  \rowcolor{oursrow}\hspace{0.5em}LendFly2 & \textbf{3.83} & \textbf{5.28} & \textbf{4.36} & \textbf{4.40} & \textbf{4.24} & \textbf{4.05} & \textbf{5.94} & \textbf{6.09} & \textbf{6.05} & \textbf{5.47} & \textbf{5.68} & \textbf{5.50} & \textbf{5.78} & \textbf{5.64} & \textbf{5.50} & \textbf{4.39} & \textbf{4.45} & \textbf{4.61} & \textbf{4.52} & \textbf{4.18} & \textbf{5.00} \\
  \midrule
  \multicolumn{22}{@{}l}{\textit{Qwen3.5-9B}} \\
  \hspace{0.5em}DFlash & 2.23 & 1.64 & 2.30 & 1.47 & 1.18 & 1.29 & 2.47 & 1.54 & 1.26 & 2.68 & 1.60 & 1.20 & 2.48 & 1.56 & 1.11 & 1.19 & 2.67 & 1.85 & 1.33 & 1.56 & 1.73 \\
  \rowcolor{oursrow}\hspace{0.5em}LendFlash & 3.20 & 4.83 & 3.66 & 3.75 & 3.60 & 3.71 & 5.22 & 5.70 & 5.76 & 5.23 & 4.82 & 4.76 & 5.66 & 5.56 & 5.55 & 4.47 & 4.03 & 4.09 & 4.23 & 3.76 & 4.58 \\
  \hspace{0.5em}DSpark & 2.49 & 1.87 & 2.41 & 1.57 & 1.28 & 1.48 & 2.79 & 1.92 & 1.46 & 2.41 & 1.53 & 1.25 & 2.74 & 1.60 & 1.20 & 1.28 & 3.01 & 2.18 & 1.54 & 1.73 & 1.89 \\
  \hspace{0.5em}LongSpark & 3.06 & 4.00 & 3.12 & 3.15 & 3.24 & 3.23 & 3.37 & 3.24 & 3.16 & 3.92 & 3.71 & 3.78 & 3.40 & 3.36 & 3.37 & 3.14 & 3.62 & 3.73 & 3.67 & 3.63 & 3.44 \\
  \rowcolor{oursrow}\hspace{0.5em}LendSpark & 3.44 & 5.22 & 3.96 & 4.09 & 3.91 & 4.06 & 5.65 & \textbf{6.15} & \textbf{6.21} & \textbf{5.55} & 5.09 & \textbf{5.08} & \textbf{5.88} & \textbf{5.76} & \textbf{5.72} & 4.69 & 4.44 & 4.50 & 4.53 & 4.14 & 4.90 \\
  \rowcolor{oursrow}\hspace{0.5em}LendFly2 & \textbf{3.53} & \textbf{5.30} & \textbf{4.06} & \textbf{4.17} & \textbf{4.00} & \textbf{4.13} & \textbf{5.70} & 6.06 & 6.04 & 5.42 & \textbf{5.15} & 5.04 & 5.75 & 5.66 & 5.69 & \textbf{4.81} & \textbf{4.54} & \textbf{4.56} & \textbf{4.63} & \textbf{4.25} & \textbf{4.92} \\
  \midrule
  \multicolumn{22}{@{}l}{\textit{MiniCPM5-15B-A2.5B}} \\
  \hspace{0.5em}DSpark & 1.79 & 1.31 & 1.89 & 1.21 & 1.12 & 1.13 & 1.55 & 1.14 & 1.04 & 1.90 & 1.22 & 1.11 & 1.52 & 1.12 & 1.12 & 1.07 & 1.78 & 1.40 & 1.18 & 1.20 & 1.34 \\
  \rowcolor{oursrow}\hspace{0.5em}LendSpark & \textbf{3.46} & \textbf{4.59} & \textbf{3.65} & \textbf{3.54} & \textbf{3.34} & \textbf{3.48} & \textbf{4.61} & \textbf{4.93} & \textbf{4.46} & \textbf{3.90} & \textbf{3.71} & \textbf{3.56} & \textbf{4.38} & \textbf{4.33} & \textbf{3.88} & \textbf{3.15} & \textbf{4.17} & \textbf{3.92} & \textbf{3.97} & \textbf{3.78} & \textbf{3.94} \\
  \bottomrule
  \end{tabular}
\end{table*}

\subsection{Windows and Long Training}
\label{app:windows}

A drafter that reads the input by itself can be held to a window of recent positions or trained on longer inputs, and \cref{tab:window_tab2} gives both on every long-input set.
LendFlash and LendSpark get more tokens accepted than either version of their baselines on all 20 sets.
Training on sequences of up to 64K tokens raises both baselines on every set, but their acceptance still falls as the input grows from 32K to 128K tokens, most of all past 64K, the longest training length.
On RULER, DSpark then gets 5.08 tokens per step at 32K tokens, 4.29 at 64K and 2.97 at 128K, where LendSpark, trained on at most 4K tokens, gets 5.77, 5.59 and 5.43.
At 910K to 1M tokens, the longer training helps the baselines about as much as the window does, within 0.18 tokens per step.

\begin{table*}[!ht]
  \caption{Tokens accepted per step with a window or longer training, on the sets of \cref{tab:long} (target Qwen3.5-4B). 4K: reading only the last 4,096 positions of the input; +\,LongAlign: reading every position after three more epochs of training on LongAlign-10K with sequences of up to 64K tokens. The other rows are those of \cref{tab:long}. Avg.: mean of all columns.}
  \label{tab:window_tab2}
  \centering
  \small
  \newcommand{\nd}{\setbox0\hbox{0.00}\hbox to\wd0{\hss--\hss}}
  \setlength{\tabcolsep}{1.3pt}
  \begin{tabular}{lccccccccccccccccccccc}
  \toprule
   & \multicolumn{1}{c}{LSpec} & \multicolumn{1}{c}{CSpan} & \multicolumn{4}{c}{LSWE} & \multicolumn{3}{c}{ALB} & \multicolumn{3}{c}{SWE} & \multicolumn{4}{c}{RULER} & \multicolumn{4}{c}{MemAgent} & Avg. \\
  \cmidrule(lr){4-7} \cmidrule(lr){8-10} \cmidrule(lr){11-13} \cmidrule(lr){14-17} \cmidrule(lr){18-21}
  Drafter & 32K & 64K & 32K & 64K & 128K & 1M & 32K & 64K & 128K & 32K & 64K & 128K & 32K & 64K & 128K & 1M & 28K & 57K & 113K & 910K & \\
  \midrule
  \multicolumn{22}{@{}l}{\textit{Qwen3.5-4B}} \\
  \hspace{0.5em}DFlash & 2.14 & 1.39 & 2.17 & 1.33 & 1.09 & 1.16 & 2.38 & 1.54 & 1.18 & 2.27 & 1.37 & 1.13 & 2.03 & 1.15 & 1.05 & 1.06 & 2.28 & 1.56 & 1.15 & 1.22 & 1.53 \\
  \hspace{0.5em}\hspace{0.5em}+\,LongAlign & 3.28 & 3.85 & 3.56 & 3.00 & 2.27 & 2.49 & 4.59 & 4.03 & 2.99 & 4.11 & 3.89 & 2.62 & 4.67 & 3.85 & 2.62 & 2.05 & 3.70 & 3.56 & 2.96 & 2.83 & 3.35 \\
  \hspace{0.5em}DFlash\,4K & 2.68 & 3.13 & 2.74 & 2.48 & 2.41 & 2.48 & 2.69 & 2.44 & 2.30 & 2.92 & 3.10 & 2.85 & 2.47 & 2.40 & 2.34 & 2.06 & 2.76 & 2.68 & 2.52 & 2.66 & 2.61 \\
  \rowcolor{oursrow}\hspace{0.5em}LendFlash & 3.47 & 4.76 & 3.96 & 3.97 & 3.83 & 3.57 & 5.41 & 5.57 & 5.58 & 4.79 & 5.16 & 5.06 & 5.40 & 5.25 & 5.13 & 3.93 & 3.95 & 4.01 & 4.08 & 3.64 & 4.53 \\
  \midrule
  \hspace{0.5em}DSpark & 2.59 & 1.73 & 2.58 & 1.54 & 1.26 & 1.35 & 3.09 & 1.96 & 1.46 & 2.70 & 1.75 & 1.24 & 2.38 & 1.43 & 1.16 & 1.18 & 2.89 & 2.08 & 1.45 & 1.62 & 1.87 \\
  \hspace{0.5em}\hspace{0.5em}+\,LongAlign & 3.53 & 4.31 & 3.86 & 3.36 & 2.64 & 2.82 & 4.99 & 4.44 & 3.28 & 4.49 & 4.33 & 3.08 & 5.08 & 4.29 & 2.97 & 2.30 & 4.13 & 4.00 & 3.45 & 3.23 & 3.73 \\
  \hspace{0.5em}DSpark\,4K & 2.97 & 3.35 & 2.91 & 2.63 & 2.52 & 2.66 & 2.97 & 2.63 & 2.47 & 3.15 & 3.39 & 3.03 & 2.62 & 2.58 & 2.49 & 2.37 & 3.04 & 2.93 & 2.75 & 3.05 & 2.83 \\
  \rowcolor{oursrow}\hspace{0.5em}LendSpark & 3.76 & 5.20 & 4.30 & 4.36 & 4.09 & 3.97 & 5.90 & 5.98 & 5.99 & 5.14 & 5.43 & 5.47 & 5.77 & 5.59 & 5.43 & 4.31 & 4.44 & 4.52 & 4.52 & 4.10 & 4.91 \\
  \bottomrule
  \end{tabular}
\end{table*}

\subsection{Acceptance at 1M Tokens}
\label{app:onem}

An input of 1M tokens is four times the native window of Qwen3.5, and at this length the target itself answers fewer questions.
Of the 195 RULER questions (\cref{tab:sets}), both Qwen3.5 targets answer 147 (75\%), against 621 and 617 of 650 at 128K (96\% and 95\%).
\Cref{tab:onem} therefore splits the acceptance by whether the target's output contains the reference answers.

On the answered questions, LendSpark still gets 5.02 tokens per step with Qwen3.5-4B and 5.06 with Qwen3.5-9B, over four times as many as DSpark.
On the others, it gets 3.43 and 4.04, against 1.17 and 1.42 for DSpark.
From 128K to 1M tokens, LendSpark loses 1.12 and 1.03 on all questions, and 0.49 and 0.70 on the answered ones.
About half of the loss with Qwen3.5-4B, and a third with Qwen3.5-9B, comes with questions that the target no longer answers.

\begin{table}[!ht]
  \caption{Tokens accepted per step on RULER, split by whether the target itself answers the question. A question counts as answered when the target's greedy output contains every reference answer (any one of them on the two question-answering tasks). \textit{All} repeats \cref{tab:long} at 128K and 1M tokens; the other two columns pool the steps of the answered questions and of the others.}
  \label{tab:onem}
  \centering
  \small
  \setlength{\tabcolsep}{5pt}
  \begin{tabular}{lcccccccc}
  \toprule
   & \multicolumn{2}{c}{Questions} & \multicolumn{3}{c}{LendSpark} & \multicolumn{3}{c}{DSpark} \\
  \cmidrule(lr){2-3} \cmidrule(lr){4-6} \cmidrule(lr){7-9}
  Input & All & Answered & All & Answered & Others & All & Answered & Others \\
  \midrule
  \multicolumn{9}{@{}l}{\textit{Qwen3.5-4B}} \\
  \quad 4K & 650 & 629 & 5.71 & 5.74 & 3.83 & 5.37 & 5.39 & 3.83 \\
  \quad 128K & 650 & 621 & 5.43 & 5.51 & 3.46 & 1.16 & 1.16 & 1.20 \\
  \quad 1M & 195 & 147 & 4.31 & 5.02 & 3.43 & 1.18 & 1.18 & 1.17 \\
  \addlinespace
  \multicolumn{9}{@{}l}{\textit{Qwen3.5-9B}} \\
  \quad 4K & 650 & 632 & 5.92 & 5.94 & 4.45 & 5.70 & 5.72 & 4.18 \\
  \quad 128K & 650 & 617 & 5.72 & 5.76 & 5.25 & 1.20 & 1.19 & 1.35 \\
  \quad 1M & 195 & 147 & 4.69 & 5.06 & 4.04 & 1.28 & 1.23 & 1.42 \\
  \bottomrule
  \end{tabular}
\end{table}

\subsection{How Many Positions Selection Needs}
\label{app:positions}

A few hundred positions are enough for the far read (\cref{tab:modes}).
Up to 128K tokens, reading 1,024 selected positions stays within 0.10 tokens per step of reading every position on all 17 sets.
At 910K and 1M tokens it gets more, 4.10 against 3.94 and 4.31 against 4.01.
Reading 512 positions costs at most 0.09 tokens per step against 1,024, and reading 256 costs 0.12--0.53.
With 128 positions, selection keeps only the two newest blocks, which the near window already covers.
The acceptance then falls from 3.76--5.99 to 2.28--3.01 tokens per step, against 2.11--2.35 with the far read switched off.
Most of the gain of the far read comes from the older blocks that the reader picks.

\begin{table*}[!ht]
  \caption{Tokens accepted per step of LendSpark (target Qwen3.5-4B, three epochs of training) with the far read in each mode, on the sets of \cref{tab:long}. Switched off: at inference only, after training with it. All rows of a column use the same questions. Selection reads blocks of 64 positions, the two most recent and those with the highest attention of the reader's heads, up to the number of positions given. LSpec: LongSpec; CSpan: CodeSpan; LSWE: LongSWE; ALB: AgentLongBench; SWE: SWE-bench (oracle).}
  \label{tab:modes}
  \centering
  \small
  \newcommand{\nd}{\setbox0\hbox{0.00}\hbox to\wd0{\hss--\hss}}
  \setlength{\tabcolsep}{1.5pt}
  \begin{tabular}{lccccccccccccccccccc}
  \toprule
   & \multicolumn{1}{c}{LSpec} & \multicolumn{1}{c}{CSpan} & \multicolumn{3}{c}{LSWE} & \multicolumn{3}{c}{ALB} & \multicolumn{3}{c}{SWE} & \multicolumn{4}{c}{RULER} & \multicolumn{4}{c}{MemAgent} \\
  \cmidrule(lr){4-6} \cmidrule(lr){7-9} \cmidrule(lr){10-12} \cmidrule(lr){13-16} \cmidrule(lr){17-20}
  Far read & 32K & 64K & 32K & 64K & 128K & 32K & 64K & 128K & 32K & 64K & 128K & 32K & 64K & 128K & 1M & 28K & 57K & 113K & 910K \\
  \midrule
  Far read switched off & 2.21 & 2.11 & 2.15 & 2.20 & 2.11 & 2.21 & 2.17 & 2.18 & 2.30 & 2.20 & 2.13 & 2.32 & 2.32 & 2.32 & 2.20 & 2.33 & 2.35 & 2.28 & 2.22 \\
  All positions & 3.76 & 5.16 & 4.28 & 4.31 & 4.06 & 5.85 & 5.89 & 5.89 & 5.21 & 5.42 & 5.39 & 5.80 & 5.64 & 5.50 & 4.01 & 4.41 & 4.55 & 4.55 & 3.94 \\
  \multicolumn{20}{@{}l}{\textit{Selection}} \\
  \quad 1,024 positions & 3.76 & 5.20 & 4.30 & 4.36 & 4.09 & 5.90 & 5.98 & 5.99 & 5.14 & 5.43 & 5.47 & 5.77 & 5.59 & 5.43 & 4.31 & 4.44 & 4.52 & 4.52 & 4.10 \\
  \quad 512 positions & 3.72 & 5.14 & 4.25 & 4.30 & 4.07 & 5.89 & 5.96 & 5.90 & 5.12 & 5.37 & 5.42 & 5.68 & 5.50 & 5.36 & 4.33 & 4.38 & 4.55 & 4.56 & 4.06 \\
  \quad 256 positions & 3.61 & 4.87 & 4.08 & 4.11 & 3.91 & 5.73 & 5.73 & 5.64 & 4.92 & 5.20 & 5.22 & 5.24 & 5.09 & 4.98 & 4.07 & 4.24 & 4.39 & 4.37 & 3.98 \\
  \quad 128 positions & 2.73 & 2.61 & 2.55 & 2.45 & 2.42 & 2.42 & 2.40 & 2.32 & 2.55 & 2.54 & 2.28 & 2.44 & 2.48 & 2.46 & 2.47 & 2.85 & 3.01 & 2.97 & 3.00 \\
  \bottomrule
  \end{tabular}
\end{table*}

\subsection{Ablations by Set}
\label{app:ablation}

With and without selection, borrowing the reader gets more tokens accepted than five groups, rank 32 or the target KV cache on each of the 17 long-input sets up to 128K tokens (\cref{tab:ablation_sets}).
Its gain over no far read is 0.46--2.51 tokens per step, the largest on ALB.
Without selection, the averages on the target KV cache fall from 3.80--4.10 to 2.05--3.27 tokens per step, while those with the reader go from 4.54--4.83 to 4.51--4.81, so the reader finds the needed text by itself.

\begin{table*}[!ht]
  \caption{\textbf{The ablations of \cref{tab:ablation,tab:ablation_more} on each long-input set} (Qwen3.5-4B, one epoch of training; tokens accepted per step). Rank first: near window of 128 tokens. Five groups (layer/KV): 19/3, 23/3, 19/2, 19/1 and 15/3, the best on single needles at 4K. No far read: trained without it. KV: the target KV cache. Selection: each group picks its own positions. Avg.: mean per length. Sets as in \cref{tab:modes}.}
  \label{tab:ablation_sets}
  \centering
  \small
  \setlength{\tabcolsep}{1.5pt}
  \begin{tabular}{lcccccccccccccccccccc}
  \toprule
   & \multicolumn{1}{c}{LSpec} & \multicolumn{1}{c}{CSpan} & \multicolumn{3}{c}{LSWE} & \multicolumn{3}{c}{ALB} & \multicolumn{3}{c}{SWE} & \multicolumn{3}{c}{RULER} & \multicolumn{3}{c}{MemAgent} & \multicolumn{3}{c}{Avg.} \\
  \cmidrule(lr){4-6} \cmidrule(lr){7-9} \cmidrule(lr){10-12} \cmidrule(lr){13-15} \cmidrule(lr){16-18} \cmidrule(lr){19-21}
  Variant & 32K & 64K & 32K & 64K & 128K & 32K & 64K & 128K & 32K & 64K & 128K & 32K & 64K & 128K & 28K & 57K & 113K & 32K & 64K & 128K \\
  \midrule
  \multicolumn{21}{@{}l}{\textit{Far read over 1,024 selected positions}} \\
  \rowcolor{oursrow}\hspace{0.5em}rank first & 3.48 & 4.82 & 3.96 & 4.02 & 3.81 & 5.47 & 5.50 & 5.42 & 4.64 & 4.99 & 5.00 & 5.54 & 5.39 & 5.24 & 4.16 & 4.28 & 4.23 & 4.54 & 4.83 & 4.74 \\
  \hspace{0.5em}five groups & 3.35 & 4.38 & 3.82 & 3.86 & 3.66 & 4.42 & 4.36 & 4.20 & 4.54 & 4.80 & 4.65 & 5.14 & 5.02 & 4.89 & 4.04 & 4.12 & 4.10 & 4.22 & 4.42 & 4.30 \\
  \hspace{0.5em}five, reader 2nd & 3.42 & 4.61 & 3.87 & 3.93 & 3.74 & 5.00 & 5.02 & 4.90 & 4.66 & 4.93 & 4.79 & 5.33 & 5.16 & 5.01 & 4.06 & 4.21 & 4.21 & 4.39 & 4.64 & 4.53 \\
  \hspace{0.5em}ranks 1 and 2 & 3.49 & 4.83 & 3.96 & 3.98 & 3.78 & 5.48 & 5.55 & 5.49 & 4.71 & 5.02 & 4.87 & 5.52 & 5.41 & 5.24 & 4.26 & 4.34 & 4.38 & 4.57 & 4.85 & 4.75 \\
  \hspace{0.5em}rank 32 & 3.01 & 3.49 & 3.13 & 3.09 & 3.02 & 3.13 & 3.08 & 2.96 & 3.57 & 3.69 & 3.40 & 3.30 & 3.26 & 3.17 & 3.38 & 3.49 & 3.38 & 3.25 & 3.35 & 3.19 \\
  \hspace{0.5em}heads trained & 3.43 & 4.87 & 4.00 & 3.99 & 3.78 & 5.37 & 5.51 & 5.42 & 4.42 & 4.89 & 4.94 & 5.33 & 5.29 & 4.94 & 4.08 & 4.17 & 4.12 & 4.44 & 4.79 & 4.64 \\
  \hspace{0.5em}window 256 & 3.49 & 4.85 & 4.05 & 4.04 & 3.88 & 5.50 & 5.64 & 5.56 & 4.78 & 5.20 & 5.09 & 5.53 & 5.36 & 5.24 & 4.20 & 4.22 & 4.27 & 4.59 & 4.89 & 4.80 \\
  \hspace{0.5em}window 512 & 3.50 & 4.86 & 4.03 & 4.07 & 3.88 & 5.43 & 5.54 & 5.43 & 4.90 & 5.23 & 5.10 & 5.55 & 5.35 & 5.23 & 4.16 & 4.30 & 4.28 & 4.59 & 4.89 & 4.78 \\
  \hspace{0.5em}KV, Q trained & 3.16 & 4.06 & 3.37 & 3.31 & 3.15 & 4.65 & 4.74 & 4.64 & 3.84 & 4.06 & 3.91 & 4.82 & 4.58 & 4.48 & 3.80 & 3.84 & 3.80 & 3.94 & 4.10 & 4.00 \\
  \hspace{0.5em}KV, frozen & 3.04 & 3.75 & 3.24 & 3.17 & 2.98 & 4.44 & 4.51 & 4.41 & 3.66 & 3.88 & 3.67 & 4.73 & 4.48 & 4.37 & 3.67 & 3.70 & 3.60 & 3.80 & 3.92 & 3.81 \\
  \midrule
  \multicolumn{21}{@{}l}{\textit{Far read over all positions}} \\
  \rowcolor{oursrow}\hspace{0.5em}rank first & 3.48 & 4.76 & 3.94 & 4.00 & 3.77 & 5.36 & 5.34 & 5.25 & 4.60 & 4.99 & 4.84 & 5.56 & 5.40 & 5.25 & 4.13 & 4.35 & 4.28 & 4.51 & 4.81 & 4.68 \\
  \hspace{0.5em}five groups & 3.33 & 4.29 & 3.78 & 3.79 & 3.60 & 4.23 & 4.11 & 3.94 & 4.51 & 4.72 & 4.56 & 5.10 & 4.95 & 4.78 & 4.04 & 4.11 & 4.07 & 4.16 & 4.33 & 4.19 \\
  \hspace{0.5em}rank 32 & 3.02 & 3.48 & 3.13 & 3.09 & 3.01 & 3.12 & 3.08 & 2.96 & 3.56 & 3.69 & 3.38 & 3.30 & 3.25 & 3.16 & 3.38 & 3.50 & 3.38 & 3.25 & 3.35 & 3.18 \\
  \hspace{0.5em}heads trained & 3.35 & 4.49 & 3.84 & 3.78 & 3.57 & 4.97 & 5.10 & 5.04 & 4.16 & 4.54 & 4.53 & 4.90 & 4.68 & 4.45 & 3.94 & 4.03 & 3.97 & 4.19 & 4.44 & 4.31 \\
  \hspace{0.5em}window 256 & 3.49 & 4.78 & 4.01 & 4.03 & 3.82 & 5.42 & 5.48 & 5.39 & 4.82 & 5.16 & 4.98 & 5.52 & 5.41 & 5.22 & 4.16 & 4.23 & 4.24 & 4.57 & 4.85 & 4.73 \\
  \hspace{0.5em}window 512 & 3.49 & 4.82 & 4.00 & 4.04 & 3.82 & 5.33 & 5.34 & 5.21 & 4.85 & 5.21 & 4.98 & 5.54 & 5.37 & 5.20 & 4.14 & 4.25 & 4.22 & 4.56 & 4.84 & 4.69 \\
  \hspace{0.5em}KV, Q trained & 2.86 & 3.06 & 2.63 & 2.04 & 1.76 & 3.10 & 2.81 & 2.24 & 2.90 & 2.58 & 1.85 & 2.95 & 2.49 & 2.15 & 3.24 & 2.73 & 2.29 & 2.95 & 2.62 & 2.05 \\
  \hspace{0.5em}KV, frozen & 2.85 & 2.81 & 2.79 & 2.09 & 1.75 & 3.30 & 2.78 & 2.24 & 3.05 & 2.66 & 1.92 & 4.10 & 3.03 & 2.49 & 3.52 & 3.43 & 2.70 & 3.27 & 2.80 & 2.22 \\
  \midrule
  no far read & 3.02 & 3.45 & 3.11 & 3.07 & 3.00 & 3.09 & 3.02 & 2.91 & 3.51 & 3.65 & 3.37 & 3.28 & 3.31 & 3.24 & 3.42 & 3.52 & 3.45 & 3.24 & 3.34 & 3.19 \\
  \bottomrule
  \end{tabular}
\end{table*}

\subsection{Where the Gain Comes From}
\label{app:gain}

The reader is chosen on needle questions, so we check that the gain of \method reaches beyond them, to text that is not copied from the input and to other tasks.

\paragraph{Copied and other tokens.}
Part of an answer, such as the number that a needle question asks for, is copied from the input, and the rest is new text.
\Cref{tab:copy_split} splits the rounds by whether the target's next four tokens already appear before the window of a \method drafter.
LendSpark leads on both kinds of rounds in every column.
On the rounds that copy, it averages 6.23 tokens per step, against 3.61 for LongSpark.
On the others, it averages 3.96, against 3.21 for LongSpark and 1.80 for DSpark, so \method also helps on new text.
From about 32K to 128K tokens, averaged over the five benchmarks with both, LendSpark loses only 0.1 tokens per step on the rounds that copy and almost nothing on the others, while DSpark loses 1.6 and 1.2.

\begin{table*}[!ht]
  \caption{\textbf{Tokens accepted per step on rounds that copy the input and on the other rounds} (Qwen3.5-4B; \cref{tab:long} without RULER at 1M). A round copies when the target's next four tokens appear verbatim in the input or the earlier output before the last 128 positions, outside the window of a \method drafter. Mean: over the 19 columns. Bold: best drafter.}
  \label{tab:copy_split}
  \centering
  \small
  \setlength{\tabcolsep}{1.6pt}
  \begin{tabular}{lcccccccccccccccccccc}
  \toprule
   & \multicolumn{1}{c}{LSpec} & \multicolumn{1}{c}{CSpan} & \multicolumn{4}{c}{LSWE} & \multicolumn{3}{c}{ALB} & \multicolumn{3}{c}{SWE} & \multicolumn{3}{c}{RULER} & \multicolumn{4}{c}{MemAgent} & \multicolumn{1}{c}{Mean} \\
  \cmidrule(lr){4-7} \cmidrule(lr){8-10} \cmidrule(lr){11-13} \cmidrule(lr){14-16} \cmidrule(lr){17-20}
  Drafter & 32K & 64K & 32K & 64K & 128K & 1M & 32K & 64K & 128K & 32K & 64K & 128K & 32K & 64K & 128K & 28K & 57K & 113K & 910K &  \\
  \midrule
  \multicolumn{21}{@{}l}{\textit{Rounds that copy the input}} \\
  \hspace{0.5em}DSpark & 3.65 & 1.78 & 3.01 & 1.48 & 1.21 & 1.36 & 3.28 & 1.98 & 1.51 & 2.93 & 1.77 & 1.20 & 2.14 & 1.25 & 1.07 & 3.18 & 2.28 & 1.48 & 1.78 & 2.02 \\
  \hspace{0.5em}DSpark\,4K & 4.60 & 3.72 & 3.39 & 2.66 & 2.68 & 3.01 & 3.02 & 2.57 & 2.39 & 3.43 & 3.65 & 3.19 & 2.14 & 2.10 & 2.08 & 3.09 & 3.16 & 2.84 & 3.70 & 3.02 \\
  \hspace{0.5em}LongSpark & 4.74 & 4.17 & 4.01 & 3.62 & 3.67 & 3.52 & 3.37 & 3.12 & 2.94 & 4.10 & 4.27 & 3.73 & 2.67 & 2.67 & 2.66 & 3.73 & 4.01 & 3.65 & 4.05 & 3.61 \\
  \rowcolor{oursrow}\hspace{0.5em}LendSpark & \textbf{6.32} & \textbf{6.08} & \textbf{6.07} & \textbf{6.18} & \textbf{5.81} & \textbf{5.67} & \textbf{6.81} & \textbf{6.61} & \textbf{6.42} & \textbf{6.04} & \textbf{6.16} & \textbf{6.33} & \textbf{6.87} & \textbf{6.73} & \textbf{6.69} & \textbf{6.11} & \textbf{6.10} & \textbf{5.92} & \textbf{5.53} & \textbf{6.23} \\
  \midrule
  \multicolumn{21}{@{}l}{\textit{Other rounds}} \\
  \hspace{0.5em}DSpark & 1.98 & 1.58 & 2.23 & 1.58 & 1.30 & 1.34 & 2.64 & 1.84 & 1.20 & 2.28 & 1.69 & 1.36 & 2.57 & 1.59 & 1.24 & 2.79 & 2.01 & 1.44 & 1.53 & 1.80 \\
  \hspace{0.5em}DSpark\,4K & 2.17 & 2.55 & 2.53 & 2.61 & 2.38 & 2.43 & 2.84 & 3.00 & 3.12 & 2.65 & 2.80 & 2.71 & 3.02 & 2.98 & 2.81 & 3.03 & 2.84 & 2.72 & 2.71 & 2.73 \\
  \hspace{0.5em}LongSpark & 2.49 & 3.16 & 2.85 & 2.94 & 2.72 & 2.73 & 3.16 & 3.48 & 3.61 & 3.04 & 3.22 & 3.18 & 3.68 & 3.67 & 3.52 & 3.45 & 3.49 & 3.49 & 3.04 & 3.21 \\
  \rowcolor{oursrow}\hspace{0.5em}LendSpark & \textbf{2.65} & \textbf{3.57} & \textbf{3.35} & \textbf{3.55} & \textbf{3.19} & \textbf{3.18} & \textbf{4.24} & \textbf{4.04} & \textbf{4.29} & \textbf{3.91} & \textbf{4.09} & \textbf{4.18} & \textbf{5.28} & \textbf{5.12} & \textbf{4.91} & \textbf{4.01} & \textbf{4.08} & \textbf{4.15} & \textbf{3.48} & \textbf{3.96} \\
  \bottomrule
  \end{tabular}
\end{table*}

\begin{figure*}[!ht]
  \centering
  \includegraphics[width=\textwidth]{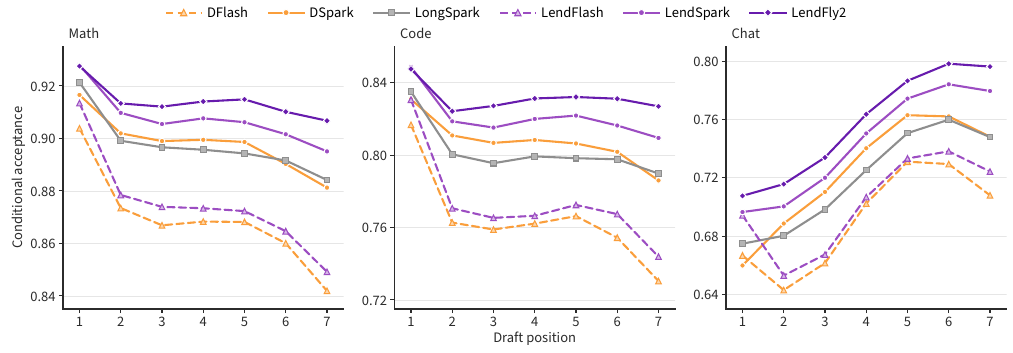}
  \caption{\textbf{Acceptance along the block, general-purpose sets} (Qwen3.5-4B, the rounds behind \cref{tab:general}). Conditional acceptance: the share of rounds that accept draft $k$ among the rounds that accepted all drafts before it. Each panel pools the rounds of its three benchmarks and has its own vertical range.}
  \label{fig:cond_short}
\end{figure*}

\begin{figure*}[!ht]
  \centering
  \includegraphics[width=\textwidth]{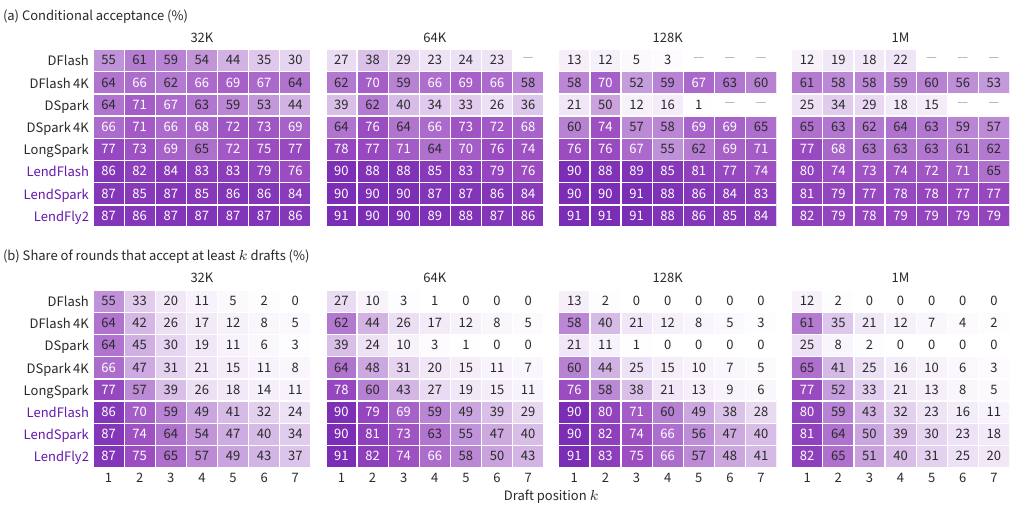}
  \caption{\textbf{Acceptance along the block, long inputs} (Qwen3.5-4B, the rounds behind \cref{tab:long}), in per cent. (a) Conditional acceptance, as in \cref{fig:cond_short}. (b) The share of all rounds that accept at least $k$ drafts. DFlash\,4K and DSpark\,4K read only the last 4,096 positions. Each block of cells pools the sets at its length, with MemAgent at the nearest one. A dash marks a position that fewer than 100 rounds reach.}
  \label{fig:cond_long}
\end{figure*}

\paragraph{Along the block.}
\Cref{fig:cond_short,fig:cond_long} give the conditional acceptance at position $k$, the share of rounds that accept draft $k$ among those that accepted all drafts before it.
On the general-purpose sets, all drafters lie within 0.1 of each other at every position.
On long inputs, DFlash and DSpark lose most rounds at the first draft, which the target accepts in fewer than 40\% of the rounds from 64K tokens on, since their own attention is trained on at most 4K tokens.
LendSpark is trained on the same sequences but reads the input through the target's reader.
It gets the first draft accepted in more than 80\% of the rounds at every length, and each later draft in more than 75\% of the rounds that reach it, so its gain holds along the block.


\paragraph{By task.}
LendSpark gets more tokens accepted than every baseline on each task of RULER and each question type of ALB, at every length and for every target (\cref{tab:ruler_tasks,tab:ruler_tasks_more,tab:alb_tasks}).
Without the three multi-key tasks on which the reader is chosen, its average on RULER with Qwen3.5-4B changes from 5.77 to 5.71 tokens per step at 32K tokens and from 4.31 to 4.33 at 1M.
Variable tracking and the two aggregation tasks draw on many places of the input, and with this target LendSpark still gets 3.20--4.62 on them at 1M tokens, against 1.00--1.17 for DSpark.

\begin{table*}[!ht]
  \caption{Tokens accepted per step on each task of RULER, for the drafters and inputs of \cref{tab:long_full} (50 questions per task up to 128K tokens and 15 at 1M), pooled over the steps of the task's questions. S: single needle; MK: multiple keys; MV: multiple values; MQ: multiple queries; VT: variable tracking; CWE and FWE: common and frequent words; QA: question answering. All: the cell of \cref{tab:long_full}. No MK: the ten tasks left without the three multi-key tasks, on which the reader is chosen (\cref{app:srh}). Bold: the best drafter of the target at each length. Target Qwen3.5-4B; \cref{tab:ruler_tasks_more} gives the other two targets.}
  \label{tab:ruler_tasks}
  \centering
  \small
  \setlength{\tabcolsep}{3pt}
  \begin{tabular}{llccccccccccccccc}
  \toprule
   & & \multicolumn{8}{c}{Retrieval} & Tracing & \multicolumn{2}{c}{Aggregation} & \multicolumn{2}{c}{QA} & \multicolumn{2}{c}{Mean} \\
  \cmidrule(lr){3-10}\cmidrule(lr){11-11}\cmidrule(lr){12-13}\cmidrule(lr){14-15}\cmidrule(lr){16-17}
  Len & Drafter & S1 & S2 & S3 & MK1 & MK2 & MK3 & MV & MQ & VT & CWE & FWE & 1 & 2 & All & No MK \\
  \midrule
  \multicolumn{17}{@{}l}{\textit{Qwen3.5-4B}} \\
  32K & DFlash & 1.57 & 1.75 & 1.89 & 1.84 & 2.22 & 1.42 & 2.51 & 2.69 & 1.59 & 2.15 & 2.14 & 1.72 & 1.68 & 2.03 & 2.15 \\
  \rowcolor{oursrow} & LendFlash & \textbf{5.00} & 4.49 & 6.45 & \textbf{5.00} & \textbf{5.00} & 6.39 & 6.91 & 6.98 & 4.08 & 3.76 & 5.00 & 3.92 & 3.52 & 5.40 & 5.32 \\
   & DSpark & 1.85 & 2.40 & 1.93 & 2.20 & 2.51 & 1.73 & 3.14 & 3.57 & 1.89 & 2.01 & 2.90 & 2.11 & 2.05 & 2.38 & 2.50 \\
   & LongSpark & 2.96 & 2.77 & 2.53 & 2.75 & 2.98 & 2.70 & 3.73 & 4.59 & 1.79 & 3.62 & 4.81 & 2.62 & 2.33 & 3.22 & 3.34 \\
  \rowcolor{oursrow} & LendSpark & \textbf{5.00} & 4.77 & 7.09 & \textbf{5.00} & \textbf{5.00} & 6.84 & \textbf{7.11} & 7.08 & \textbf{4.77} & \textbf{4.34} & \textbf{5.13} & 4.31 & 3.52 & 5.77 & \textbf{5.71} \\
  \rowcolor{oursrow} & LendFly2 & \textbf{5.00} & \textbf{4.84} & \textbf{7.12} & \textbf{5.00} & \textbf{5.00} & \textbf{7.21} & 6.90 & \textbf{7.28} & 4.59 & 4.23 & 4.98 & \textbf{4.64} & \textbf{3.85} & \textbf{5.78} & 5.70 \\
  \addlinespace[2pt]
  64K & DFlash & 1.00 & 1.12 & 1.02 & 1.00 & 1.23 & 1.21 & 1.04 & 1.24 & 1.04 & 1.35 & 1.17 & 1.29 & 1.21 & 1.15 & 1.15 \\
  \rowcolor{oursrow} & LendFlash & \textbf{5.00} & 4.03 & 6.41 & \textbf{5.00} & 4.95 & 5.95 & 6.89 & 6.97 & 4.08 & 3.66 & 5.19 & 3.45 & 3.91 & 5.25 & 5.19 \\
   & DSpark & 1.11 & 1.44 & 1.20 & 1.38 & 1.58 & 1.22 & 1.85 & 1.81 & 1.01 & 1.31 & 1.48 & 1.59 & 1.39 & 1.43 & 1.46 \\
   & LongSpark & 2.91 & 2.95 & 2.56 & 2.86 & 2.94 & 2.64 & 3.85 & 4.51 & 1.76 & 3.55 & 5.00 & 2.56 & 2.47 & 3.23 & 3.34 \\
  \rowcolor{oursrow} & LendSpark & \textbf{5.00} & 4.44 & 7.04 & 4.95 & \textbf{5.00} & 6.63 & \textbf{7.10} & 7.14 & \textbf{4.60} & \textbf{4.02} & \textbf{5.34} & 3.87 & 3.80 & 5.59 & 5.53 \\
  \rowcolor{oursrow} & LendFly2 & \textbf{5.00} & \textbf{4.46} & \textbf{7.09} & \textbf{5.00} & \textbf{5.00} & \textbf{7.07} & \textbf{7.10} & \textbf{7.26} & 4.38 & 4.01 & 5.10 & \textbf{4.24} & \textbf{4.13} & \textbf{5.64} & \textbf{5.55} \\
  \addlinespace[2pt]
  128K & DFlash & 1.00 & 1.06 & 1.00 & 1.00 & 1.06 & 1.11 & 1.00 & 1.00 & 1.00 & 1.26 & 1.05 & 1.07 & 1.05 & 1.05 & 1.05 \\
  \rowcolor{oursrow} & LendFlash & \textbf{5.00} & 4.04 & 6.37 & \textbf{5.00} & \textbf{5.00} & 5.78 & 6.81 & 6.92 & 3.97 & 3.50 & 5.00 & 3.43 & 3.74 & 5.13 & 5.07 \\
   & DSpark & 1.00 & 1.15 & 1.03 & 1.00 & 1.18 & 1.07 & 1.50 & 1.27 & 1.00 & 1.11 & 1.05 & 1.27 & 1.29 & 1.16 & 1.18 \\
   & LongSpark & 2.92 & 2.79 & 2.51 & 2.70 & 2.94 & 2.63 & 3.70 & 4.49 & 1.80 & 3.31 & 4.78 & 2.45 & 2.38 & 3.14 & 3.24 \\
  \rowcolor{oursrow} & LendSpark & \textbf{5.00} & \textbf{4.33} & 7.00 & \textbf{5.00} & \textbf{5.00} & 6.15 & \textbf{7.12} & 7.11 & 4.33 & 3.81 & \textbf{5.38} & 3.82 & 3.55 & 5.43 & \textbf{5.39} \\
  \rowcolor{oursrow} & LendFly2 & \textbf{5.00} & 4.28 & \textbf{7.12} & \textbf{5.00} & \textbf{5.00} & \textbf{6.96} & 7.04 & \textbf{7.26} & \textbf{4.37} & \textbf{3.86} & 4.76 & \textbf{3.96} & \textbf{3.91} & \textbf{5.50} & \textbf{5.39} \\
  \addlinespace[2pt]
  1M & DFlash & 1.00 & 1.09 & 1.00 & 1.10 & 1.02 & 1.09 & 1.04 & 1.03 & 1.00 & 1.10 & 1.00 & 1.10 & 1.04 & 1.06 & 1.05 \\
  \rowcolor{oursrow} & LendFlash & \textbf{5.00} & 3.60 & 6.11 & 3.48 & 3.19 & 4.50 & 5.14 & 6.86 & 3.35 & 2.69 & \textbf{4.83} & 3.59 & 3.26 & 3.93 & 3.95 \\
   & DSpark & 1.00 & 1.21 & 1.07 & 1.23 & 1.17 & 1.09 & 1.35 & 1.24 & 1.00 & 1.17 & 1.12 & 1.27 & 1.33 & 1.18 & 1.18 \\
   & LongSpark & 2.94 & 3.12 & 2.54 & 2.68 & 1.95 & 1.97 & 3.30 & 4.34 & 1.64 & 2.97 & 4.13 & 2.46 & 2.20 & 2.88 & 3.08 \\
  \rowcolor{oursrow} & LendSpark & 4.05 & 3.81 & 6.67 & 3.82 & 3.19 & 5.12 & \textbf{5.62} & 6.86 & \textbf{3.65} & \textbf{3.20} & 4.62 & 3.41 & 3.37 & 4.31 & 4.33 \\
  \rowcolor{oursrow} & LendFly2 & 4.69 & \textbf{4.04} & \textbf{6.92} & \textbf{3.94} & \textbf{3.66} & \textbf{5.17} & \textbf{5.62} & \textbf{7.09} & 3.59 & \textbf{3.20} & 4.34 & \textbf{3.80} & \textbf{3.74} & \textbf{4.39} & \textbf{4.40} \\
  \bottomrule
  \end{tabular}
\end{table*}

\begin{table*}[!ht]
  \caption{Tokens accepted per step on each task of RULER, as \cref{tab:ruler_tasks}, for the targets Qwen3.5-9B and MiniCPM5-15B-A2.5B (columns and bold as there).}
  \label{tab:ruler_tasks_more}
  \centering
  \small
  \setlength{\tabcolsep}{3pt}
  \begin{tabular}{llccccccccccccccc}
  \toprule
   & & \multicolumn{8}{c}{Retrieval} & Tracing & \multicolumn{2}{c}{Aggregation} & \multicolumn{2}{c}{QA} & \multicolumn{2}{c}{Mean} \\
  \cmidrule(lr){3-10}\cmidrule(lr){11-11}\cmidrule(lr){12-13}\cmidrule(lr){14-15}\cmidrule(lr){16-17}
  Len & Drafter & S1 & S2 & S3 & MK1 & MK2 & MK3 & MV & MQ & VT & CWE & FWE & 1 & 2 & All & No MK \\
  \midrule
  \multicolumn{17}{@{}l}{\textit{Qwen3.5-9B}} \\
  32K & DFlash & 1.75 & 2.62 & 2.10 & 2.69 & 2.53 & 1.83 & 3.32 & 3.38 & 1.73 & 2.51 & 2.50 & 1.84 & 2.19 & 2.48 & 2.60 \\
  \rowcolor{oursrow} & LendFlash & \textbf{5.00} & 4.88 & 6.95 & \textbf{5.00} & \textbf{4.95} & 6.32 & \textbf{7.09} & 7.02 & 4.46 & 4.10 & 5.14 & 4.30 & 4.27 & 5.66 & 5.64 \\
   & DSpark & 2.43 & 2.59 & 2.35 & 2.67 & 2.50 & 2.06 & 3.58 & 3.68 & 1.92 & 2.76 & 2.99 & 1.91 & 2.25 & 2.74 & 2.88 \\
   & LongSpark & 3.03 & 3.16 & 2.62 & 3.07 & 3.12 & 2.93 & 3.95 & 4.41 & 1.91 & 3.84 & 5.16 & 2.76 & 2.81 & 3.40 & 3.49 \\
  \rowcolor{oursrow} & LendSpark & \textbf{5.00} & 5.01 & 7.09 & \textbf{5.00} & \textbf{4.95} & \textbf{7.05} & 6.96 & \textbf{7.25} & \textbf{5.30} & 4.28 & \textbf{5.44} & 4.36 & 4.11 & \textbf{5.88} & \textbf{5.83} \\
  \rowcolor{oursrow} & LendFly2 & \textbf{5.00} & \textbf{5.10} & \textbf{7.21} & \textbf{5.00} & \textbf{4.95} & 6.52 & 6.63 & 6.90 & 4.95 & \textbf{4.38} & 5.09 & \textbf{4.43} & \textbf{4.39} & 5.75 & 5.73 \\
  \addlinespace[2pt]
  64K & DFlash & 1.12 & 1.54 & 1.26 & 1.80 & 2.07 & 1.22 & 2.12 & 1.96 & 1.06 & 1.55 & 1.47 & 1.53 & 1.56 & 1.56 & 1.59 \\
  \rowcolor{oursrow} & LendFlash & \textbf{5.00} & 4.16 & 6.87 & 4.95 & 4.95 & 6.51 & \textbf{7.08} & 7.07 & 4.23 & 4.08 & 5.12 & 4.01 & 4.20 & 5.56 & 5.50 \\
   & DSpark & 1.13 & 1.56 & 1.29 & 1.52 & 1.88 & 1.48 & 2.20 & 1.87 & 1.06 & 1.51 & 1.76 & 1.59 & 1.64 & 1.60 & 1.61 \\
   & LongSpark & 3.11 & 2.95 & 2.69 & 3.12 & 3.11 & 2.91 & 3.95 & 4.40 & 1.89 & 3.73 & 5.07 & 2.53 & 2.73 & 3.36 & 3.45 \\
  \rowcolor{oursrow} & LendSpark & \textbf{5.00} & \textbf{4.32} & 7.06 & 5.00 & \textbf{5.00} & \textbf{6.98} & 6.76 & \textbf{7.33} & \textbf{5.12} & 4.18 & \textbf{5.59} & \textbf{4.47} & 4.09 & \textbf{5.76} & \textbf{5.69} \\
  \rowcolor{oursrow} & LendFly2 & \textbf{5.00} & 4.09 & \textbf{7.14} & \textbf{5.05} & \textbf{5.00} & 6.70 & 6.60 & 7.14 & 4.82 & \textbf{4.27} & 5.09 & 4.36 & \textbf{4.25} & 5.66 & 5.60 \\
  \addlinespace[2pt]
  128K & DFlash & 1.00 & 1.10 & 1.03 & 1.04 & 1.32 & 1.14 & 1.38 & 1.06 & 1.00 & 1.06 & 1.03 & 1.24 & 1.26 & 1.11 & 1.10 \\
  \rowcolor{oursrow} & LendFlash & \textbf{5.00} & 4.42 & 6.84 & 4.95 & \textbf{5.00} & 6.41 & \textbf{7.08} & 7.11 & 4.07 & 4.28 & 4.93 & 3.82 & 4.24 & 5.55 & 5.50 \\
   & DSpark & 1.00 & 1.16 & 1.07 & 1.10 & 1.20 & 1.18 & 1.40 & 1.21 & 1.00 & 1.35 & 1.08 & 1.22 & 1.23 & 1.20 & 1.21 \\
   & LongSpark & 3.12 & 3.10 & 2.64 & 2.99 & 2.99 & 2.86 & 3.99 & 4.41 & 1.89 & 3.91 & 4.85 & 2.49 & 2.49 & 3.37 & 3.48 \\
  \rowcolor{oursrow} & LendSpark & \textbf{5.00} & \textbf{4.72} & 7.06 & \textbf{5.00} & \textbf{5.00} & \textbf{6.79} & 6.89 & \textbf{7.27} & \textbf{4.76} & 4.41 & \textbf{5.17} & 3.91 & 3.89 & \textbf{5.72} & \textbf{5.67} \\
  \rowcolor{oursrow} & LendFly2 & \textbf{5.00} & 4.59 & \textbf{7.12} & \textbf{5.00} & \textbf{5.00} & 6.41 & 6.78 & 7.24 & 4.37 & \textbf{4.54} & 5.01 & \textbf{4.10} & \textbf{4.30} & 5.69 & 5.66 \\
  \addlinespace[2pt]
  1M & DFlash & 1.00 & 1.18 & 1.08 & 1.21 & 1.30 & 1.13 & 1.27 & 1.17 & 1.00 & 1.27 & 1.05 & 1.22 & 1.50 & 1.19 & 1.18 \\
  \rowcolor{oursrow} & LendFlash & \textbf{5.00} & 3.78 & 6.91 & 3.71 & 3.75 & 4.95 & 6.10 & 6.92 & 3.19 & 3.76 & 4.74 & 4.00 & 3.47 & 4.47 & 4.61 \\
   & DSpark & 1.00 & 1.29 & 1.07 & 1.32 & 1.21 & 1.25 & 1.44 & 1.23 & 1.00 & 1.51 & 1.03 & 1.26 & 1.18 & 1.28 & 1.28 \\
   & LongSpark & 3.00 & 3.05 & 2.69 & 2.89 & 2.21 & 2.33 & 3.57 & 4.10 & 1.62 & 3.82 & 4.67 & 2.44 & 1.94 & 3.14 & 3.33 \\
  \rowcolor{oursrow} & LendSpark & \textbf{5.00} & 3.99 & \textbf{7.18} & 4.09 & \textbf{3.95} & 4.82 & 5.95 & 7.05 & \textbf{3.33} & 4.02 & \textbf{4.97} & \textbf{4.40} & 3.30 & 4.69 & 4.81 \\
  \rowcolor{oursrow} & LendFly2 & \textbf{5.00} & \textbf{4.14} & \textbf{7.18} & \textbf{4.14} & \textbf{3.95} & \textbf{5.62} & \textbf{6.27} & \textbf{7.10} & \textbf{3.33} & \textbf{4.07} & 4.82 & 4.19 & \textbf{4.12} & \textbf{4.81} & \textbf{4.90} \\
  \midrule
  \multicolumn{17}{@{}l}{\textit{MiniCPM5-15B-A2.5B}} \\
  32K & DSpark & 1.24 & 1.58 & 1.25 & 1.56 & 1.61 & 1.50 & 1.61 & 1.57 & 1.22 & 1.65 & 1.31 & 1.39 & 1.77 & 1.52 & 1.51 \\
  \rowcolor{oursrow} & LendSpark & \textbf{6.00} & \textbf{3.94} & \textbf{6.07} & \textbf{3.45} & \textbf{5.17} & \textbf{6.07} & \textbf{4.63} & \textbf{5.56} & \textbf{3.19} & \textbf{3.47} & \textbf{4.09} & \textbf{3.88} & \textbf{3.91} & \textbf{4.38} & \textbf{4.41} \\
  \addlinespace[2pt]
  64K & DSpark & 1.00 & 1.08 & 1.01 & 1.09 & 1.04 & 1.19 & 1.08 & 1.12 & 1.00 & 1.47 & 1.14 & 1.16 & 1.20 & 1.12 & 1.12 \\
  \rowcolor{oursrow} & LendSpark & \textbf{6.00} & \textbf{3.80} & \textbf{5.80} & \textbf{3.58} & \textbf{4.62} & \textbf{5.51} & \textbf{4.31} & \textbf{5.60} & \textbf{3.17} & \textbf{4.12} & \textbf{4.03} & \textbf{3.35} & \textbf{3.83} & \textbf{4.33} & \textbf{4.36} \\
  \addlinespace[2pt]
  128K & DSpark & 1.00 & 1.06 & 1.01 & 1.06 & 1.01 & 1.10 & 1.09 & 1.20 & 1.00 & 1.40 & 1.14 & 1.15 & 1.15 & 1.12 & 1.13 \\
  \rowcolor{oursrow} & LendSpark & \textbf{6.00} & \textbf{3.45} & \textbf{4.76} & \textbf{3.42} & \textbf{3.12} & \textbf{4.57} & \textbf{3.64} & \textbf{5.29} & \textbf{2.68} & \textbf{3.94} & \textbf{3.72} & \textbf{3.24} & \textbf{3.38} & \textbf{3.88} & \textbf{3.91} \\
  \addlinespace[2pt]
  1M & DSpark & 1.00 & 1.05 & 1.03 & 1.05 & 1.01 & 1.05 & 1.10 & 1.12 & 1.03 & 1.00 & 1.09 & 1.10 & 1.11 & 1.07 & 1.07 \\
  \rowcolor{oursrow} & LendSpark & \textbf{2.97} & \textbf{2.46} & \textbf{3.22} & \textbf{2.66} & \textbf{1.70} & \textbf{2.41} & \textbf{3.66} & \textbf{3.46} & \textbf{2.84} & \textbf{3.37} & \textbf{3.20} & \textbf{2.58} & \textbf{3.11} & \textbf{3.15} & \textbf{3.30} \\
  \bottomrule
  \end{tabular}
\end{table*}

\begin{table*}[!ht]
  \caption{Tokens accepted per step on AgentLongBench (ALB) by question type, for the drafters and inputs of \cref{tab:long_full} (50 questions per length, taken in turn from the question types of the knowledge-intensive setting with concise and with verbose tool responses, so 6 or 7 per type), pooled over the steps of the type's questions. Tool output: count frequency, find duplicates, find target offsets; environment feedback: count correctness, count frequency, find the round with the largest value, weighted summation; final: intersection. All: the cell of \cref{tab:long_full}. Bold: the best drafter of the target at each length.}
  \label{tab:alb_tasks}
  \centering
  \small
  \setlength{\tabcolsep}{4.5pt}
  \begin{tabular}{llccccccccc}
  \toprule
   & & \multicolumn{3}{c}{Tool output} & \multicolumn{4}{c}{Environment feedback} & Final & \\
  \cmidrule(lr){3-5}\cmidrule(lr){6-9}\cmidrule(lr){10-10}
  Len & Drafter & Freq. & Dup. & Offs. & Corr. & Freq. & Round & Sum & Inter. & All \\
  \midrule
  \multicolumn{11}{@{}l}{\textit{Qwen3.5-4B}} \\
  32K & DFlash & 2.10 & 2.29 & 2.33 & 2.16 & 2.65 & 2.70 & 2.68 & 2.33 & 2.38 \\
  \rowcolor{oursrow} & LendFlash & 5.49 & 5.77 & 5.77 & 4.75 & 5.60 & 5.32 & 5.67 & 5.00 & 5.41 \\
   & DSpark & 2.48 & 2.84 & 2.85 & 3.21 & 3.87 & 3.82 & 4.06 & 3.10 & 3.09 \\
   & LongSpark & 2.55 & 3.02 & 2.64 & 4.39 & 4.99 & 4.62 & 4.47 & 3.44 & 3.32 \\
  \rowcolor{oursrow} & LendSpark & 5.94 & \textbf{6.26} & 6.13 & 5.41 & 6.13 & 5.75 & 6.12 & 5.60 & 5.90 \\
  \rowcolor{oursrow} & LendFly2 & \textbf{6.01} & 6.25 & \textbf{6.19} & \textbf{5.47} & \textbf{6.24} & \textbf{5.76} & \textbf{6.33} & \textbf{5.62} & \textbf{5.94} \\
  \addlinespace[2pt]
  64K & DFlash & 1.57 & 1.55 & 1.62 & 1.45 & 1.42 & 1.43 & 1.53 & 1.51 & 1.54 \\
  \rowcolor{oursrow} & LendFlash & 5.66 & 5.64 & 5.64 & 4.83 & 6.42 & 4.90 & 5.77 & 5.53 & 5.57 \\
   & DSpark & 1.85 & 1.84 & 1.99 & 1.89 & 2.00 & 2.03 & 2.06 & 2.03 & 1.96 \\
   & LongSpark & 2.55 & 2.55 & 2.78 & 4.55 & 5.62 & 4.41 & 4.39 & 3.74 & 3.18 \\
  \rowcolor{oursrow} & LendSpark & 6.09 & 5.99 & 6.04 & 5.44 & 6.65 & 5.36 & 6.25 & 5.94 & 5.98 \\
  \rowcolor{oursrow} & LendFly2 & \textbf{6.19} & \textbf{6.06} & \textbf{6.12} & \textbf{5.51} & \textbf{6.92} & \textbf{5.48} & \textbf{6.32} & \textbf{6.10} & \textbf{6.09} \\
  \addlinespace[2pt]
  128K & DFlash & 1.24 & 1.23 & 1.20 & 1.09 & 1.11 & 1.07 & 1.10 & 1.20 & 1.18 \\
  \rowcolor{oursrow} & LendFlash & 5.66 & 5.54 & 5.56 & 5.13 & 6.72 & 5.61 & 5.07 & 5.39 & 5.58 \\
   & DSpark & 1.69 & 1.71 & 1.61 & 1.13 & 1.16 & 1.15 & 1.18 & 1.42 & 1.46 \\
   & LongSpark & 2.53 & 2.50 & 2.79 & 4.41 & 5.71 & 4.42 & 4.16 & 3.00 & 3.02 \\
  \rowcolor{oursrow} & LendSpark & 6.10 & 5.90 & 6.01 & 5.40 & 7.03 & 6.07 & 5.48 & 5.85 & 5.99 \\
  \rowcolor{oursrow} & LendFly2 & \textbf{6.17} & \textbf{6.00} & \textbf{6.03} & \textbf{5.54} & \textbf{7.04} & \textbf{6.13} & \textbf{5.62} & \textbf{5.89} & \textbf{6.05} \\
  \midrule
  \multicolumn{11}{@{}l}{\textit{Qwen3.5-9B}} \\
  32K & DFlash & 2.20 & 2.20 & 2.10 & 2.61 & 3.30 & 2.92 & 3.48 & 2.35 & 2.47 \\
  \rowcolor{oursrow} & LendFlash & 4.49 & 5.71 & 4.88 & 4.77 & 5.45 & 4.86 & 6.00 & 5.24 & 5.22 \\
   & DSpark & 2.32 & 2.24 & 2.31 & 3.37 & 4.28 & 3.74 & 4.35 & 2.66 & 2.79 \\
   & LongSpark & 2.92 & 2.66 & 2.77 & 4.49 & 5.40 & 4.34 & 4.85 & 3.29 & 3.37 \\
  \rowcolor{oursrow} & LendSpark & 4.99 & \textbf{6.21} & \textbf{5.33} & 5.27 & 6.04 & 5.20 & 6.43 & 5.63 & 5.65 \\
  \rowcolor{oursrow} & LendFly2 & \textbf{5.11} & 6.13 & \textbf{5.33} & \textbf{5.60} & \textbf{6.19} & \textbf{5.34} & \textbf{6.46} & \textbf{5.66} & \textbf{5.70} \\
  \addlinespace[2pt]
  64K & DFlash & 1.70 & 1.66 & 1.70 & 1.38 & 1.35 & 1.44 & 1.55 & 1.37 & 1.54 \\
  \rowcolor{oursrow} & LendFlash & 6.00 & 5.65 & 5.66 & 4.52 & 6.15 & 5.57 & 5.91 & 5.62 & 5.70 \\
   & DSpark & 1.74 & 1.74 & 1.78 & 2.03 & 2.37 & 2.56 & 2.47 & 1.96 & 1.92 \\
   & LongSpark & 2.61 & 2.66 & 2.68 & 4.37 & 5.94 & 5.02 & 4.74 & 3.91 & 3.24 \\
  \rowcolor{oursrow} & LendSpark & \textbf{6.39} & \textbf{6.13} & \textbf{6.14} & 5.22 & 6.55 & 6.03 & 6.34 & \textbf{6.05} & \textbf{6.15} \\
  \rowcolor{oursrow} & LendFly2 & 6.15 & 5.91 & 5.96 & \textbf{5.30} & \textbf{6.66} & \textbf{6.23} & \textbf{6.41} & 6.03 & 6.06 \\
  \addlinespace[2pt]
  128K & DFlash & 1.44 & 1.42 & 1.35 & 1.04 & 1.02 & 1.05 & 1.03 & 1.20 & 1.26 \\
  \rowcolor{oursrow} & LendFlash & 5.84 & 5.67 & 5.44 & 4.68 & 6.28 & 6.08 & 5.63 & 5.92 & 5.76 \\
   & DSpark & 1.64 & 1.66 & 1.57 & 1.24 & 1.20 & 1.23 & 1.25 & 1.36 & 1.46 \\
   & LongSpark & 2.62 & 2.63 & 2.77 & 4.40 & 6.01 & 4.95 & 4.83 & 3.49 & 3.16 \\
  \rowcolor{oursrow} & LendSpark & \textbf{6.33} & \textbf{6.17} & \textbf{5.95} & 5.17 & 6.58 & 6.37 & \textbf{6.06} & \textbf{6.34} & \textbf{6.21} \\
  \rowcolor{oursrow} & LendFly2 & 6.04 & 5.88 & 5.74 & \textbf{5.27} & \textbf{6.71} & \textbf{6.52} & 5.99 & 6.20 & 6.04 \\
  \midrule
  \multicolumn{11}{@{}l}{\textit{MiniCPM5-15B-A2.5B}} \\
  32K & DSpark & 1.41 & 1.20 & 1.43 & 1.65 & 1.45 & 1.51 & 1.84 & 1.45 & 1.55 \\
  \rowcolor{oursrow} & LendSpark & \textbf{2.73} & \textbf{3.50} & \textbf{4.36} & \textbf{4.09} & \textbf{5.46} & \textbf{5.17} & \textbf{5.79} & \textbf{2.84} & \textbf{4.61} \\
  \addlinespace[2pt]
  64K & DSpark & 1.06 & 1.06 & 1.48 & 1.08 & 1.05 & 1.03 & 1.04 & 1.04 & 1.14 \\
  \rowcolor{oursrow} & LendSpark & \textbf{2.56} & \textbf{3.29} & \textbf{5.04} & \textbf{4.49} & \textbf{5.70} & \textbf{5.10} & \textbf{5.32} & \textbf{4.61} & \textbf{4.93} \\
  \addlinespace[2pt]
  128K & DSpark & 1.06 & 1.08 & 1.04 & 1.06 & 1.07 & 1.02 & 1.04 & 1.01 & 1.04 \\
  \rowcolor{oursrow} & LendSpark & \textbf{3.99} & \textbf{3.36} & \textbf{3.38} & \textbf{3.57} & \textbf{5.48} & \textbf{4.98} & \textbf{4.53} & \textbf{4.51} & \textbf{4.46} \\
  \bottomrule
  \end{tabular}
\end{table*}

\clearpage
\section{More Results on Speed}
\label{app:speed}

\subsection{One Request at a Time}
\label{app:speed_one}

\paragraph{Decoding speed.}
\Cref{tab:speed_general,tab:speed_long} give the decoding speedup on every set.
On the general-purpose sets, LendSpark and DSpark are within 0.07$\times$ of each other in every column on Qwen3.5.
On the long inputs, a \method drafter is the fastest drafter in every column on all three targets.
On Qwen3.5-4B, LendSpark averages 3.28$\times$, LongSpark 2.17$\times$ and DSpark 1.20$\times$, and DSpark is slower than the target alone on seven of the eight sets of at least 113K tokens.

\begin{table*}[!ht]
  \caption{Speedup in decoding on the general-purpose benchmarks of \cref{tab:general} against the target alone, measured in SGLang with greedy decoding and a single request open on one H100 GPU. Bold: best drafter of the target.}
  \label{tab:speed_general}
  \centering
  \small
  \setlength{\tabcolsep}{3pt}
  \begin{tabular}{lcccccccccc}
  \toprule
   & \multicolumn{3}{c}{Math} & \multicolumn{3}{c}{Code} & \multicolumn{3}{c}{Chat} & Overall \\
  \cmidrule(lr){2-4} \cmidrule(lr){5-7} \cmidrule(lr){8-10} \cmidrule(lr){11-11}
  Drafter & GSM8K & MATH & AIME25 & MBPP & HumanEval & LCB & MT-Bench & Alpaca & Arena-Hard & Avg. \\
  \midrule
  \multicolumn{11}{@{}l}{\textit{Qwen3.5-4B}} \\
  \quad DFlash & 3.80 & 3.57 & 3.18 & 2.90 & 3.35 & 2.53 & 2.09 & 1.90 & 2.00 & 2.81 \\
  \rowcolor{oursrow}\quad LendFlash & 3.73 & 3.53 & 3.15 & 2.91 & 3.33 & 2.50 & 2.10 & 1.92 & 2.00 & 2.80 \\
  \quad DSpark & \textbf{3.84} & \textbf{3.62} & 3.23 & 3.02 & 3.40 & 2.62 & 2.14 & 1.94 & 1.97 & 2.86 \\
  \quad LongSpark & 3.49 & 3.30 & 2.95 & 2.83 & 3.06 & 2.36 & 1.98 & 1.82 & 1.78 & 2.62 \\
  \rowcolor{oursrow}\quad LendSpark & 3.79 & 3.61 & \textbf{3.24} & \textbf{3.05} & \textbf{3.43} & \textbf{2.63} & \textbf{2.16} & \textbf{1.99} & \textbf{2.01} & \textbf{2.88} \\
  \rowcolor{oursrow}\quad LendFly2 & 2.76 & 2.63 & 2.38 & 2.26 & 2.51 & 1.94 & 1.60 & 1.48 & 1.51 & 2.12 \\
  \midrule
  \multicolumn{11}{@{}l}{\textit{Qwen3.5-9B}} \\
  \quad DFlash & 4.19 & 3.92 & 3.40 & 3.25 & 3.69 & 2.65 & 2.29 & 2.11 & 2.10 & 3.07 \\
  \rowcolor{oursrow}\quad LendFlash & 4.12 & 3.89 & 3.39 & 3.25 & 3.68 & 2.64 & 2.33 & 2.14 & 2.13 & 3.06 \\
  \quad DSpark & \textbf{4.33} & \textbf{4.08} & \textbf{3.59} & \textbf{3.48} & \textbf{3.87} & \textbf{2.83} & 2.44 & 2.25 & 2.18 & \textbf{3.23} \\
  \quad LongSpark & 4.01 & 3.78 & 3.33 & 3.26 & 3.53 & 2.59 & 2.27 & 2.10 & 1.97 & 2.98 \\
  \rowcolor{oursrow}\quad LendSpark & 4.26 & 4.03 & 3.57 & 3.46 & 3.81 & 2.80 & \textbf{2.45} & \textbf{2.26} & \textbf{2.19} & 3.20 \\
  \rowcolor{oursrow}\quad LendFly2 & 2.95 & 2.82 & 2.50 & 2.45 & 2.69 & 1.98 & 1.75 & 1.62 & 1.56 & 2.26 \\
  \midrule
  \multicolumn{11}{@{}l}{\textit{MiniCPM5-15B-A2.5B}} \\
  \quad DSpark & \textbf{2.26} & \textbf{2.25} & \textbf{2.04} & \textbf{2.24} & \textbf{2.40} & \textbf{1.78} & \textbf{1.42} & \textbf{1.48} & \textbf{1.40} & \textbf{1.92} \\
  \rowcolor{oursrow}\quad LendSpark & 2.16 & 2.14 & 1.93 & 2.12 & 2.26 & 1.69 & 1.33 & 1.39 & 1.29 & 1.81 \\
  \bottomrule
  \end{tabular}
\end{table*}

\begin{table*}[!ht]
  \caption{Speedup in decoding for the long inputs of \cref{tab:long} against the target alone, measured as in \cref{tab:speed_general}. RULER at 1M tokens on 39 of its questions, three per task. Avg.: mean of all columns. \textsuperscript{\dag}: LSWE and RULER at 1M on two H100 GPUs with tensor parallelism (the target alone too), since one GPU does not hold the caches of both Qwen3.5-9B and the drafter; with Qwen3.5-4B, it does. LSpec, CSpan, LSWE, ALB, SWE and MemAgent as in \cref{tab:long}.}
  \label{tab:speed_long}
  \centering
  \small
  \newcommand{\nd}{\setbox0\hbox{0.00}\hbox to\wd0{\hss--\hss}}
  \setlength{\tabcolsep}{1.5pt}
  \begin{tabular}{lccccccccccccccccccccc}
  \toprule
   & \multicolumn{1}{c}{LSpec} & \multicolumn{1}{c}{CSpan} & \multicolumn{4}{c}{LSWE} & \multicolumn{3}{c}{ALB} & \multicolumn{3}{c}{SWE} & \multicolumn{4}{c}{RULER} & \multicolumn{4}{c}{MemAgent} & Avg. \\
  \cmidrule(lr){4-7} \cmidrule(lr){8-10} \cmidrule(lr){11-13} \cmidrule(lr){14-17} \cmidrule(lr){18-21}
  Drafter & 32K & 64K & 32K & 64K & 128K & 1M & 32K & 64K & 128K & 32K & 64K & 128K & 32K & 64K & 128K & 1M & 28K & 57K & 113K & 910K &  \\
  \midrule
  \multicolumn{22}{@{}l}{\textit{Qwen3.5-4B}} \\
  \hspace{0.5em}DFlash & 1.39 & 0.98 & 1.49 & 0.90 & 0.73 & 0.74 & 1.62 & 1.06 & 0.78 & 1.63 & 0.97 & 0.77 & 1.39 & 0.79 & 0.71 & 0.68 & 1.57 & 1.08 & 0.77 & 0.79 & 1.04 \\
  \rowcolor{oursrow}\hspace{0.5em}LendFlash & 2.20 & 3.38 & 2.67 & 2.66 & 2.78 & 3.08 & 3.63 & 3.77 & 3.93 & 3.37 & \textbf{3.57} & 3.65 & 3.55 & 3.55 & 3.56 & 3.24 & 2.58 & 2.74 & 2.79 & 3.00 & 3.19 \\
  \hspace{0.5em}DSpark & 1.58 & 1.18 & 1.64 & 1.00 & 0.80 & 0.85 & 1.90 & 1.28 & 0.92 & 1.78 & 1.16 & 0.80 & 1.52 & 0.93 & 0.75 & 0.74 & 1.85 & 1.37 & 0.94 & 1.02 & 1.20 \\
  \hspace{0.5em}LongSpark & 1.88 & 2.44 & 1.96 & 1.93 & 2.05 & 2.52 & 1.99 & 2.01 & 1.92 & 2.34 & 2.51 & 2.48 & 1.85 & 1.92 & 1.97 & 2.31 & 2.09 & 2.25 & 2.24 & 2.83 & 2.17 \\
  \rowcolor{oursrow}\hspace{0.5em}LendSpark & \textbf{2.24} & \textbf{3.44} & \textbf{2.72} & \textbf{2.72} & \textbf{2.86} & \textbf{3.34} & \textbf{3.67} & \textbf{3.83} & \textbf{4.00} & \textbf{3.39} & 3.52 & \textbf{3.73} & \textbf{3.60} & \textbf{3.59} & \textbf{3.64} & \textbf{3.46} & \textbf{2.70} & \textbf{2.89} & \textbf{2.97} & \textbf{3.38} & \textbf{3.28} \\
  \rowcolor{oursrow}\hspace{0.5em}LendFly2 & 1.67 & 2.64 & 2.03 & 2.05 & 2.25 & 2.93 & 2.77 & 2.88 & 3.07 & 2.60 & 2.75 & 2.89 & 2.64 & 2.68 & 2.79 & 3.09 & 2.07 & 2.21 & 2.26 & 2.98 & 2.56 \\
  \midrule
  \multicolumn{22}{@{}l}{\textit{Qwen3.5-9B}} \\
  \hspace{0.5em}DFlash\textsuperscript{\dag} & 1.66 & 1.23 & 1.67 & 1.08 & 0.84 & 0.84 & 1.70 & 1.16 & 0.90 & 1.98 & 1.22 & 0.85 & 1.73 & 1.11 & 0.79 & 0.78 & 1.96 & 1.35 & 0.94 & 1.01 & 1.24 \\
  \rowcolor{oursrow}\hspace{0.5em}LendFlash & 2.40 & 3.36 & 2.64 & 2.71 & 2.60 & 3.12 & 3.76 & 3.98 & 4.14 & 3.81 & \textbf{3.51} & 3.46 & 3.91 & 3.97 & 4.01 & 3.79 & 2.83 & 2.87 & 2.97 & 3.37 & 3.36 \\
  \hspace{0.5em}DSpark\textsuperscript{\dag} & 1.77 & 1.32 & 1.69 & 1.09 & 0.87 & 0.92 & 1.75 & 1.29 & 1.00 & 1.70 & 1.06 & 0.86 & 1.82 & 1.09 & 0.82 & 0.83 & 2.09 & 1.47 & 1.05 & 1.08 & 1.28 \\
  \hspace{0.5em}LongSpark & 2.11 & 2.68 & 2.08 & 2.09 & 2.16 & 2.63 & 2.02 & 2.04 & 2.22 & 2.64 & 2.54 & 2.65 & 2.14 & 2.17 & 2.24 & 2.57 & 2.42 & 2.40 & 2.44 & 3.06 & 2.37 \\
  \rowcolor{oursrow}\hspace{0.5em}LendSpark & \textbf{2.47} & \textbf{3.50} & \textbf{2.73} & \textbf{2.82} & \textbf{2.71} & \textbf{3.35} & \textbf{3.88} & \textbf{4.07} & \textbf{4.31} & \textbf{3.82} & 3.49 & \textbf{3.59} & \textbf{3.93} & \textbf{3.98} & \textbf{4.02} & \textbf{3.84} & \textbf{3.01} & \textbf{3.03} & \textbf{3.11} & \textbf{3.60} & \textbf{3.46} \\
  \rowcolor{oursrow}\hspace{0.5em}LendFly2 & 1.75 & 2.52 & 1.96 & 2.03 & 2.01 & 2.78 & 2.69 & 2.90 & 3.05 & 2.62 & 2.53 & 2.56 & 2.69 & 2.72 & 2.87 & 3.28 & 2.18 & 2.14 & 2.29 & 3.06 & 2.53 \\
  \midrule
  \multicolumn{22}{@{}l}{\textit{MiniCPM5-15B-A2.5B}} \\
  \hspace{0.5em}DSpark & 0.99 & 0.73 & 0.99 & 0.64 & 0.59 & 0.76 & 0.90 & 0.55 & 0.56 & 1.01 & 0.65 & 0.59 & 0.83 & 0.59 & 0.61 & 0.77 & 1.03 & 0.67 & 0.63 & 0.83 & 0.75 \\
  \rowcolor{oursrow}\hspace{0.5em}LendSpark & \textbf{1.70} & \textbf{2.22} & \textbf{1.62} & \textbf{1.67} & \textbf{1.71} & \textbf{2.43} & \textbf{2.14} & \textbf{2.18} & \textbf{2.29} & \textbf{1.63} & \textbf{1.65} & \textbf{1.82} & \textbf{1.98} & \textbf{2.05} & \textbf{2.06} & \textbf{2.49} & \textbf{1.83} & \textbf{2.01} & \textbf{2.00} & \textbf{2.93} & \textbf{2.02} \\
  \bottomrule
  \end{tabular}
\end{table*}

\paragraph{Time of a round.}
\Cref{tab:round_cost} splits a decoding round of Qwen3.5-4B into its parts.
The verification pass takes about the same time with every drafter, 5.0--5.1\,ms at 4K tokens and 16.5--16.6\,ms at 1M, and the rest of a round 0.10--0.21\,ms, so the drafters differ mainly in their own pass.
From 4K to 1M tokens, this pass goes from 1.89 to 1.97\,ms for LendSpark with selection and from 1.63 to 8.66\,ms for DSpark.
The draft pass of LendFly2 is longer, 4.49 to 4.60\,ms, since Hidden Correction computes the output distribution once per block position.

\begin{table*}[!ht]
  \caption{Time of a decoding round on RULER (Qwen3.5-4B in SGLang on one H100 GPU, a single request open). Draft and Verification: the passes of the drafter and of the target. Direct: the far read over all positions; selection: over 1,024 selected ones (\textsuperscript{\dag}direct at 4K). Tokens per step: as the server counts them, on 39 questions at 1M. Time per token: from runs without the timer of the passes. Last row: scoring is part of the verification pass, block pick and far read of the draft pass; the share counts scoring and block pick. Bold: best drafter.}
  \label{tab:round_cost}
  \centering
  \small
  \setlength{\tabcolsep}{3.2pt}
  \begin{tabular}{lcccccccccccccccc}
  \toprule
   & \multicolumn{4}{c}{Draft (ms)} & \multicolumn{4}{c}{Verification (ms)} & \multicolumn{4}{c}{Tokens per step} & \multicolumn{4}{c}{Time per token (ms)} \\
  \cmidrule(lr){2-5} \cmidrule(lr){6-9} \cmidrule(lr){10-13} \cmidrule(lr){14-17}
  Drafter & 4K & 32K & 128K & 1M & 4K & 32K & 128K & 1M & 4K & 32K & 128K & 1M & 4K & 32K & 128K & 1M \\
  \midrule
  Target alone &  &  &  &  &  &  &  &  & 1 & 1 & 1 & 1 & 4.24 & 4.57 & 5.66 & 15.80 \\
  DFlash & 1.16 & 1.31 & 1.97 & 8.21 & 5.05 & 5.38 & 6.44 & 16.48 & 5.09 & 2.05 & 1.06 & 1.07 & \textbf{1.17} & 3.28 & 8.01 & 23.30 \\
  \rowcolor{oursrow}LendFlash (selection)\textsuperscript{\dag} & 1.43 & 1.49 & 1.50 & 1.53 & 5.06 & 5.46 & 6.56 & 16.64 & 5.28 & 5.25 & 4.97 & 3.72 & 1.18 & 1.29 & 1.59 & 4.88 \\
  DSpark & 1.63 & 1.78 & 2.44 & 8.66 & 5.01 & 5.36 & 6.42 & 16.49 & 5.23 & 2.39 & 1.18 & 1.18 & 1.23 & 3.01 & 7.58 & 21.37 \\
  LongSpark & 2.27 & 2.31 & 2.33 & 2.26 & 5.01 & 5.39 & 6.49 & 16.57 & 3.28 & 3.12 & 3.05 & 2.75 & 2.24 & 2.47 & 2.88 & 6.85 \\
  \rowcolor{oursrow}LendSpark (direct) & 1.86 & 1.96 & 2.15 & 3.69 & 5.05 & 5.45 & 6.55 & 16.57 & 5.59 & \textbf{5.65} & 5.37 & 3.83 & 1.19 & \textbf{1.25} & \textbf{1.55} & 5.27 \\
  \rowcolor{oursrow}LendSpark (selection) & 1.89 & 1.92 & 1.94 & 1.97 & 5.05 & 5.42 & 6.52 & 16.61 & 5.59 & 5.64 & 5.31 & 4.06 & 1.20 & 1.27 & 1.56 & \textbf{4.56} \\
  \rowcolor{oursrow}LendFly2 (selection)\textsuperscript{\dag} & 4.49 & 4.56 & 4.58 & 4.60 & 5.00 & 5.40 & 6.50 & 16.60 & \textbf{5.60} & \textbf{5.65} & \textbf{5.38} & \textbf{4.14} & 1.67 & 1.73 & 2.03 & 5.12 \\
  \midrule
   & \multicolumn{4}{c}{Scoring (ms)} & \multicolumn{4}{c}{Block pick (ms)} & \multicolumn{4}{c}{Far read (ms)} & \multicolumn{4}{c}{Selection (\% of round)} \\
  \cmidrule(lr){2-5} \cmidrule(lr){6-9} \cmidrule(lr){10-13} \cmidrule(lr){14-17}
  LendSpark (selection) & 0.001 & 0.001 & 0.012 & 0.084 & 0.04 & 0.04 & 0.06 & 0.12 & 0.08 & 0.08 & 0.08 & 0.08 & 0.6 & 0.6 & 0.8 & 1.1 \\
  \bottomrule
  \end{tabular}
\end{table*}

\paragraph{Outputs of 4,096 tokens.}
The outputs behind \cref{tab:speed_long} are often short, at most 128 tokens on RULER.
\Cref{tab:speed_4096} measures the speed on long outputs, where every request generates 4,096 tokens.
LendSpark then decodes 3.39--3.83$\times$ as fast as the target alone from 32K to 128K tokens and 4.43$\times$ at 1M, while DSpark falls from 2.11$\times$ at 32K to 0.70$\times$ at 1M.
At 1M tokens the prefill takes about 94\,s, most of a request, and with it counted, the speedup of LendSpark is 1.42$\times$ over 4,096 output tokens and 1.76$\times$ over 8,192.

\begin{table*}[!ht]
  \caption{Speed when every request generates 4,096 tokens, with the end-of-sequence token ignored (Qwen3.5-4B in SGLang on one H100 GPU, greedy decoding). Each length pools one stream of requests, mixed from the sets that ask for long answers: LSpec, LSWE, SWE and ALB at 32K; CSpan, LSWE, SWE and ALB at 64K; LSWE, SWE and ALB at 128K; LSWE at 1M (names as in \cref{tab:long}). Tokens per step: as the servers count them. Decoding leaves out the time to the first token and end to end includes it, both with a single request open; throughput: with four requests open, as in \cref{tab:conc_long}. Speedup: ratio to the target alone. 1M: the first 4,096 of 8,192 tokens (\textsuperscript{\dag}over all 8,192), after a prefill of 94\,s; over all 8,192 tokens, LendSpark is 1.76$\times$ as fast end to end. Bold: best drafter.}
  \label{tab:speed_4096}
  \centering
  \small
  \setlength{\tabcolsep}{3.6pt}
  \begin{tabular}{lccccccccccccccc}
  \toprule
   & \multicolumn{4}{c}{Tokens per step} & \multicolumn{4}{c}{Decoding (tok/s)} & \multicolumn{4}{c}{End to end (tok/s)} & \multicolumn{3}{c}{Throughput (tok/s)} \\
  \cmidrule(lr){2-5} \cmidrule(lr){6-9} \cmidrule(lr){10-13} \cmidrule(lr){14-16}
  Drafter & 32K & 64K & 128K & 1M & 32K & 64K & 128K & 1M & 32K & 64K & 128K & 1M & 32K & 64K & 128K \\
  \midrule
  Target alone & 1 & 1 & 1 & 1 & 219 & 203 & 177 & 71 & 212 & 189 & 153 & 27 & 620 & 462 & 295 \\
  DSpark & 3.34 & 2.03 & 1.30 & 1.12\textsuperscript{\dag} & 461 & 259 & 145 & 50 & 431 & 237 & 128 & 23 & 1140 & 531 & 240 \\
  \hspace{0.5em}speedup &  &  &  &  & 2.11 & 1.28 & 0.82 & 0.70 & 2.03 & 1.25 & 0.84 & 0.86 & 1.84 & 1.15 & 0.81 \\
  \rowcolor{oursrow}LendSpark & \textbf{5.41} & \textbf{5.81} & \textbf{5.71} & \textbf{5.56\textsuperscript{\dag}} & \textbf{742} & \textbf{755} & \textbf{679} & \textbf{313} & \textbf{668} & \textbf{596} & \textbf{422} & \textbf{38} & \textbf{1756} & \textbf{1235} & \textbf{673} \\
  \rowcolor{oursrow}\hspace{0.5em}speedup &  &  &  &  & \textbf{3.39} & \textbf{3.73} & \textbf{3.83} & \textbf{4.43} & \textbf{3.15} & \textbf{3.15} & \textbf{2.76} & \textbf{1.42} & \textbf{2.83} & \textbf{2.67} & \textbf{2.28} \\
  \bottomrule
  \end{tabular}
\end{table*}

\subsection{Several Requests at a Time}
\label{app:speed_many}

\paragraph{Decoding speed and throughput.}
With $c$ requests open at a time, request $i$ generates $n_i$ tokens in $d_i$ seconds, with its prefill and its wait in the server's queue included.
The throughput and $v$, the decoding speed without the prefill, are
\begin{equation}
  \text{throughput} = \frac{c\sum_i n_i}{\sum_i d_i},
  \qquad
  v = \frac{\sum_i (n_i-1)}{D-\sum_i f_i},
  \label{eq:conc_measures}
\end{equation}
where $D$ is the total time for all requests, from the start of the first to the end of the last, and $f_i$ is the time to first token of request $i$ with a single request open and the same drafter.
Decoding pauses while the server runs a prefill, so the decoding speed $v$ leaves out the prefill time of every request.
The prefill gives the first token of a request, so $v$ counts $n_i-1$ tokens.
\Cref{tab:conc_decode} lists both measures for the runs of \cref{fig:conc}, and \cref{tab:conc_time} splits $D$ into the prefill and the decoding phase.

\begin{table*}[!ht]
  \caption{Decoding speedup and throughput of Qwen3.5-4B in SGLang with $c$ requests open, on the general-purpose sets and on the 64K stream of \cref{tab:conc_long}. Decoding speedup: without the prefill, as in \cref{fig:conc}; throughput: with the prefill and the wait in the queue. Target alone: tokens per second; drafters: ratio to it. Bold: best drafter.}
  \label{tab:conc_decode}
  \centering
  \small
  \setlength{\tabcolsep}{4pt}
  \begin{tabular}{lcccccccccc}
  \toprule
   & \multicolumn{5}{c}{Decoding speedup} & \multicolumn{5}{c}{Throughput} \\
  \cmidrule(lr){2-6} \cmidrule(lr){7-11}
  Requests open ($c$) & 1 & 2 & 4 & 8 & 16 & 1 & 2 & 4 & 8 & 16 \\
  \midrule
  \multicolumn{11}{@{}l}{\textit{General-purpose, mean of 9 sets}} \\
  \hspace{0.5em}Target alone & 242 & 473 & 901 & 1697 & 2916 & 240 & 468 & 889 & 1654 & 2889 \\
  \hspace{0.5em}DSpark & 2.86 & 2.76 & 2.70 & 2.49 & 2.31 & 2.80 & 2.65 & 2.52 & 2.23 & 1.94 \\
  \hspace{0.5em}LongSpark & 2.62 & 2.56 & 2.50 & 2.33 & 2.19 & 2.56 & 2.45 & 2.33 & 2.08 & 1.84 \\
  \rowcolor{oursrow}\hspace{0.5em}LendSpark & \textbf{2.88} & \textbf{2.81} & \textbf{2.72} & \textbf{2.50} & \textbf{2.45} & \textbf{2.81} & \textbf{2.69} & \textbf{2.53} & \textbf{2.25} & \textbf{2.00} \\
  \addlinespace
  \multicolumn{11}{@{}l}{\textit{Long inputs, 64K tokens}} \\
  \hspace{0.5em}Target alone & 203 & 350 & 546 & 692 & 873 & 189 & 312 & 462 & 562 & 686 \\
  \hspace{0.5em}DSpark & 1.28 & 1.25 & 1.19 & 1.21 & 1.13 & 1.25 & 1.22 & 1.15 & 1.16 & 1.08 \\
  \hspace{0.5em}LongSpark & 2.46 & 2.51 & 2.60 & 2.85 & 2.78 & 2.24 & 2.16 & 2.06 & 2.10 & 1.94 \\
  \rowcolor{oursrow}\hspace{0.5em}LendSpark & \textbf{3.73} & \textbf{3.83} & \textbf{3.97} & \textbf{4.26} & \textbf{4.25} & \textbf{3.15} & \textbf{2.92} & \textbf{2.67} & \textbf{2.58} & \textbf{2.37} \\
  \bottomrule
  \end{tabular}
\end{table*}

\begin{table*}[!ht]
  \caption{Time in seconds of the runs of \cref{tab:conc_decode}, with the terms of \cref{eq:conc_measures}. Total: $D$, the time for all requests; Prefill: $\sum_i f_i$, the same at every $c$; Decode: Total minus Prefill. General-purpose: the sum over the nine sets, each the mean of its runs.}
  \label{tab:conc_time}
  \centering
  \small
  \setlength{\tabcolsep}{4pt}
  \begin{tabular}{lrrrrrrrrrrr}
  \toprule
   & & \multicolumn{2}{c}{$c = 1$} & \multicolumn{2}{c}{$c = 2$} & \multicolumn{2}{c}{$c = 4$} & \multicolumn{2}{c}{$c = 8$} & \multicolumn{2}{c}{$c = 16$} \\
  \cmidrule(lr){3-4} \cmidrule(lr){5-6} \cmidrule(lr){7-8} \cmidrule(lr){9-10} \cmidrule(lr){11-12}
  Drafter & Prefill & Total & Decode & Total & Decode & Total & Decode & Total & Decode & Total & Decode \\
  \midrule
  \multicolumn{12}{@{}l}{\textit{General-purpose, sum of 9 sets}} \\
  \hspace{0.5em}Target alone & 72 & 10063 & 9991 & 5163 & 5091 & 2708 & 2636 & 1469 & 1396 & 862 & 790 \\
  \hspace{0.5em}DSpark & 80 & 3947 & 3866 & 2138 & 2057 & 1186 & 1106 & 715 & 634 & 494 & 413 \\
  \hspace{0.5em}LongSpark & 87 & 4335 & 4248 & 2330 & 2243 & 1291 & 1204 & 772 & 684 & 520 & 432 \\
  \rowcolor{oursrow}\hspace{0.5em}LendSpark & 81 & 3905 & 3824 & 2087 & 2006 & 1167 & 1086 & 704 & 623 & 472 & 391 \\
  \addlinespace
  \multicolumn{12}{@{}l}{\textit{Long inputs, 64K tokens}} \\
  \hspace{0.5em}Target alone & 261 & 3941 & 3680 & 2390 & 2129 & 1626 & 1365 & 1338 & 1077 & 1115 & 854 \\
  \hspace{0.5em}DSpark & 263 & 3143 & 2880 & 1968 & 1705 & 1409 & 1146 & 1151 & 889 & 1020 & 758 \\
  \hspace{0.5em}LongSpark & 259 & 1756 & 1497 & 1107 & 848 & 784 & 526 & 637 & 378 & 566 & 307 \\
  \rowcolor{oursrow}\hspace{0.5em}LendSpark & 263 & 1250 & 987 & 819 & 556 & 607 & 343 & 516 & 253 & 464 & 201 \\
  \bottomrule
  \end{tabular}
\end{table*}

\paragraph{Why the speedup changes.}
With more requests open, the speedup of LendSpark falls on the general-purpose sets and rises on the 64K stream.
In one step, the target alone gives each open request one token, in $t_{\mathrm{step}} = c/v_{\mathrm{target}}$ seconds, where $v_{\mathrm{target}}$ is its decoding speed.
In one round with a drafter at decoding speed $v$, each gets the $a$ tokens accepted per step, in $t_{\mathrm{round}} = ca/v$ seconds.
The decoding speedup is
\begin{equation}
  \frac{v}{v_{\mathrm{target}}} = a\,\frac{t_{\mathrm{step}}}{t_{\mathrm{round}}}.
  \label{eq:conc_speedup}
\end{equation}
\Cref{tab:conc_round} gives the three terms.
The accepted tokens hardly depend on $c$: LendSpark gets 4.71--4.74 per step on the general-purpose sets and 5.73--5.82 on the 64K stream.
The two times grow by different factors.
On the general-purpose sets, a step of the target alone goes from 4.13\,ms with one request to 5.51\,ms with 16, and a round of LendSpark from 6.77 to 10.90\,ms.
The step computes one token per request, while the round runs the target on eight and the drafter as well, so more requests add more time to the round, and the speedup of all three drafters falls.

On the 64K stream, the target attends over the cached inputs of all open requests in every step, about 1M tokens with 16 requests, and its step grows by 3.7$\times$, from 4.94 to 18.32\,ms.
A round reads this cache once for all eight tokens of a request, so the accepted tokens share its cost.
The round of LendSpark grows by 3.3$\times$, from 7.69 to 25.02\,ms, and its speedup rises.
With one request at 1M tokens, too, the verification pass takes 16.61\,ms, close to the 15.80\,ms of a step of the target alone (\cref{tab:round_cost}).
DSpark also attends over its own cache of every input position, where LendSpark reads 1,024 selected ones, so its round grows by 4.2$\times$, from 7.85 to 32.96\,ms, and its speedup falls.
This cache also takes memory from the target's KV pool: with 16 requests open, the server mostly runs 14 at once.

\begin{table*}[!ht]
  \caption{The terms of \cref{eq:conc_speedup} for the runs of \cref{tab:conc_decode}. Time: $t_{\mathrm{step}}$ for the target alone and $t_{\mathrm{round}}$ with a drafter. Tokens per step: $a$, as the server counts them. General-purpose: means over the nine sets, so their product can differ slightly from \cref{tab:conc_decode}.}
  \label{tab:conc_round}
  \centering
  \small
  \setlength{\tabcolsep}{4pt}
  \begin{tabular}{lcccccccccc}
  \toprule
   & \multicolumn{5}{c}{Time (ms)} & \multicolumn{5}{c}{Tokens per step} \\
  \cmidrule(lr){2-6} \cmidrule(lr){7-11}
  Requests open ($c$) & 1 & 2 & 4 & 8 & 16 & 1 & 2 & 4 & 8 & 16 \\
  \midrule
  \multicolumn{11}{@{}l}{\textit{General-purpose, mean of 9 sets}} \\
  \hspace{0.5em}Target alone & 4.13 & 4.23 & 4.44 & 4.72 & 5.51 & 1 & 1 & 1 & 1 & 1 \\
  \hspace{0.5em}DSpark & 6.54 & 6.93 & 7.51 & 8.64 & 11.03 & 4.53 & 4.53 & 4.55 & 4.52 & 4.51 \\
  \hspace{0.5em}LongSpark & 7.15 & 7.49 & 8.09 & 9.25 & 11.59 & 4.53 & 4.52 & 4.53 & 4.54 & 4.52 \\
  \rowcolor{oursrow}\hspace{0.5em}LendSpark & 6.77 & 7.13 & 7.72 & 8.93 & 10.90 & 4.72 & 4.74 & 4.72 & 4.71 & 4.72 \\
  \addlinespace
  \multicolumn{11}{@{}l}{\textit{Long inputs, 64K tokens}} \\
  \hspace{0.5em}Target alone & 4.94 & 5.71 & 7.33 & 11.56 & 18.32 & 1 & 1 & 1 & 1 & 1 \\
  \hspace{0.5em}DSpark & 7.85 & 9.34 & 12.38 & 19.55 & 32.96 & 2.03 & 2.04 & 2.01 & 2.05 & 2.03 \\
  \hspace{0.5em}LongSpark & 8.01 & 9.03 & 11.03 & 16.13 & 25.69 & 3.99 & 3.97 & 3.91 & 3.98 & 3.89 \\
  \rowcolor{oursrow}\hspace{0.5em}LendSpark & 7.69 & 8.68 & 10.57 & 15.53 & 25.02 & 5.81 & 5.82 & 5.73 & 5.73 & 5.81 \\
  \bottomrule
  \end{tabular}
\end{table*}

\paragraph{Throughput.}
Throughput counts whole requests, so a drafter gains more when a request spends more of its time decoding.
With 4,096 output tokens per request, LendSpark has 2.76--3.15$\times$ the throughput of the target alone with one request open and 2.10--2.48$\times$ with 16 (\cref{tab:conc_long}).
\Cref{tab:output_length} varies the output length, with one request open.
The shorter the output, the more of the time the prefill takes: LendSpark has 1.24--1.59$\times$ the throughput of the target alone over 256 output tokens and 1.74--2.27$\times$ over 1,024, the highest of the three drafters at every length.
DSpark stays below the target alone at 128K tokens.
When the answers are short, as on RULER, a request is almost all prefill, and no drafter raises its throughput by much.
\Cref{tab:throughput_general} gives each general-purpose set with 16 requests open.
LendSpark has the highest average with both Qwen3.5 targets, and with MiniCPM5-15B-A2.5B DSpark is ahead, with 4,241 against 4,149 tokens per second.

\begin{table*}[!ht]
  \caption{Throughput on long inputs with $c$ requests open at a time (Qwen3.5-4B in SGLang on one H100 GPU, greedy decoding), as in \cref{eq:conc_measures}. Target alone: tokens per second; drafters: ratio to the target alone at the same $c$. One stream of inputs per length, mixed from the sets of \cref{tab:speed_4096}, every request generating 4,096 tokens; one run per value. Bold: best drafter.}
  \label{tab:conc_long}
  \centering
  \small
  \setlength{\tabcolsep}{4pt}
  \begin{tabular}{lccccccccccccccc}
  \toprule
   & \multicolumn{5}{c}{32K} & \multicolumn{5}{c}{64K} & \multicolumn{5}{c}{128K} \\
  \cmidrule(lr){2-6} \cmidrule(lr){7-11} \cmidrule(lr){12-16}
  Requests open ($c$) & 1 & 2 & 4 & 8 & 16 & 1 & 2 & 4 & 8 & 16 & 1 & 2 & 4 & 8 & 16 \\
  \midrule
  Target alone & 212 & 378 & 620 & 892 & 1135 & 189 & 312 & 462 & 562 & 686 & 153 & 225 & 295 & 320 & 355 \\
  DSpark & 2.03 & 1.94 & 1.84 & 1.70 & 1.60 & 1.25 & 1.22 & 1.15 & 1.16 & 1.08 & 0.84 & 0.83 & 0.81 & 0.85 & 0.77 \\
  LongSpark & 2.16 & 2.10 & 2.08 & 1.99 & 1.94 & 2.24 & 2.16 & 2.06 & 2.10 & 1.94 & 1.99 & 1.93 & 1.84 & 1.88 & 1.76 \\
  \rowcolor{oursrow}LendSpark & \textbf{3.15} & \textbf{3.02} & \textbf{2.83} & \textbf{2.66} & \textbf{2.48} & \textbf{3.15} & \textbf{2.92} & \textbf{2.67} & \textbf{2.58} & \textbf{2.37} & \textbf{2.76} & \textbf{2.48} & \textbf{2.28} & \textbf{2.27} & \textbf{2.10} \\
  \bottomrule
  \end{tabular}
\end{table*}

\begin{table*}[!ht]
  \caption{Throughput by output length, with one request open: the first $n$ output tokens of each request of \cref{tab:conc_long} over the time from its start to the $n$-th token, prefill included. Target alone: tokens per second; drafters: ratio to it. Bold: best drafter.}
  \label{tab:output_length}
  \centering
  \small
  \setlength{\tabcolsep}{3.2pt}
  \begin{tabular}{lccccccccccccccc}
  \toprule
   & \multicolumn{5}{c}{32K} & \multicolumn{5}{c}{64K} & \multicolumn{5}{c}{128K} \\
  \cmidrule(lr){2-6} \cmidrule(lr){7-11} \cmidrule(lr){12-16}
  Output tokens ($n$) & 256 & 512 & 1,024 & 2,048 & 4,096 & 256 & 512 & 1,024 & 2,048 & 4,096 & 256 & 512 & 1,024 & 2,048 & 4,096 \\
  \midrule
  Target alone & 145 & 175 & 195 & 206 & 212 & 95 & 130 & 158 & 178 & 189 & 50 & 78 & 108 & 135 & 153 \\
  DSpark & 1.27 & 1.40 & 1.57 & 1.79 & 2.03 & 1.03 & 1.06 & 1.11 & 1.17 & 1.25 & 0.93 & 0.90 & 0.87 & 0.85 & 0.84 \\
  LongSpark & 1.40 & 1.57 & 1.76 & 1.97 & 2.16 & 1.31 & 1.50 & 1.73 & 1.99 & 2.24 & 1.17 & 1.30 & 1.49 & 1.74 & 1.99 \\
  \rowcolor{oursrow}LendSpark & \textbf{1.59} & \textbf{1.89} & \textbf{2.27} & \textbf{2.71} & \textbf{3.15} & \textbf{1.42} & \textbf{1.72} & \textbf{2.12} & \textbf{2.62} & \textbf{3.15} & \textbf{1.24} & \textbf{1.43} & \textbf{1.74} & \textbf{2.20} & \textbf{2.76} \\
  \bottomrule
  \end{tabular}
\end{table*}

\begin{table*}[!ht]
  \caption{Throughput in output tokens per second on the general-purpose benchmarks of \cref{tab:general}, with 16 requests open at a time (\cref{eq:conc_measures}), in SGLang on one H100 GPU with greedy decoding. Each cell is the mean of three runs. Bold: best drafter of the target.}
  \label{tab:throughput_general}
  \centering
  \small
  \setlength{\tabcolsep}{3pt}
  \begin{tabular}{lcccccccccc}
  \toprule
   & \multicolumn{3}{c}{Math} & \multicolumn{3}{c}{Code} & \multicolumn{3}{c}{Chat} & Overall \\
  \cmidrule(lr){2-4} \cmidrule(lr){5-7} \cmidrule(lr){8-10} \cmidrule(lr){11-11}
  Drafter & GSM8K & MATH & AIME25 & MBPP & HumanEval & LCB & MT-Bench & Alpaca & Arena-Hard & Avg. \\
  \midrule
  \multicolumn{11}{@{}l}{\textit{Qwen3.5-4B}} \\
  \quad Target alone & 2837 & 2996 & 3024 & 2805 & 2761 & 2897 & 2884 & 2830 & 2962 & 2889 \\
  \quad DFlash & 6951 & 7259 & 6519 & 5655 & 6066 & 5022 & 4366 & 3849 & 4098 & 5532 \\
  \rowcolor{oursrow}\quad LendFlash & 6972 & 7253 & 6503 & 5733 & 5868 & 5070 & 4483 & 3927 & 4160 & 5552 \\
  \quad DSpark & 6938 & 7269 & 6698 & 5765 & 6138 & 5186 & 4510 & 3937 & 4007 & 5605 \\
  \quad LongSpark & 6616 & 6930 & 6395 & 5574 & 5531 & 4894 & 4242 & 3816 & 3774 & 5308 \\
  \rowcolor{oursrow}\quad LendSpark & \textbf{7052} & \textbf{7485} & \textbf{6913} & \textbf{5928} & \textbf{6167} & \textbf{5380} & \textbf{4633} & \textbf{4141} & \textbf{4248} & \textbf{5772} \\
  \midrule
  \multicolumn{11}{@{}l}{\textit{Qwen3.5-9B}} \\
  \quad Target alone & 1921 & 2008 & 2012 & 1933 & 1826 & 1955 & 1977 & 1936 & 1988 & 1951 \\
  \quad DFlash & 5590 & 5745 & 5183 & 4582 & 4879 & 3772 & 3438 & 3069 & 3115 & 4375 \\
  \rowcolor{oursrow}\quad LendFlash & 5579 & 5771 & 5243 & 4598 & 4971 & 3805 & 3426 & 3141 & 3197 & 4415 \\
  \quad DSpark & \textbf{5745} & 5907 & 5482 & 4807 & 5030 & 3958 & 3535 & 3219 & 3187 & 4541 \\
  \quad LongSpark & 5478 & 5615 & 5060 & 4640 & 4709 & 3729 & 3487 & 3081 & 2946 & 4305 \\
  \rowcolor{oursrow}\quad LendSpark & 5717 & \textbf{5977} & \textbf{5542} & \textbf{4900} & \textbf{5080} & \textbf{4046} & \textbf{3579} & \textbf{3305} & \textbf{3275} & \textbf{4602} \\
  \midrule
  \multicolumn{11}{@{}l}{\textit{MiniCPM5-15B-A2.5B}} \\
  \quad Target alone & 1735 & 1794 & 1812 & 1732 & 1742 & 1769 & 1709 & 1627 & 1562 & 1720 \\
  \quad DSpark & \textbf{4943} & \textbf{5056} & \textbf{4730} & \textbf{4950} & \textbf{5426} & \textbf{3916} & \textbf{3063} & \textbf{3158} & \textbf{2923} & \textbf{4241} \\
  \rowcolor{oursrow}\quad LendSpark & 4825 & 4937 & 4718 & 4871 & 5301 & 3780 & 2992 & 3086 & 2836 & 4149 \\
  \bottomrule
  \end{tabular}
\end{table*}

\end{document}